\documentclass[10pt]{article}
\usepackage[T1]{fontenc}
\usepackage{lmodern}
\usepackage{arxiv}
\usepackage{amsmath,amssymb,graphicx,booktabs,longtable,array}
\usepackage{microtype}
\usepackage[numbers,sort&compress]{natbib}
\usepackage{xcolor}
\usepackage{caption}
\usepackage[colorlinks=true,allcolors=blue!55!black]{hyperref}
\hypersetup{pdftitle={Beyond the Reward Curve: Profiling and Predicting the Systems Cost of RL Post-Training},
  pdfauthor={Zhenhao Zhang, Shuang Feng, Xinyi Yang}}
\usepackage{placeins}
\newcommand{\model}{Qwen3-0.6B-Base}
\newsavebox{\fitbox}
\newcommand{\fitwidth}[1]{\sbox{\fitbox}{#1}\ifdim\wd\fitbox>\linewidth\resizebox{\linewidth}{!}{\usebox{\fitbox}}\else\usebox{\fitbox}\fi}
\newcommand{\liveappendix}{Appendix~\ref{app:live}}

\renewcommand{\shorttitle}{Beyond the Reward Curve: Systems Cost of RL Post-Training}
\renewcommand{\headeright}{}
\renewcommand{\undertitle}{}
\title{Beyond the Reward Curve:\\Profiling and Predicting the Systems Cost of RL Post-Training}
\author{Zhenhao Zhang\thanks{Correspondence: \href{mailto:zz3530@columbia.edu}{zz3530@columbia.edu}.}\\[3pt]\small Columbia University
\And Shuang Feng\\[3pt]\small Columbia University
\And Xinyi Yang\\[3pt]\small Columbia University}
\date{\today}
\begin{document}
\maketitle
\raggedbottom % arxiv.sty sets \flushbottom; keep paragraph spacing natural on short main-body pages
\begin{abstract}
Reward curves indexed by training updates do not directly reveal the systems cost of reinforcement learning (RL) post-training. This cost depends on the algorithm, rollout schedule, and token work generated by the evolving policy. We study these costs in 243 Qwen3 runs at 0.6B, 1.7B, and 4B parameters, combining PPO, GRPO, and DAPO with synchronous, tail batching, and SortedRL-style on-policy schedules. We use three seeds for default comparisons and six workload sweeps per algorithm--schedule pair, tracking attempted and accepted tokens, phase times, request idle, memory, and accuracy. Algorithm choice substantially affects update cost. At the default workload, synchronous PPO takes 237 seconds per update versus 168 for GRPO at 0.6B, and 414 versus 266 at 4B. Synchronous DAPO discards 58--62\% of its generated response tokens. Lower request idle does not necessarily translate into faster training: at 0.6B, Sorted reduces GRPO request idle from 51.2\% to 30.7\% but increases update time to 203 seconds. At the default workload, Sorted is the slowest GRPO and PPO schedule at all three sizes. From 0.6B to 1.7B, parameter count increases by 2.89$\times$, while update time increases by a median of 1.23$\times$. Using observed token-work features, a phase-level cost model based on model architecture achieves 3.45\% MAPE on held-out workload configurations at 0.6B. When fitted only at 0.6B, however, it predicts 1.7B update times that are 1.9--3.3$\times$ the measured values because the fitted time per FLOP does not transfer. Fitted on 0.6B and 1.7B and fixed before any 4B measurement, it forecasts update cost for the two-GPU 4B configuration with 12.0\% MAPE overall and 2.2\% at the default workload. These results support budgeting generation and training work separately, accounting for both attempted and accepted tokens rather than relying on request idle or GPU utilization alone.
\end{abstract}
\section{Introduction}\label{sec:intro}
RL post-training has expanded from preference alignment~\citep{ouyang2022instructgpt} to verifiable reward reasoning~\citep{guo2025deepseekr1}. Reward curves over training updates reveal learning progress but do not directly quantify its computational cost. However, the computation in one RL update depends on the algorithm and the rollout schedule. PPO adds value model computation, GRPO replaces the learned critic with group relative advantages, and DAPO filters uninformative groups, so it generates several batches for one accepted training batch~\citep{schulman2017ppo,shao2024deepseekmath,yu2025dapo}. Rollout scheduling adds a second axis. Long responses prolong the generation phase after shorter requests finish. Tail batching and online scheduling by response length~\citep{gao2026rollpacker,zhang2026sortedrl} aim to recover that idle time, at the cost of speculative work, aborted requests, and regeneration. Thus, the same reward curve can represent very different generated token counts, training work, and wall clock times.

We study how algorithm choice, rollout scheduling, and model size affect the systems cost of RL post-training through a controlled study of 243 runs on Qwen3 base models at 0.6B, 1.7B, and 4B parameters~\citep{yang2025qwen3}. We cross PPO, GRPO, and DAPO with synchronous, tail batching, and SortedRL-style on-policy rollout schedules in a single verl/vLLM stack. At each size, every algorithm and schedule pair has default runs with three seeds and six single-seed workload sweeps over response limit, samples per prompt, and prompts per update, giving 63 configurations. Every run uses the same token level accounting of attempted and accepted tokens, phase times, request idle, memory, and reasoning accuracy. We ask three questions. \textbf{Q1:} How do PPO, GRPO, and DAPO differ in phase time, memory, idle, and accuracy at a matched workload? \textbf{Q2:} How do our tail batching and SortedRL-style ports change time, idle, and accuracy relative to each algorithm's synchronous baseline across workloads? \textbf{Q3:} How accurately do forecasts fixed before any measurement at the target size predict configuration cost, scheduler speedup, and ranking at 1.7B and 4B, as detailed in Section~\ref{sec:prospective}?

\begin{figure*}[htbp]
\centering\includegraphics[width=\linewidth]{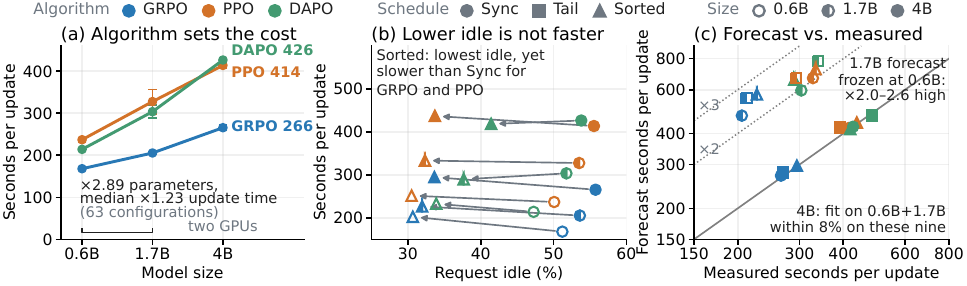}
\caption{Nine default configurations across three sizes. Color shows algorithm, marker shows schedule, and fill shows size in (b) and (c). (a) Sync update time, mean $\pm$ SD. 4B runs use two GPUs. From 0.6B to 1.7B, a 2.89$\times$ larger model costs a median 1.23$\times$ as much per update over 63 configurations. (b) Update time versus request idle for 18 Sync and Sorted cells, with arrows from Sync to Sorted. (c) Forecast versus measured time. Frozen at 0.6B, the 1.7B forecast is 2.0--2.6$\times$ the measured time for these nine and 1.9--3.3$\times$ across all 63. The \emph{ex ante} 4B forecast, fitted on 0.6B and 1.7B, errs by at most 8.0\% on them and has 12.0\% MAPE over all 63.}
\label{fig:teaser}
\end{figure*}

Figure~\ref{fig:teaser} shows four main findings. \textbf{Sync GRPO has the lowest default update cost at every size, while the ordering of PPO and DAPO changes.} At the default workload, synchronous PPO takes 237 seconds per update versus 168 for GRPO at 0.6B and 414 versus 266 at 4B. Synchronous DAPO discards 58--62\% of its generated response tokens via dynamic sampling. Its cost premium over GRPO grows from 27\% to 61\%, while the gap between their nine-run MATH-500 means narrows from 3.2 to 1.2 points. \textbf{Lower request idle can still mean slower training.} Sorted cuts GRPO request idle from 51.2\% to 30.7\% at 0.6B, yet raises update time from 168 to 203 seconds. At the default workload, four of six scheduler ports are slower than Sync at every size; only PPO Tail matches or exceeds Sync in mean speedup at all three sizes. Phase-level accounting relates these outcomes to additional generation work and the training share of each update. \textbf{Cost scales far below parameter count from 0.6B to 1.7B, and scheduling matters less from 0.6B to 4B.} A 2.89$\times$ larger model costs a median 1.23$\times$ as much per update, and the scheduler speedup range narrows from 0.70--1.12 at 0.6B to 0.88--1.09 at 4B as training's share of a GRPO update rises from 56\% to 75\%. \textbf{A cost model fitted at 0.6B alone fails at 1.7B, while fitting on both sizes yields 12\% MAPE at 4B.} Using observed token-work features, a phase-level cost model based on model architecture achieves 3.45\% MAPE on held-out workload configurations at 0.6B. Frozen at 0.6B, however, it predicts update times that are 1.9--3.3$\times$ the measured values for every 1.7B configuration, with 128.6\% MAPE, because its fitted time per FLOP did not transfer. Refitted with intercepts on 0.6B and 1.7B, the model forecasts update cost for the two-GPU 4B configuration with 12.0\% MAPE overall and 2.2\% at the default workload. It also anticipates DAPO Sync overtaking PPO Sync in default update cost.

We provide a 243-run benchmark spanning three model sizes, three RL algorithms, and three rollout schedules, with consistent accounting of attempted and accepted token work. The analysis combines phase-level cost modeling, conditional validation on held-out workloads, same-seed re-timing, and a dedicated-GPU comparison. Hash-recorded forecasts at 1.7B and 4B provide prospective evaluations of cross-size prediction, including a diagnosis of the single-size fit's failure at 1.7B.

\section{Background and Related Work}
\paragraph{RL algorithms.} PPO optimizes a clipped surrogate policy objective~\citep{schulman2017ppo}. VAPO adapts value learning and advantage estimation to long, variable length reasoning~\citep{yue2025vapo}. Our PPO uses a learned value model and generalized advantage estimation. GRPO derives relative advantages from response groups without a learned critic~\citep{shao2024deepseekmath}, an approach DeepSeek-R1 develops for verifiable reasoning~\citep{guo2025deepseekr1}. DAPO combines asymmetric clipping, dynamic sampling, token level loss aggregation, and overlong response shaping~\citep{yu2025dapo}. We compare concrete implementations sharing a verifier and infrastructure, without tuning hyperparameters for each algorithm.

\paragraph{RL and inference systems.} HybridFlow separates RL workflow control from distributed model execution~\citep{sheng2025hybridflow}. We use verl with FSDP2 and vLLM, whose mechanisms include PagedAttention and FlashAttention-2~\citep{kwon2023pagedattention,dao2024flashattention}. RollPacker targets long tail rollout behavior via tail batching~\citep{gao2026rollpacker} and is built on the ROLL library~\citep{wang2025roll}. SortedRL studies online scheduling by response length~\citep{zhang2026sortedrl}. AReaL decouples generation from training with staleness control~\citep{fu2025areal}, StreamRL disaggregates stream generation~\citep{zhong2025streamrl}, and APRIL uses active partial rollouts~\citep{zhou2025april}. \citet{gholipour2026taxonomy} survey these rollout efficiency techniques. In one stack, we implement on-policy ports of tail batching and SortedRL that keep each response group together. Our results characterize these ports with one GPU per run, or two at 4B, distinct from the original papers' distributed benchmarks.

\paragraph{Prediction and scaling.} RL scaling studies link learning outcomes to resources. \citet{tan2026scaling} characterize interactions among model size, data, and compute in mathematical reasoning RL. \citet{nimmaturi2025grpo} fit predictive scaling laws to GRPO reward trajectories. ScaleRL relates validation performance to RL compute, distinguishing compute efficiency from attainable performance~\citep{khatri2026scalerl}. Scaling work that accounts for architecture examines its effects on accuracy and inference cost, evaluating predictions progressively across sizes~\citep{bian2026architecture}. Our target is complementary: the time, memory, and idle costs of running an RL update given a specified algorithm, schedule, architecture, and token workload.

\section{Experimental Design}
\subsection{Matrix and execution environment}
We measure \model{}~\citep{yang2025qwen3} across three algorithms and three schedules. Default configurations train for 100 updates with seeds 1, 2, and 3. Table~\ref{tab:design} lists the six single-seed runs per algorithm and scheduler pair, which each vary one workload parameter and train for 50 updates. This yields $9\times3+9\times6=81$ runs and $9\times7=63$ distinct configurations. Synchronous GRPO is the overall baseline. We compare each scheduler with the synchronous run for the same algorithm and workload. Core cells report three-seed sample standard deviations, while sweeps use a single seed. Each 0.6B and 1.7B run uses one GPU; each 4B run uses two, as Section~\ref{sec:prospective} describes. Appendix~\ref{app:protocol} lists the software stack, Appendix~\ref{app:provenance} lists run provenance, and Appendix~\ref{app:changes} lists every change from the proposal.

\begin{table}[htbp]
\centering
\caption{Measured 0.6B design. Each sweep changes only one workload parameter. The first 50 core updates supply the default workload comparison.}
\label{tab:design}
\fitwidth{\begin{tabular}{lll}
\toprule Quantity & Default & Sweep values \\
\midrule Prompts per update $P$ & 128 & 64, 256 \\
Responses per prompt $n$ & 8 & 4, 16 \\
Maximum response tokens $L_{\max}$ & 2,048 & 1,024, 4,096 \\
Maximum prompt tokens & 1,024 & Fixed \\
Core / sweep updates & 100 / 50 & Fixed \\
Core / sweep seeds & 3 / 1 & Fixed \\
GPU allocation per run & One A100 PCIe 40GB & Fixed \\
\bottomrule
\end{tabular}}
\end{table}

\subsection{Training and evaluation}\label{sec:training}
We use MATH~\citep{hendrycks2021math} with a fixed 500-problem validation set and 6,990 training problems after filtering for prompt length, invalid answers, and duplicates. The split seed is 2026. The prompt requests step-by-step reasoning and a boxed final answer. A checker built on \texttt{math\_verify} assigns $+1$/$-1$ correctness reward. DAPO also uses overlong response shaping. We apply explicit normalization overrides to twelve multi-answer gold labels. The stopping configuration includes \texttt{<|im\_end|>} to terminate generated chat turns.

Appendix~\ref{app:training} lists the optimization and decoding settings. DAPO uses clipping thresholds 0.2/0.28, an overlong buffer of 20\% of the response limit, and a sampling cap corresponding to six prompt batches. The cost of attempts that hit the cap is included in total GPU-hours. No formal 0.6B run hit the cap. The largest update needed 4.0 batch equivalents in DAPO Sync and Tail at $n=4$. We restarted the two 4B attempts that hit the cap from scratch, and both completed, as documented in Appendix~\ref{app:caphit}.

Validation uses greedy decoding with one response on all 500 problems at updates 50 and 100, where applicable. The 0.6B configurations share a base-model validation accuracy of 15.8\% at update zero. For response limit runs, the primary sweep quality metric re-validates the update 50 checkpoint with a fixed 2K response limit, detailed in Appendix~\ref{app:training}. At each size, we evaluate all 27 final core models on MATH-500~\citep{lightman2024verify} with the core 2K response limit.

\subsection{Scheduler ports and accounting invariants}
\textbf{Sync} waits for a generated batch, and DAPO repeats generation as needed for group filtering. \textbf{Tail} uses prompt and response oversampling factors of 1.25. Short rounds complete groups with the first $n$ finished responses, abort extras and unfinished work at the stopping condition, and queue unfinished prompts. Long rounds then serve those queued prompts. \textbf{Sorted} maintains a buffer of $4P$ prompts and stops once enough complete groups are accepted. Later updates regenerate remaining prompts from scratch under the current policy, and the scheduler replenishes the buffer after consumption. Appendix~\ref{app:ports} details each port's DAPO rules.

Both ports preserve complete groups and current policy generation, but their accepted samples differ from those of Sync. Selection by completion order, regeneration, and prompt order alter the training distribution. We charge all generated tokens, including those in rejected groups, surplus accepted groups, speculative extras, and unfinished responses. Discarded response work is $D=1-T_{\mathrm{accepted}}/T_{\mathrm{attempted}}$. Because the ports train on the earliest finished, often shorter responses, we also report training time per accepted token and fresh prompts drawn per update.

\section{Measurement and Cost Model}
\subsection{Common window measurements}\label{sec:window}
Time, work, and request idle use the same valid steps in updates 1--50 of each run. We keep each step's owning attempt, excluding its first two updates, weight synchronization stalls exceeding $\max(10\,\mathrm{s},5\times\text{run median})$, and the documented clock correction interval. A usable run must reach update 50 and have at least 20 valid steps. All 81 original 0.6B runs qualify, totaling 3,864 valid steps with at least 31 per run. We exclude same-seed reruns from the fit and use them only in Section~\ref{sec:retiming}.

Let $t$ be the recorded update duration minus checkpoint serialization and rollout dump time. We combine generation and reward because their boundary differs between Sync and the ports. Training includes old policy log probabilities, values, advantages, and actor/critic updates. The remainder includes weight transfer and other overhead:
\begin{equation}
 t=t_{\mathrm{gen+reward}}+t_{\mathrm{train}}+t_{\mathrm{other}}.
\end{equation}
Validation, checkpointing, startup, and failed attempt costs remain in recorded total GPU-hours. We multiply attributed wall time in hours by the run's GPU count: one at 0.6B and 1.7B, and two at 4B.

For round $r$, let $d_{ri}$ be request duration from submission to return, including queueing, and $N_r$ be the request count. The common request idle statistic is
\begin{equation}
 I_{\mathrm{req}}=1-\frac{\sum_r N_r^{-1}\sum_i d_{ri}}{\sum_r\max_i d_{ri}}.
\label{eq:idle}
\end{equation}
The sums include all observed rounds in the selected updates. Sync uses summaries of agent loop duration for each call, while the ports use request ledgers. The metric differs from GPU utilization. Appendix~\ref{app:hwdef} defines the hardware metrics, including utilization idle, HFU, MFU, throughput, and memory, along with ledger diagnostics.

\subsection{Work model per phase}\label{sec:workmodel}
For phase $p$, algorithm $a$, schedule $s$, and run $r$, we fit
\begin{equation}
 t_{r,p}=\alpha_{a,s,p}W_{r,p}+\beta_{a,s,p}+\epsilon_{r,p}.
\label{eq:model}
\end{equation}
Generation work $W_g$ uses prefill and decode FLOPs derived from model architecture for attempted tokens, accounting for shared prefixes via unique prompt tokens. Training work $W_t$ uses accepted tokens and includes PPO's critic. Other work $W_o$ uses BF16 model weight bytes as a size proxy. Offload and communication are not counted in FLOPs, so coefficients and residuals absorb their effects. Appendix~\ref{app:work} details the approximation.

With measurements at one model size, we set $\beta=0$ and fit separate nonnegative slopes for the three phases in each of nine algorithm and schedule pairs. We bound compute slopes below by the reciprocal of the configured 312 TFLOP/s BF16 hardware peak. Core rows have weight 1 and single-seed sweep rows 0.5. The other phase predictor is constant within a size, so its slope is only a ratio of time to bytes and does not estimate bandwidth. The fitted functions in seconds per update, with $W_g$ and $W_t$ in TFLOP and $W_o$ in decimal GB, are
\begin{align*}
\hat t_{\mathrm{GRPO},\,\mathrm{Sync}} &= 0.0721\,W_g + 0.0169\,W_t + 2.281\,W_o,\\
\hat t_{\mathrm{GRPO},\,\mathrm{Tail}} &= 0.0722\,W_g + 0.0172\,W_t + 2.074\,W_o,\\
\hat t_{\mathrm{GRPO},\,\mathrm{Sorted}} &= 0.0748\,W_g + 0.0170\,W_t + 2.139\,W_o,\\
\hat t_{\mathrm{PPO},\,\mathrm{Sync}} &= 0.0693\,W_g + 0.0179\,W_t + 2.216\,W_o,\\
\hat t_{\mathrm{PPO},\,\mathrm{Tail}} &= 0.0681\,W_g + 0.0188\,W_t + 2.058\,W_o,\\
\hat t_{\mathrm{PPO},\,\mathrm{Sorted}} &= 0.0727\,W_g + 0.0181\,W_t + 2.099\,W_o,\\
\hat t_{\mathrm{DAPO},\,\mathrm{Sync}} &= 0.0667\,W_g + 0.0175\,W_t + 2.463\,W_o,\\
\hat t_{\mathrm{DAPO},\,\mathrm{Tail}} &= 0.0678\,W_g + 0.0179\,W_t + 2.107\,W_o,\\
\hat t_{\mathrm{DAPO},\,\mathrm{Sorted}} &= 0.0712\,W_g + 0.0178\,W_t + 2.089\,W_o.
\end{align*}
At 0.6B, $W_o=2N_{\mathrm{total}}=1.192$\,GB, so the other term contributes 2.45--2.94 seconds per update. Table~\ref{tab:coef} converts the slopes into effective throughputs.

Validation leaves out a full workload configuration within an algorithm and schedule pair, refits on the remaining cells, and predicts the omitted mean. We leave out all seeds of a default cell together. We report $\mathrm{MAPE}=C^{-1}\sum_{c=1}^{C}|\widehat t_c-\overline t_c|/\overline t_c$ over $C=63$ cells. Predictions use the omitted cell's observed token-work features. This tests within-size generalization conditional on workload. Section~\ref{sec:prospective} tests cross-size prediction. The run residual $e_r=t_r-\hat t_r$ captures unmodeled work and model misspecification, and we do not filter it. Appendix~\ref{app:resid} gives details.

\section{Results on Qwen3-0.6B}\label{sec:results06}
We first analyze Qwen3-0.6B in detail, then examine which findings extend to 1.7B and 4B in Section~\ref{sec:prospective}.

\subsection{Algorithm costs and phase composition}
Table~\ref{tab:cost} and Figure~\ref{fig:cross_size_cost} in Appendix~\ref{app:phases} summarize the default workload. Sync GRPO averages 168.1 seconds per update versus 237.0 for PPO and 214.1 for DAPO. PPO's training phase averages 169.1 seconds versus GRPO's 94.4, consistent with its additional value model computation. DAPO's generation plus reward phase averages 129.6 seconds versus GRPO's 71.0. Dynamic sampling spends work on rejected groups: its Sync discarded response fraction in the first-50 window averages 58.3\%.

\begin{table*}[htbp]
\centering\small
\caption{Default workload over matched first-50 valid steps, reporting means $\pm$ sample SD. Speedup is the mean seed-matched Sync/schedule time ratio, where values above one are faster. Request idle follows Eq.~\ref{eq:idle}, and discarded work is the fraction of attempted response tokens excluded from training.}
\label{tab:cost}
\fitwidth{\begin{tabular}{llrrrr}
\toprule
Algorithm & Schedule & Seconds/update & Speedup & Request idle (\%) & Discarded (\%) \\
\midrule
GRPO & Sync & $168.1 \pm 4.3$ & $1.000 \pm 0.000$ & $51.2 \pm 1.6$ & $0.0 \pm 0.0$ \\
GRPO & Tail & $195.8 \pm 7.0$ & $0.860 \pm 0.050$ & $44.1 \pm 0.2$ & $33.7 \pm 0.5$ \\
GRPO & Sorted & $202.6 \pm 1.0$ & $0.830 \pm 0.022$ & $30.7 \pm 0.8$ & $27.7 \pm 1.4$ \\
PPO & Sync & $237.0 \pm 5.5$ & $1.000 \pm 0.000$ & $50.1 \pm 2.0$ & $0.0 \pm 0.0$ \\
PPO & Tail & $236.9 \pm 6.4$ & $1.001 \pm 0.050$ & $43.6 \pm 1.0$ & $32.9 \pm 0.5$ \\
PPO & Sorted & $251.8 \pm 7.6$ & $0.941 \pm 0.020$ & $30.5 \pm 1.4$ & $28.5 \pm 0.9$ \\
DAPO & Sync & $214.1 \pm 2.7$ & $1.000 \pm 0.000$ & $47.3 \pm 1.0$ & $58.3 \pm 0.7$ \\
DAPO & Tail & $279.7 \pm 6.3$ & $0.766 \pm 0.022$ & $43.5 \pm 0.1$ & $72.0 \pm 0.5$ \\
DAPO & Sorted & $233.0 \pm 3.6$ & $0.919 \pm 0.004$ & $33.9 \pm 0.8$ & $62.6 \pm 0.6$ \\
\bottomrule
\end{tabular}
}
\end{table*}

\subsection{Scheduling: lower request idle is insufficient}
GRPO Tail and Sorted take 195.8 and 202.6 seconds per update, even though they cut request idle from Sync's 51.2\% to 44.1\% and 30.7\%, as shown in Figure~\ref{fig:idle} in Appendix~\ref{app:memory}. They discard 33.7\% and 27.7\% of response tokens in the first-50 window, whereas Sync GRPO discards none by this definition. The additional generation work offsets the reduction in request idle.

PPO Tail nearly matches Sync in mean update time at 236.9 versus 237.0 seconds. PPO Sorted averages 251.8 seconds. DAPO Tail raises update time to 279.7 seconds and discarded work to 72.0\%. DAPO Sorted averages 233.0 seconds.

The ports increase attempted response tokens per update over Sync by 35--53\% for GRPO and PPO and by 7--59\% for DAPO, while accepted tokens change by at most 9\%. Training time per accepted token remains within 6\% of Sync for every port, as listed in Table~\ref{tab:tokens} in Appendix~\ref{app:tokens}. Hardware utilization misses the request level tail: generation is almost fully ``busy'' in \texttt{nvidia-smi} while request idle is 30.5--51.2\%, as shown in Table~\ref{tab:systems} in Appendix~\ref{app:memory}.

\subsection{Workload sensitivity}
Figure~\ref{fig:sweeps} in Appendix~\ref{app:sweeps} compares each schedule with Sync for the same algorithm and workload. Figure~\ref{fig:idle_vs_speedup}b in Section~\ref{sec:crosssize} shows the same 42 ratios beside those at 1.7B and 4B. Default averages seed-matched ratios, while other columns report single-seed ratios. Observed speedups range from 0.70 to 1.12 across these comparisons. Appendix Table~\ref{tab:allruns} lists attempted tokens, fresh prompts, and GPU-hours per run. Scheduler rankings depend on workload. Learned response lengths also vary, so update count times a nominal response limit is an inadequate compute budget.

\subsection{Reasoning quality and realized cost}
All core configurations exceed the shared 15.8\% validation baseline. Table~\ref{tab:quality} in Appendix~\ref{app:quality06} separates update 50 and update 100 validation from final MATH-500 accuracy. Mean final MATH-500 accuracy ranges from 50.6\% for GRPO Tail to 56.3\% for DAPO Tail. The most accurate configuration is not the fastest: DAPO Tail costs more than DAPO Sync, which reaches 53.9\%. Appendix~\ref{app:quality06} reports each sweep's update 50 quality in Table~\ref{tab:sweepq}, plots accuracy against recorded GPU-hours in Figure~\ref{fig:quality}, and itemizes the 418.4 GPU-hours from formal run summaries.

\subsection{Conditional cost model validation}
Across 63 omitted cells, MAPE is 3.45\%, with 3.60\% for 54 single-seed sweep cells and 2.58\% for nine default cells, and a maximum absolute percentage error of 14.19\%. Figure~\ref{fig:fit} and Table~\ref{tab:cv} in Appendix~\ref{app:cv} show group errors. In-sample residual MAE is 6.84 seconds per update, and RMSE is 10.89 seconds, as defined in Eq.~\ref{eq:resid} in Appendix~\ref{app:resid}. Appendix~\ref{app:cv} gives further diagnostics.

\subsection{Same-seed re-timing and the error term}\label{sec:retiming}
We re-ran twenty of the 81 originals with the same seed and configuration for updates 1--50, giving 21 reruns with PPO--Sync--s1 run twice, and selected them with the same rules. We exclude these reruns from the fit. Appendix~\ref{app:retiming} summarizes the pairs in Table~\ref{tab:retiming_summary} and Figure~\ref{fig:retiming}, and lists them in Table~\ref{tab:retiming}. Measured time changes by $-10.90\%$ to $+15.40\%$, with a mean absolute change of 5.00\% and an RMS of 6.19\%. A fixed seed still allows realized token work to vary: attempted response tokens differ by $-9.97\%$ to $+12.59\%$, and the model's prediction from each run's own work changes by $-9.66\%$ to $+12.85\%$.

The work-normalized ratio $(t/\hat t)_{\mathrm{rerun}}/(t/\hat t)_{\mathrm{orig}}-1$ adjusts for predicted work and ranges from $-5.95\%$ to $+2.92\%$, with a mean of $+0.77\%$, a mean absolute change of 1.73\%, and an RMS of 2.17\%. Thus, normalization reduces the observed paired RMS from 6.19\% to 2.17\%. The remaining 2.17\% combines unmodeled work and other effects specific to each run.

\subsection{Ablation on a dedicated GPU}\label{sec:ablation}
We re-ran 12 Sync configurations on a rented A100 PCIe 40GB instead of our shared node with eight GPUs, with the same pinned software versions, window, and work model. They take a median 7.7\% less time per update. Work-normalized time drops in all 12 pairs, by a median of 5.7\%, with training at $-9.9\%$ and generation at $+1.5\%$. One factor per phase cuts the leave-one-out MAPE of the fitted functions on these runs from 6.3\% to 2.5\%. GRPO remains the cheapest algorithm at every workload on both machines. PPO and DAPO swap order only at $n=4$, where they differ by 1\% on the shared node. Appendix~\ref{app:ablation} gives the details.

\section{Cross-Scale Results and Forecasts}\label{sec:prospective}
At the default workload, three findings hold across all three sizes: Sync GRPO is the cheapest default configuration, four of six scheduler ports are slower than Sync, and the schedule with the lowest request idle is the slowest for GRPO and PPO. DAPO's cost premium grows with size until its cost exceeds PPO's at 4B. At each of Qwen3-1.7B and 4B, all 81 runs follow the 0.6B design, with two GPUs per 4B run: 27 core runs of 100 updates and 54 sweeps of 50, measured in the first-50 window. Appendix~\ref{app:exec} gives the execution notes. Table~\ref{tab:size_cost}, Appendices~\ref{app:secondary} and~\ref{app:sizeconfigs}, and \liveappendix{} list the measurements, and Table~\ref{tab:coverage} summarizes coverage.

\subsection{What replicates at 1.7B and 4B}\label{sec:crosssize}
\textbf{Algorithm ordering.} Sync GRPO is the cheapest algorithm--schedule pair at the default workload at every size, taking 168.1, 205.5, and 265.6 seconds per update at 0.6B, 1.7B, and 4B. PPO Sync costs 1.41--1.59$\times$ as much. DAPO's Sync premium over GRPO grows from 27\% to 48\% to 61\%, so at 4B, DAPO Sync overtakes PPO Sync in default update cost, at 426.5 versus 413.7 s. A DAPO configuration has the best Val@100 and the best MATH-500 at every size, as shown in Appendix Table~\ref{tab:size_quality}. However, the MATH-500 gap between the DAPO and GRPO means across nine runs narrows from 3.2 to 1.6 to 1.2 points. The last two gaps are smaller than the largest SD across three seeds for a single configuration at those sizes, which is 1.9 and 1.4 points.

\begin{figure*}[htbp]
\centering\includegraphics[width=\linewidth]{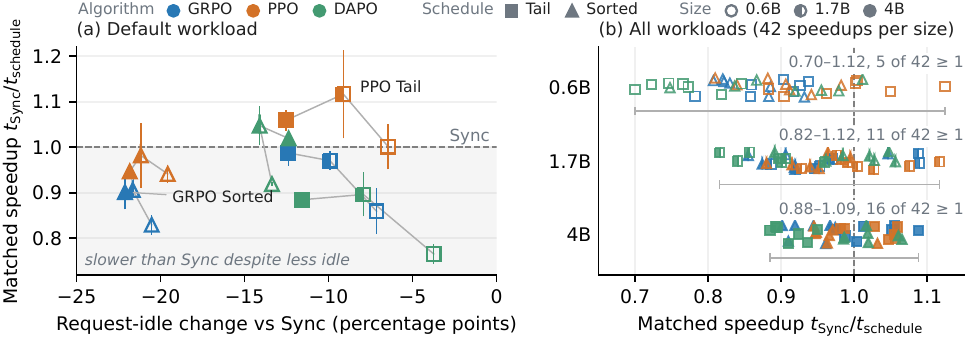}
\caption{Request idle and matched speedup across sizes. (a) Default workload: each port's seed-matched change in request idle from Sync versus its speedup $t_{\mathrm{Sync}}/t_{\mathrm{schedule}}$. Points are means of seed-matched ratios, bars show SD, and gray lines link each port's three sizes. All ports cut request idle by 3.7--22 points, yet 13 of 18 size--port cells are slower than Sync. (b) All 42 matched speedups per size, with 0.6B at top: the range narrows from 0.70--1.12 at 0.6B, with 5 of 42 at or above 1, to 0.82--1.12 at 1.7B with 11, and 0.88--1.09 at 4B with 16.}
\label{fig:idle_vs_speedup}
\end{figure*}

\textbf{Lower request idle does not consistently improve speed.} At the default workload, GRPO Tail, GRPO Sorted, PPO Sorted, and DAPO Tail are slower than Sync at every size, as Figure~\ref{fig:idle_vs_speedup}a shows. At 1.7B and 4B, their speedups are 0.88--0.99 while they cut request idle by 8--22 percentage points. At every size, Sorted has the lowest request idle, at 30.7\%, 32.0\%, and 33.6\% for GRPO, yet it is the slowest GRPO and PPO schedule. Tail and Sorted still discard 28--38\% of attempted response tokens for GRPO and PPO, and DAPO Tail discards 71--75\%. PPO Tail is the only port whose mean default-workload speedup is at least one at every size, with speedups of 1.00, 1.12, and 1.06. DAPO Sorted is slower than Sync at 0.6B, with a speedup of 0.92, but faster at 1.7B and 4B, with 1.05 and 1.02.

\textbf{What changes with size.} Update time grows far more slowly than parameter count from 0.6B to 1.7B. With 2.89$\times$ the parameters, default update time rises 1.08--1.42$\times$; across all 63 configurations, the median increase is 1.23$\times$. From 1.7B to 4B, it rises 1.26--1.44$\times$ in seconds per update, or 2.53--2.89$\times$ in GPU-seconds on two GPUs. Scheduling matters less from 0.6B to 4B, as Figure~\ref{fig:idle_vs_speedup}b shows. The matched speedup range narrows from 0.70--1.12 at 0.6B to 0.82--1.12 at 1.7B and 0.88--1.09 at 4B, with 5, 11, and 16 of 42 cells at or above 1, respectively. The phase split in Appendix Figure~\ref{fig:cross_size_cost} and Table~\ref{tab:size_phase} shows why. Training's share of the Sync update grows from 56\% to 75\% for GRPO, 71\% to 84\% for PPO, and 38\% to 55\% for DAPO. Meanwhile, Sync generation time falls for GRPO and PPO, from 71.0 to 64.9 to 60.9 s for GRPO, leaving less scope for rollout scheduling. Quality gaps narrow: the MATH-500 spread across nine default configurations falls from 5.7 to 3.7 to 1.9 points, and the Val@50 gap between $n=4$ and $n=16$ from 3.1 to 1.2 to 0.4 points.

\subsection{How much can a scheduler recover?}\label{sec:idlebound}
We estimate the scope for scheduling gains using an idealized calculation that removes measured request idle from a Sync update at no cost while keeping the rest of the update fixed, including its training work. This is a reference scenario rather than a general upper bound on scheduling speedup. In round $r$ of an update, the slowest request sets the round length $T_r=\max_i d_{ri}$, and the mean request returns $T_r-\bar d_r$ earlier, with $\bar d_r=N_r^{-1}\sum_i d_{ri}$. Summed over the rounds of the update, Eq.~\ref{eq:idle} converts request idle into seconds:
\begin{equation}
T_{\mathrm{idle}}=\sum_r\left(T_r-\bar d_r\right)=I_{\mathrm{req}}\sum_r T_r\le I_{\mathrm{req}}\,t_{\mathrm{gen+reward}}.
\label{eq:tidle}
\end{equation}
Each Sync round lies inside the generation phase. We use the right-hand side as an optimistic estimate of the removable time. At 4B, the two vLLM engines share each round, so $T_r$ is the slowest request on either engine. The corresponding reference time, speedup, and excess port time are
\begin{equation}
\begin{gathered}
T_{\mathrm{oracle}}=t_{\mathrm{Sync}}-T_{\mathrm{idle}},\qquad S_{\max}=\frac{t_{\mathrm{Sync}}}{T_{\mathrm{oracle}}},\\
O_{\mathrm{port}}=t_{\mathrm{port}}-T_{\mathrm{oracle}}.
\end{gathered}
\label{eq:oracle}
\end{equation}
All quantities use the matched first-50 steps of Table~\ref{tab:cost}, so the short and long rounds of Tail are averaged over the window. Request idle includes queueing inside vLLM, so $T_{\mathrm{idle}}$ need not represent recoverable GPU time. At 0.6B, a default Sync round submits 1,024 requests of up to 3,072 tokens each into a KV cache of about 245 thousand tokens. Requests therefore return in waves while every slot stays busy. With $m$ equal waves, $I_{\mathrm{req}}=(m-1)/(2m)$, which is close to 50\% although nothing is left to recover. Despite its notation, $S_{\max}$ is a scenario-based reference: changes in accepted training work or variation in the Sync baseline can produce measured speedups above it.

\begin{figure*}[htbp]
\centering\includegraphics[width=\linewidth]{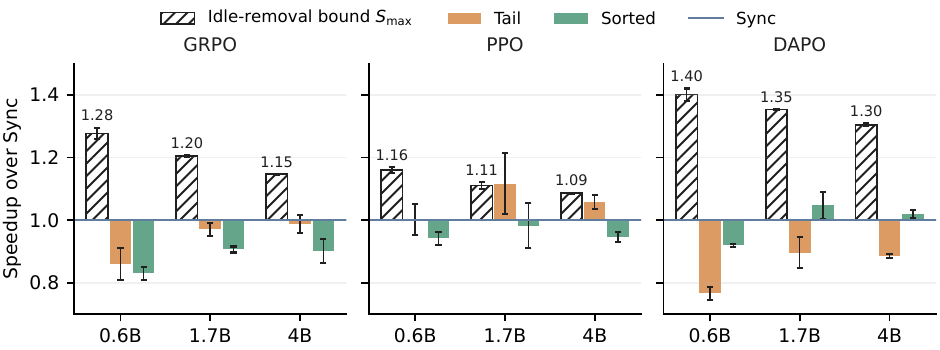}
\caption{Speedup over Sync at the default workload. Hatched bars show the idealized reference $S_{\max}$ of Eq.~\ref{eq:oracle}, and filled bars show measured Tail and Sorted speedups. Bars are means of three ratios matched by seed, and error bars show the SD over seeds. All mean speedups lie below the reference except 1.7B PPO--Tail, whose mean is raised by one slow Sync seed.}
\label{fig:idle_bound}
\end{figure*}

\textbf{The idealized speedup is 1.09--1.40$\times$ and shrinks with size.} The idle-removal scenario yields a speedup of 1.09--1.40$\times$ at the default workload, as Table~\ref{tab:idle_bound} and Figure~\ref{fig:idle_bound} show. The estimate is largest for DAPO, at 1.30--1.40$\times$, whose dynamic sampling generates the most tokens per update. It is smallest for PPO, at 1.09--1.16$\times$, whose critic gives training its largest share of the update, 71--84\%. For every algorithm, the estimate shrinks from 0.6B to 4B as the share of training grows, and it grows with the response limit. In the single-seed sweeps, it is 1.04--1.24$\times$ at a 1K limit and 1.16--1.83$\times$ at 4K. Request idle differs from GPU idle. In Sync runs, the GPU runs no kernel during only 0.5--3.1\% of the generation window, measured over the steady steps of the whole run as Appendix~\ref{app:hwdef} defines. On one engine with continuous batching, long-tail requests can lower decode occupancy; improving that occupancy is one potential source of scheduling gains.

\textbf{Most measured speedups fall below the reference.} At the default workload, they reach 0.77--1.12$\times$ for Tail and 0.83--1.05$\times$ for Sorted. Of the 162 port runs matched to Sync by seed and workload, 161 fall short of $S_{\max}$. The exception is 1.7B PPO--Tail with seed 2, whose Sync baseline trains 20--25\% more slowly per accepted token than the other seeds, despite the port having a slower generation phase. At the default workload, $O_{\mathrm{port}}$ is 33--155 seconds per update, except for PPO--Tail at 1.7B and 4B, at $-2.0$ and 9.6 seconds.

\textbf{Additional generation work accounts for most of the observed slowdowns.} Because $O_{\mathrm{port}}=(t_{\mathrm{port}}-t_{\mathrm{Sync}})+T_{\mathrm{idle}}$, a port as fast as Sync sits $T_{\mathrm{idle}}$ above the reference time. We split $t_{\mathrm{port}}-t_{\mathrm{Sync}}$ by phase and write the change in generation time as $(W_g^{\mathrm{port}}-W_g^{\mathrm{Sync}})\,r_{\mathrm{Sync}}+W_g^{\mathrm{port}}(r_{\mathrm{port}}-r_{\mathrm{Sync}})$, with $W_g$ from Section~\ref{sec:workmodel} and $r$ the generation seconds per TFLOP. The first term prices the extra work at the rate of Sync. The second captures changes in time per unit of generation work, including effects of scheduling and execution overhead; it does not isolate recovered idle time. The saving attributed to the rate term is at most 36\% of $T_{\mathrm{idle}}$, for 4B PPO--Tail, and is a net loss for four of the six ports at 0.6B. The remaining gap to the idle-removal reference exceeds the extra-work contribution in 12 of 18 port cells. In the first-50 window, Tail attempts 1.27--1.50$\times$ the response tokens of Sync, and Sorted attempts 1.01--1.58$\times$. DAPO--Sorted adds the least because it stops once $P$ groups are accepted and never generates the surplus groups of DAPO--Sync, as Appendix~\ref{app:ports} describes. At the rate of Sync, the extra work costs 2--91 seconds per update and accounts for at least 58\% of the slowdown in each of the 13 port cells that are slower than Sync. Training changes by $-42$ to $+2$ seconds per update. PPO--Tail trains on 10--15\% fewer accepted response tokens in the first-50 window and saves 14--32 seconds per update in training, or 42 seconds at 1.7B, where the slow Sync seed inflates the saving. This saving reflects reduced training work rather than recovered request idle. It also makes PPO--Tail the only port whose seed-mean default speedup is at least 1.00 at every size.

At the default workload, the idealized idle-removal speedup is 1.09--1.40$\times$, and the rate-term savings correspond to at most 36\% of the estimated idle budget. The work-rate decomposition attributes most of the observed slowdowns to additional generation work. Tail oversamples by 1.25$\times$, as in RollPacker, and Sorted regenerates aborted responses from scratch, as in the fully on-policy mode of SortedRL. Per unit of generation work, our ports cost at most 8.5 seconds per update more than Sync at 0.6B and less at 1.7B and 4B, although this comparison does not isolate implementation overhead. The partial mode of SortedRL, which we did not port, resumes aborted responses instead of regenerating them and would remove part of the extra work of Sorted. The speculative extras of Tail would remain.

\begin{table*}[htbp]
\centering\footnotesize
\caption{Idealized idle-removal reference at the default workload, first-50 window, seed means. T\textsubscript{idle}, T\textsubscript{oracle}, and O are seconds per update, from Eqs.~\ref{eq:tidle} and~\ref{eq:oracle}. Speedup is $t_{\mathrm{Sync}}/t_{\mathrm{port}}$ matched by seed. Attempted gives the response tokens of Tail and Sorted relative to Sync. 4B runs use two GPUs.}
\label{tab:idle_bound}
\fitwidth{\begin{tabular}{llrrrrrrrrrrrr}
\toprule
 & & \multicolumn{5}{c}{Sync} & \multicolumn{3}{c}{Tail} & \multicolumn{3}{c}{Sorted} & \\
\cmidrule(lr){3-7}\cmidrule(lr){8-10}\cmidrule(lr){11-13}
Size & Algorithm & s/update & I\textsubscript{req} (\%) & T\textsubscript{idle} & T\textsubscript{oracle} & S\textsubscript{max} & s/update & Speedup & O & s/update & Speedup & O & Attempted \\
\midrule
0.6B & GRPO & 168.1 & 51.2 & 36.4 & 131.7 & 1.28 & 195.8 & 0.86 & 64.1 & 202.6 & 0.83 & 70.9 & 1.45/1.42 \\
0.6B & PPO & 237.0 & 50.1 & 32.8 & 204.2 & 1.16 & 236.9 & 1.00 & 32.7 & 251.8 & 0.94 & 47.6 & 1.27/1.34 \\
0.6B & DAPO & 214.1 & 47.3 & 61.3 & 152.8 & 1.40 & 279.7 & 0.77 & 126.9 & 233.0 & 0.92 & 80.2 & 1.49/1.09 \\
\midrule
1.7B & GRPO & 205.5 & 53.6 & 34.8 & 170.7 & 1.20 & 211.7 & 0.97 & 41.1 & 226.8 & 0.91 & 56.1 & 1.34/1.44 \\
1.7B & PPO & 327.6 & 53.5 & 32.3 & 295.4 & 1.11 & 293.4 & 1.12 & $-2.0$ & 333.4 & 0.98 & 38.1 & 1.28/1.42 \\
1.7B & DAPO & 303.6 & 51.8 & 79.2 & 224.4 & 1.35 & 338.9 & 0.90 & 114.5 & 289.8 & 1.05 & 65.4 & 1.42/1.01 \\
\midrule
4B & GRPO & 265.6 & 55.8 & 33.9 & 231.7 & 1.15 & 269.0 & 0.99 & 37.3 & 294.8 & 0.90 & 63.1 & 1.42/1.58 \\
4B & PPO & 413.7 & 55.5 & 32.6 & 381.1 & 1.09 & 390.7 & 1.06 & 9.6 & 437.1 & 0.95 & 55.9 & 1.35/1.56 \\
4B & DAPO & 426.5 & 53.8 & 99.4 & 327.1 & 1.30 & 482.1 & 0.88 & 155.1 & 418.5 & 1.02 & 91.4 & 1.50/1.03 \\
\bottomrule
\end{tabular}}
\end{table*}

\textbf{Comparison with published speedups.} Our ports implement the batch collection policies of RollPacker and SortedRL, rather than their complete systems: they omit RollPacker's reward scheduler, parallelism planner, and stream trainer~\citep{gao2026rollpacker}, and SortedRL's infrastructure for managing rollout state and retaining partial trajectories~\citep{zhang2026sortedrl}. Table~\ref{tab:published} places our results alongside the relevant published ablations and modes; the differing deployment scales, response limits, and phase composition preclude a direct comparison of end-to-end speedups. RollPacker reports step-time speedups, whereas SortedRL reports rollout throughput; on the latter metric, our Sorted port achieves 0.95--1.09$\times$ Sync's attempted response tokens per second of generation.

\begin{table*}[htbp]
\centering\footnotesize
\caption{Published speedups and the part comparable to our ports, which copy only the batch collection policies. Sources are Table 2 and Section 6.1 of~\citet{gao2026rollpacker} and Section 4.4.1 and Figure 5 of~\citet{zhang2026sortedrl}.}
\label{tab:published}
\begin{tabular}{@{}>{\raggedright\arraybackslash}p{1.6cm}>{\raggedright\arraybackslash}p{3.5cm}>{\raggedright\arraybackslash}p{3.5cm}>{\raggedright\arraybackslash}p{4.6cm}>{\raggedright\arraybackslash}p{1.9cm}@{}}
\toprule
System & Reported speedup & Part comparable to our ports & Setting & Metric \\
\midrule
RollPacker & 2.03/2.22/2.56$\times$ over verl, end to end & 1.30/1.48/2.21$\times$ with tail batching alone & Qwen2.5 7B/8K, 14B/16K, 32B/32K on 16/32/64 H800 & Step time \\
SortedRL & +39.5\% in partial mode, which resumes aborted responses & +7.6\% in fully on-policy mode, on the SortedRL infrastructure & 8K limit, H100 and MI300X, GPU count not reported & Rollout tokens/s \\
Ours & Tail 0.77--1.12$\times$, Sorted 0.83--1.05$\times$ at the default workload & Policy ports only; idle-removal reference 1.09--1.40$\times$ & Qwen3 0.6B/1.7B/4B, 2K limit, one A100, two at 4B & Update time \\
\bottomrule
\end{tabular}
\end{table*}

\subsection{Forecasting: a one-size fit fails at 1.7B, a two-size fit achieves 12\% MAPE at 4B}
The 1.7B forecast applies the 0.6B fitted functions to 1.7B work derived from the architecture, carrying token counts from 0.6B, on one GPU with FSDP2 and offloading. We froze its model form, coefficients, source hashes, and predictions locally as a hash-recorded artifact before the first 1.7B run started, as detailed in Appendix~\ref{app:freeze}. The 4B forecast was fitted on the 162 runs of 0.6B and 1.7B and fixed before any 4B measurement was available, as documented in Appendix~\ref{app:freeze}. Three differences matter for reading its errors, detailed in Appendix~\ref{app:layout4b}. First, it fits intercepts, the $\beta\ge0$ terms in Eq.~\ref{eq:model}, which both sizes share and which are not divided by the GPU count. Second, it extrapolates each configuration's token counts with log tokens linear in log parameters. Third, it assumes a two-GPU parallel efficiency of 0.85. In Table~\ref{tab:size_cost}, \emph{Pred.}\ is the \emph{ex ante} forecast, \emph{Linear} scales 0.6B time by parameter count, with its 4B version described in the caption, and \emph{Cond.}\ applies the same fixed functions to the target's measured token work. We scored each size once after all its runs finished, without refitting the \emph{ex ante} values. Table~\ref{tab:q3} summarizes the scores, with full details in Appendices~\ref{app:freeze}, \ref{app:secondary}, and~\ref{app:score4b}.

\begin{table*}[htbp]
\centering\small
\caption{Cross-size update cost at the default workload in the first-50 window, excluding startup, checkpointing, and evaluation. 0.6B shows measured mean $\pm$ SD. Pred.\ is the \emph{ex ante} forecast. The 1.7B forecast was frozen before the first 1.7B run, and the 4B forecast was fitted on 0.6B and 1.7B. Linear extrapolates by parameter count from 0.6B. For 4B, it uses 0.6B and 1.7B and divides by two GPUs. Meas.\ is the target mean, with SDs in Table~\ref{tab:sizeconfigs}. Linear speedups use seed-mean times, and 0.6B Meas.\ speedups average seed-matched ratios. A dash means unavailable. For 4B, Linear covers only GRPO and DAPO Sync.}
\label{tab:size_cost}
\fitwidth{\begin{tabular}{llrrrrrrr}
\toprule
 &  & 0.6B & \multicolumn{3}{c}{1.7B} & \multicolumn{3}{c}{4B} \\
\cmidrule(lr){3-3}\cmidrule(lr){4-6}\cmidrule(lr){7-9}
Algorithm & Schedule & Meas. & Pred. & Linear & Meas. & Pred. & Linear & Meas. \\
\midrule
\multicolumn{9}{l}{\emph{(a) Seconds per update, default workload (first-50 window)}} \\
GRPO & Sync & $168.1 \pm 4.3$ & 471.9 & 485.2 & 205.5 & 270.7 & 141.0 & 265.6 \\
GRPO & Tail & $195.8 \pm 7.0$ & 556.5 & 565.2 & 211.7 & 279.1 & -- & 269.0 \\
GRPO & Sorted & $202.6 \pm 1.0$ & 574.0 & 584.7 & 226.8 & 296.9 & -- & 294.8 \\
PPO & Sync & $237.0 \pm 5.5$ & 668.0 & 684.1 & 327.6 & 420.2 & -- & 413.7 \\
PPO & Tail & $236.9 \pm 6.4$ & 668.7 & 683.8 & 293.4 & 422.1 & -- & 390.7 \\
PPO & Sorted & $251.8 \pm 7.6$ & 726.1 & 726.9 & 333.4 & 442.3 & -- & 437.1 \\
DAPO & Sync & $214.1 \pm 2.7$ & 596.0 & 618.0 & 303.6 & 425.9 & 243.4 & 426.5 \\
DAPO & Tail & $279.7 \pm 6.3$ & 783.0 & 807.5 & 338.9 & 473.1 & -- & 482.1 \\
DAPO & Sorted & $233.0 \pm 3.6$ & 658.1 & 672.5 & 289.8 & 416.5 & -- & 418.5 \\
\midrule
\multicolumn{9}{l}{\emph{(b) Matched speedup $t_{\mathrm{Sync}}/t_{\mathrm{schedule}}$, default workload}} \\
GRPO & Tail & $0.860 \pm 0.050$ & 0.848 & 0.858 & 0.970 & 0.970 & -- & 0.988 \\
GRPO & Sorted & $0.830 \pm 0.022$ & 0.822 & 0.830 & 0.906 & 0.912 & -- & 0.901 \\
PPO & Tail & $1.001 \pm 0.050$ & 0.999 & 1.000 & 1.117 & 0.996 & -- & 1.059 \\
PPO & Sorted & $0.941 \pm 0.020$ & 0.920 & 0.941 & 0.982 & 0.950 & -- & 0.947 \\
DAPO & Tail & $0.766 \pm 0.022$ & 0.761 & 0.765 & 0.896 & 0.900 & -- & 0.885 \\
DAPO & Sorted & $0.919 \pm 0.004$ & 0.906 & 0.919 & 1.047 & 1.022 & -- & 1.019 \\
\bottomrule
\end{tabular}
}
\end{table*}

\begin{figure*}[htbp]
\centering\includegraphics[width=\linewidth]{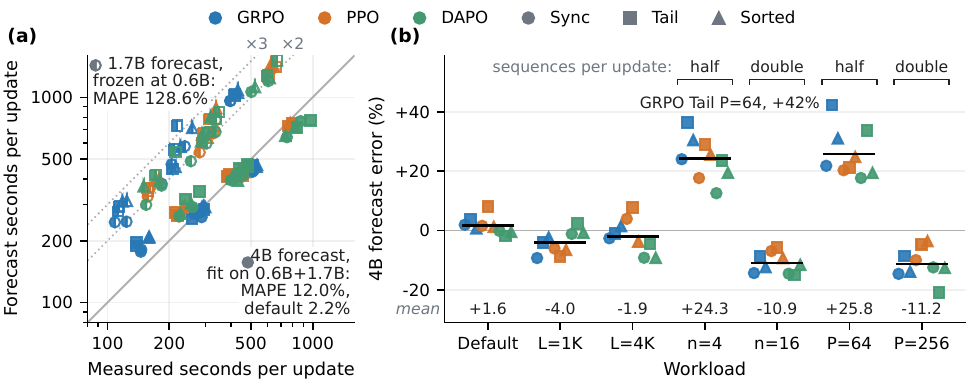}
\caption{Forecast versus measured seconds per update for all 126 configurations at 1.7B and 4B. Color marks algorithm, marker marks schedule, half-filled is 1.7B, and filled is 4B. (a) The 1.7B forecast, frozen at 0.6B before any 1.7B run, predicts times that are 1.9--3.3$\times$ the measured values in every configuration, with 128.6\% MAPE. Dotted guides mark 2$\times$ and 3$\times$. The \emph{ex ante} 4B forecast, fitted on 0.6B and 1.7B, has 12.0\% MAPE overall and 2.2\% on the nine default configurations. (b) Signed 4B error, 100\,(forecast/measured $-$ 1), by workload. Column means are $+24.3\%$ and $+25.8\%$ when sequences per update are halved ($n=4$, $P=64$), $-10.9\%$ and $-11.2\%$ when doubled ($n=16$, $P=256$), and $-4.0\%$ to $+1.6\%$ for default and response limit workloads. Error peaks at $+42.4\%$ for GRPO Tail at $P=64$.}
\label{fig:forecast_vs_measured}
\end{figure*}

\paragraph{1.7B: the single-size fit overestimates all update times.} The frozen forecast predicts update times that are 1.92--3.33$\times$ the measured values in every configuration, as Figure~\ref{fig:forecast_vs_measured}a shows. The geometric mean ratio is 2.27, and MAPE is 128.6\%, peaking at 233.2\% for GRPO Tail at $L_{\max}=$4K. Linear fares slightly worse with 140.1\% MAPE. Both rank configuration costs well, with Spearman correlations of 0.981 versus 0.976. The forecast is no better than Linear for scheduler speedups, with MAE 0.094 versus 0.089 and 31 versus 34 of 42 directions correct. Secondary forecasts are closer: request idle MAE is 4.2 percentage points, and training allocator peaks are within 0.05\% in every configuration.

\paragraph{Why the first fit was wrong.} The geometric mean forecast-to-measurement ratio is 3.07$\times$ for generation and 1.80$\times$ for training, as shown in Figure~\ref{fig:forecast_phase_error} and Appendix~\ref{app:score4b}. Reusing 0.6B token counts explains little: conditional MAPE remains 100.7\% with measured 1.7B tokens. The main error is the slope. A single-size fit with zero intercept fixes time per FLOP, so forecast time scales with work derived from the architecture, which is 2.7--2.9 times larger at 1.7B for the same tokens. Yet measured generation time per attempted response token barely changed, at a median of 89.6 versus 94.4\,$\mu$s. Update time rose by a median of 1.23$\times$ compared with a 2.89$\times$ parameter ratio, as analyzed in Appendix~\ref{app:why17}.

\paragraph{4B: the two-size fit achieves 12\% MAPE.} Across all 63 configurations, the 4B forecast has 12.0\% MAPE. MAPE is 2.2\% on the nine defaults and 13.6\% on the 54 sweeps, with a peak error of 42.4\% for GRPO Tail at $P=64$. Spearman is 0.956, speedup MAE is 0.043 with 30 of 42 directions correct, and the training allocator peak is within 1\%, as reported in Appendix~\ref{app:secondary}. It also anticipated DAPO Sync overtaking PPO Sync in default update cost at 4B. The forecast was 425.9 versus 420.2 s, and the measurement was 426.5 versus 413.7 s. Scored individually, the 27 core runs have 2.5\% MAPE, as detailed in Appendix~\ref{app:score4b}. Remaining errors vary systematically with sequences per update, as Figure~\ref{fig:forecast_vs_measured}b shows. Sweeps halving this count ($n=4$, $P=64$) are overestimated by 12.6--42.4\%, and those doubling it ($n=16$, $P=256$) are underestimated by 3.6--20.9\%, as expected if the shared intercepts are too large. Response limit sweeps remain within 10\%. Overall accuracy also masks offsetting phase errors, shown in Figure~\ref{fig:forecast_phase_error}: the ratio of forecast to measured time is 1.37$\times$ for generation and 0.90$\times$ for training. In the Cond.\ setting, which uses measured 4B tokens, MAPE rises to 15.4\%, and the asymmetry persists. The residual 4B error points to the intercepts or the assumed two-GPU efficiency, as discussed in Appendix~\ref{app:score4b}.

\section{Limitations}\label{sec:limits}
We measure one model family, Qwen3, at three sizes: 0.6B, 1.7B, and 4B. The planned 8B experiments were not conducted because of limited GPU access, so cross-size evaluation ends at 4B (Appendix~\ref{app:changes}). The 4B runs use two GPUs, which confounds size with layout. We analyze 0.6B in depth and use one task family, one GPU type, and short training horizons. Absolute times depend on the machine. On a dedicated A100, 12 Sync configurations at 0.6B took a median 7.7\% less time per update, as Section~\ref{sec:ablation} shows. We timed 1.7B and 4B only on the shared node, where same-seed reruns at 0.6B differ by 6.19\% RMS, or 2.17\% after work normalization, as Section~\ref{sec:retiming} reports. The first-50 window characterizes early-run update cost and token work rather than whole-run cost. As Appendix~\ref{app:limits} details, first-50 time $\times$ 100 undercounts GPU-hours over 100 updates by 3.25\% overall and overstates Tail speedups over Sync by 0.92--8.34\%. Sweeps use a single seed. Selecting by completion can alter quality even with complete on-policy groups. Request idle includes queueing. Neither request idle nor utilization idle measures SM idle. Work estimates approximate attention via aggregate lengths and omit some kernel and padding details. Longer horizons, other inference topologies, and a third fitted size are next steps.

\section{Conclusion}
A reward curve indexed by updates does not directly reveal the systems cost of RL post-training. In our experiments, lower request idle often accompanies higher update time, while high GPU utilization at 0.6B coexists with 30.5--51.2\% request idle. Parameter count also overstates cost growth from 0.6B to 1.7B: parameters increase by 2.89$\times$, but update time increases by a median of 1.23$\times$. Phase-level accounting of attempted generation work and accepted training work helps explain these differences.

At the default workload, PPO Sync costs 1.4--1.6$\times$ as much per update as GRPO Sync, and DAPO Sync costs 1.3--1.6$\times$ as much. Four of six scheduler ports are slower than Sync at every size. Across the tested configurations, the ports achieve speedups of up to 1.12$\times$; the range of scheduling effects narrows as training accounts for a larger share of the update. At the default workload, the idealized idle-removal scenario yields speedups of 1.09--1.40$\times$ (Section~\ref{sec:idlebound}), rather than a general upper bound on scheduling gains.

Using observed token-work features, the cost model achieves 3.45\% MAPE on held-out workload configurations at 0.6B. Fitted only at 0.6B, it predicts 1.7B costs that are 1.9--3.3$\times$ the measured values. Fitted on 0.6B and 1.7B, the \emph{ex ante} forecast for the two-GPU 4B configuration achieves 12.0\% MAPE overall and 2.2\% at the default workload, although generation and training errors partly offset. The reported training-memory forecasts are within 1\% for the configurations covered. These results support budgeting generation and training work separately, accounting for both attempted and accepted tokens, and validating cost models across more than one model size before extrapolating.

% End of the main body (Introduction--Conclusion); its page is read from main.aux.
\label{page:endbody}

% Page 10: statements, on a page of their own.
\clearpage
\phantomsection\label{page:statements}
\section*{Reproducibility Statement}
\textbf{Artifacts.} The 0.6B analysis uses the October 18, 2026, 11:52 CST snapshot of 81 original completed formal runs with complete update counts and final core evaluations. The 1.7B and 4B rows, with 81 runs each, come from the checksummed collection in \texttt{data/live\_progress.json}. The arXiv source contains the manuscript, generated tables, and figures. Run summaries, derived CSVs, generation scripts, and copies of the 1.7B and 4B forecast artifacts with paths redacted form a supplementary archive, listed in Table~\ref{tab:files}. Its Python scripts rebuild every table and figure without the training server, and checksums link inputs to the paper. No bundled file contains server paths or usernames. The unmodified JSON files, whose hashes the manifests record, stay on the training server and are available on request. The archive contains no checkpoints or raw problem text. The training code, scheduler ports, accounting patches, and analysis scripts are available at \url{https://github.com/X0X0X00/beyond-the-reward-curve} under the Apache 2.0 license.

\textbf{Forecast inputs.} \texttt{data/frozen\_1.7b/} stores a version of the write-once 1.7B forecast with paths redacted, whose original has SHA-256 prefix \texttt{ece503fe7ede322a}, along with its input snapshots and a manifest recording the hashes and redaction rule. \texttt{data/frozen\_4b/} stores equivalent files for the 4B forecast, whose original has SHA-256 prefix \texttt{87228a35d8cf0f72}. This forecast was fitted on 0.6B and 1.7B and fixed before any 4B measurement was available, as detailed in Appendix~\ref{app:freeze}.

\textbf{Code, configuration, and logs.} Appendix~\ref{app:protocol} lists the software stack, verl 0.9.1 with local scheduler and accounting changes. Section~\ref{sec:training} and Appendix~\ref{app:training} give the training and evaluation settings, and Section~\ref{sec:window} gives the step selection rules. Metadata for each attempt records code and configuration, and source hashes accompany the exported analysis. We keep the training logs of each run and the launch queue logs private on the training server.

\textbf{Checkpoints.} We release model checkpoints separately on the Hugging Face Hub under a CC BY-NC 4.0 license, with gated access that requires manual approval. Every saved checkpoint of the formal and re-timing 0.6B runs is at \url{https://huggingface.co/ZHEN-04/Scaling-RL-0.6B}, and 1.7B checkpoints are at \url{https://huggingface.co/ZHEN-04/Scaling-RL-1.7B}. Final weights only, from update 100 for core runs and update 50 for sweeps, for all 81 4B runs are at \url{https://huggingface.co/ZHEN-04/Scaling-RL-4B}.

\textbf{GPU-hours.} Recorded GPU-hours equal attributed wall time in hours times the run's GPU count, which is one at 0.6B and 1.7B and two at 4B. As Section~\ref{sec:window} explains, this total includes validation, checkpointing, startup, and failed attempts. Formal run summaries report 418.4 GPU-hours at 0.6B, 492.9 at 1.7B, and 1,303.8 at 4B. These totals include 28.3, 23.8, and 37.2 GPU-hours across 20, 13, and 10 failed attempts in ultimately completed runs. Pilots, probes, archived nonformal jobs, and repeated measurements are excluded, as detailed in Appendix~\ref{app:quality06}. The 4B failed attempts include the two sampling cap hits: DAPO Tail seed 1 at 18.6 GPU-hours and DAPO Tail at $n=4$ at 4.3 GPU-hours, detailed in Appendix~\ref{app:caphit}. Launch scheduler records also cover pilots, re-timing runs, and evaluation jobs, while omitting layout efficiency probes and jobs without a recorded end. They total 2,335.9 GPU-hours, a lower bound for the project. The ablation on a dedicated GPU used 32.4 GPU-hours on one rented A100 PCIe 40GB, including MATH-500 evaluation.

\section*{Ethics Statement}
This study measures language model training costs on public mathematics problems. It involves no human subjects, user data, or personal data. We use the public Qwen3 base checkpoints~\citep{yang2025qwen3}, released under the Apache 2.0 license. Training and validation problems come from MATH~\citep{hendrycks2021math}, and final evaluation uses MATH-500~\citep{lightman2024verify}. Both are public and released under the MIT license. We ran experiments on A100 40GB GPUs, using one per run at 0.6B and 1.7B and two at 4B, and report recorded GPU-hours per run in Tables~\ref{tab:allruns} and~\ref{tab:live}. The released checkpoints are fine-tuned from these base models for mathematical reasoning, evaluated only for mathematical reasoning accuracy, and distributed under a CC BY-NC 4.0 license with gated access that requires manual approval.
\section*{Acknowledgments}
We thank Shuaiqian Shi and Xinyan Hu for their help with this project.

\clearpage
\phantomsection\label{page:refs}
\bibliographystyle{plainnat}
\bibliography{references}

\begin{thebibliography}{24}
\providecommand{\natexlab}[1]{#1}
\providecommand{\url}[1]{\texttt{#1}}
\expandafter\ifx\csname urlstyle\endcsname\relax
  \providecommand{\doi}[1]{doi: #1}\else
  \providecommand{\doi}{doi: \begingroup \urlstyle{rm}\Url}\fi

\bibitem[Bian et~al.(2026)Bian, Yu, Venkataraman, and
  Park]{bian2026architecture}
Song Bian, Tao Yu, Shivaram Venkataraman, and Youngsuk Park.
\newblock Scaling laws meet model architecture: Toward inference-efficient
  {LLMs}.
\newblock In \emph{International Conference on Learning Representations
  (ICLR)}, 2026.

\bibitem[Chowdhery et~al.(2023)Chowdhery, Narang, Devlin, Bosma, Mishra,
  Roberts, Barham, Chung, Sutton, Gehrmann, et~al.]{chowdhery2023palm}
Aakanksha Chowdhery, Sharan Narang, Jacob Devlin, Maarten Bosma, Gaurav Mishra,
  Adam Roberts, Paul Barham, Hyung~Won Chung, Charles Sutton, Sebastian
  Gehrmann, et~al.
\newblock {PaLM}: Scaling language modeling with pathways.
\newblock \emph{Journal of Machine Learning Research}, 24\penalty0
  (240):\penalty0 1--113, 2023.

\bibitem[Dao(2024)]{dao2024flashattention}
Tri Dao.
\newblock {FlashAttention-2}: Faster attention with better parallelism and work
  partitioning.
\newblock In \emph{International Conference on Learning Representations
  (ICLR)}, 2024.

\bibitem[Fu et~al.(2025)Fu, Gao, Shen, Zhu, Mei, He, Xu, Wei, Mei, Wang, Yang,
  Yuan, and Wu]{fu2025areal}
Wei Fu, Jiaxuan Gao, Xujie Shen, Chen Zhu, Zhiyu Mei, Chuyi He, Shusheng Xu,
  Guo Wei, Jun Mei, Jiashu Wang, Tongkai Yang, Binhang Yuan, and Yi~Wu.
\newblock {AReaL}: A large-scale asynchronous reinforcement learning system for
  language reasoning.
\newblock In \emph{Advances in Neural Information Processing Systems
  (NeurIPS)}, 2025.

\bibitem[Gao et~al.(2026)Gao, Zhao, An, Wu, Cao, Xiong, Huang, Wang, Yang, Su,
  Wang, Qu, Zheng, and Wang]{gao2026rollpacker}
Wei Gao, Yuheng Zhao, Dakai An, Tianyuan Wu, Lunxi Cao, Shaopan Xiong,
  Ju~Huang, Weixun Wang, Siran Yang, Wenbo Su, Jiamang Wang, Lin Qu, Bo~Zheng,
  and Wei Wang.
\newblock {RollPacker}: Taming long-tail rollouts for {RL} post-training with
  tail batching.
\newblock In \emph{23rd USENIX Symposium on Networked Systems Design and
  Implementation (NSDI)}, 2026.

\bibitem[Gholipour et~al.(2026)Gholipour, Assuncao, Singh, Yu, Buyya,
  Gascon-Samson, Fan, Zhang, Xu, Yao, and Bai]{gholipour2026taxonomy}
Niloofar Gholipour, Marcos Assuncao, Gursimran Singh, Timothy Yu, Rajkumar
  Buyya, Julien Gascon-Samson, Zhenan Fan, Yong Zhang, Xiaojie Xu, Yaqiang Yao,
  and Xiaolong Bai.
\newblock Rollout efficiency in reinforcement learning for reasoning large
  language models: A taxonomy and future directions.
\newblock \emph{arXiv preprint arXiv:2609.25463}, 2026.
\newblock URL \url{https://arxiv.org/abs/2609.25463}.

\bibitem[Guo et~al.(2025)Guo, Yang, Zhang, Song, Wang, Zhu,
  et~al.]{guo2025deepseekr1}
Daya Guo, Dejian Yang, Haowei Zhang, Junxiao Song, Peiyi Wang, Qihao Zhu,
  et~al.
\newblock {DeepSeek-R1} incentivizes reasoning in {LLMs} through reinforcement
  learning.
\newblock \emph{Nature}, 645\penalty0 (8081):\penalty0 633--638, 2025.

\bibitem[Hendrycks et~al.(2021)Hendrycks, Burns, Kadavath, Arora, Basart, Tang,
  Song, and Steinhardt]{hendrycks2021math}
Dan Hendrycks, Collin Burns, Saurav Kadavath, Akul Arora, Steven Basart, Eric
  Tang, Dawn Song, and Jacob Steinhardt.
\newblock Measuring mathematical problem solving with the {MATH} dataset.
\newblock In \emph{NeurIPS Datasets and Benchmarks Track}, 2021.

\bibitem[Khatri et~al.(2026)Khatri, Madaan, Tiwari, Bansal, Duvvuri, Zaheer,
  Dhillon, Brandfonbrener, and Agarwal]{khatri2026scalerl}
Devvrit Khatri, Lovish Madaan, Rishabh Tiwari, Rachit Bansal, Sai~Surya
  Duvvuri, Manzil Zaheer, Inderjit~S. Dhillon, David Brandfonbrener, and
  Rishabh Agarwal.
\newblock The art of scaling reinforcement learning compute for {LLMs}.
\newblock In \emph{International Conference on Learning Representations
  (ICLR)}, 2026.

\bibitem[Kwon et~al.(2023)Kwon, Li, Zhuang, Sheng, Zheng, Yu, Gonzalez, Zhang,
  and Stoica]{kwon2023pagedattention}
Woosuk Kwon, Zhuohan Li, Siyuan Zhuang, Ying Sheng, Lianmin Zheng, Cody~Hao Yu,
  Joseph~E. Gonzalez, Hao Zhang, and Ion Stoica.
\newblock Efficient memory management for large language model serving with
  {PagedAttention}.
\newblock In \emph{Proceedings of the 29th Symposium on Operating Systems
  Principles (SOSP)}, 2023.

\bibitem[Lightman et~al.(2024)Lightman, Kosaraju, Burda, Edwards, Baker, Lee,
  Leike, Schulman, Sutskever, and Cobbe]{lightman2024verify}
Hunter Lightman, Vineet Kosaraju, Yuri Burda, Harri Edwards, Bowen Baker, Teddy
  Lee, Jan Leike, John Schulman, Ilya Sutskever, and Karl Cobbe.
\newblock Let's verify step by step.
\newblock In \emph{International Conference on Learning Representations
  (ICLR)}, 2024.

\bibitem[Nimmaturi et~al.(2025)Nimmaturi, Bhargava, Ghosh, George, and
  Dutta]{nimmaturi2025grpo}
Datta Nimmaturi, Vaishnavi Bhargava, Rajat Ghosh, Johnu George, and Debojyoti
  Dutta.
\newblock Predictive scaling laws for efficient {GRPO} training of large
  reasoning models.
\newblock \emph{arXiv preprint arXiv:2507.18014}, 2025.
\newblock URL \url{https://arxiv.org/abs/2507.18014}.

\bibitem[Ouyang et~al.(2022)Ouyang, Wu, Jiang, Almeida, Wainwright, Mishkin,
  Zhang, Agarwal, Slama, Ray, et~al.]{ouyang2022instructgpt}
Long Ouyang, Jeff Wu, Xu~Jiang, Diogo Almeida, Carroll~L. Wainwright, Pamela
  Mishkin, Chong Zhang, Sandhini Agarwal, Katarina Slama, Alex Ray, et~al.
\newblock Training language models to follow instructions with human feedback.
\newblock In \emph{Advances in Neural Information Processing Systems
  (NeurIPS)}, 2022.

\bibitem[Schulman et~al.(2017)Schulman, Wolski, Dhariwal, Radford, and
  Klimov]{schulman2017ppo}
John Schulman, Filip Wolski, Prafulla Dhariwal, Alec Radford, and Oleg Klimov.
\newblock Proximal policy optimization algorithms.
\newblock \emph{arXiv preprint arXiv:1707.06347}, 2017.
\newblock URL \url{https://arxiv.org/abs/1707.06347}.

\bibitem[Shao et~al.(2024)Shao, Wang, Zhu, Xu, Song, Bi, Zhang, Zhang, Li, Wu,
  and Guo]{shao2024deepseekmath}
Zhihong Shao, Peiyi Wang, Qihao Zhu, Runxin Xu, Junxiao Song, Xiao Bi, Haowei
  Zhang, Mingchuan Zhang, Y.~K. Li, Y.~Wu, and Daya Guo.
\newblock {DeepSeekMath}: Pushing the limits of mathematical reasoning in open
  language models.
\newblock \emph{arXiv preprint arXiv:2402.03300}, 2024.
\newblock URL \url{https://arxiv.org/abs/2402.03300}.

\bibitem[Sheng et~al.(2025)Sheng, Zhang, Ye, Wu, Zhang, Zhang, Peng, Lin, and
  Wu]{sheng2025hybridflow}
Guangming Sheng, Chi Zhang, Zilingfeng Ye, Xibin Wu, Wang Zhang, Ru~Zhang,
  Yanghua Peng, Haibin Lin, and Chuan Wu.
\newblock {HybridFlow}: A flexible and efficient {RLHF} framework.
\newblock In \emph{Proceedings of the Twentieth European Conference on Computer
  Systems (EuroSys)}, 2025.

\bibitem[Tan et~al.(2026)Tan, Geng, Yu, Zhang, et~al.]{tan2026scaling}
Zelin Tan, Hejia Geng, Xiaohang Yu, Mulei Zhang, et~al.
\newblock Scaling behaviors of {LLM} reinforcement learning post-training: An
  empirical study in mathematical reasoning.
\newblock In \emph{Proceedings of the 64th Annual Meeting of the Association
  for Computational Linguistics (ACL)}, pages 31300--31319, 2026.

\bibitem[Wang et~al.(2025)Wang, Xiong, Chen, Gao, et~al.]{wang2025roll}
Weixun Wang, Shaopan Xiong, Gengru Chen, Wei Gao, et~al.
\newblock Reinforcement learning optimization for large-scale learning: An
  efficient and user-friendly scaling library.
\newblock \emph{arXiv preprint arXiv:2506.06122}, 2025.
\newblock URL \url{https://arxiv.org/abs/2506.06122}.

\bibitem[Yang et~al.(2025)Yang, Li, Yang, Zhang, et~al.]{yang2025qwen3}
An~Yang, Anfeng Li, Baosong Yang, Beichen Zhang, et~al.
\newblock {Qwen3} technical report.
\newblock \emph{arXiv preprint arXiv:2505.09388}, 2025.
\newblock URL \url{https://arxiv.org/abs/2505.09388}.

\bibitem[Yu et~al.(2025)Yu, Zhang, Zhu, Yuan, et~al.]{yu2025dapo}
Qiying Yu, Zheng Zhang, Ruofei Zhu, Yufeng Yuan, et~al.
\newblock {DAPO}: An open-source {LLM} reinforcement learning system at scale.
\newblock In \emph{Advances in Neural Information Processing Systems
  (NeurIPS)}, 2025.

\bibitem[Yue et~al.(2025)Yue, Yuan, Yu, Zuo, Zhu, et~al.]{yue2025vapo}
Yu~Yue, Yufeng Yuan, Qiying Yu, Xiaochen Zuo, Ruofei Zhu, et~al.
\newblock {VAPO}: Efficient and reliable reinforcement learning for advanced
  reasoning tasks.
\newblock \emph{arXiv preprint arXiv:2504.05118}, 2025.
\newblock URL \url{https://arxiv.org/abs/2504.05118}.

\bibitem[Zhang et~al.(2026)Zhang, Jiang, Luo, Yang, Zhang, Shen, Li, Yang, Qiu,
  and You]{zhang2026sortedrl}
Yiqi Zhang, Huiqiang Jiang, Xufang Luo, Zhihe Yang, Chengruidong Zhang, Yifei
  Shen, Dongsheng Li, Yuqing Yang, Lili Qiu, and Yang You.
\newblock {SortedRL}: Accelerating {RL} training for {LLMs} through online
  length-aware scheduling.
\newblock \emph{arXiv preprint arXiv:2603.23414}, 2026.
\newblock URL \url{https://arxiv.org/abs/2603.23414}.

\bibitem[Zhong et~al.(2025)Zhong, Zhang, Song, Hu, Jin, Wu, Chen, Chen, Zhou,
  Wan, et~al.]{zhong2025streamrl}
Yinmin Zhong, Zili Zhang, Xiaoniu Song, Hanpeng Hu, Chao Jin, Bingyang Wu, Nuo
  Chen, Yukun Chen, Yu~Zhou, Changyi Wan, et~al.
\newblock {StreamRL}: Scalable, heterogeneous, and elastic {RL} for {LLMs} with
  disaggregated stream generation.
\newblock \emph{arXiv preprint arXiv:2504.15930}, 2025.
\newblock URL \url{https://arxiv.org/abs/2504.15930}.

\bibitem[Zhou et~al.(2025)Zhou, Li, Su, Ramesh, Zhu, Long, Zhao, Pan, Yu, Wang,
  et~al.]{zhou2025april}
Yuzhen Zhou, Jiajun Li, Yusheng Su, Gowtham Ramesh, Zilin Zhu, Xiang Long,
  Chenyang Zhao, Jin Pan, Xiaodong Yu, Ze~Wang, et~al.
\newblock {APRIL}: Active partial rollouts in reinforcement learning to tame
  long-tail generation.
\newblock \emph{arXiv preprint arXiv:2509.18521}, 2025.
\newblock URL \url{https://arxiv.org/abs/2509.18521}.

\end{thebibliography}
\clearpage
\appendix
\raggedbottom % appendix pages: no vertical stretching around floats and long tables
\phantomsection\label{page:appendix}
\section{Experimental Protocol Details}\label{app:protocol}
The stack uses Python 3.12.15, PyTorch 2.11.0+cu130, vLLM 0.24.0, FlashAttention 2.8.3, and verl 0.9.1 with local scheduler and accounting changes. Training uses full parameters, FP32 master weights, BF16 computation, gradient checkpointing, and CPU offload of parameters and optimizer states. Rollout uses tensor parallelism 1 and vLLM memory utilization 0.7. Metadata for each attempt records code and configuration, and source hashes accompany the exported analysis.

\subsection{Training and evaluation details}\label{app:training}
The actor uses a $10^{-6}$ learning rate, no learning rate warmup, weight decay 0.01, gradient clipping 1.0, and four minibatches per update with one PPO epoch. KL reward and loss are disabled. Training decoding uses temperature 1, top-$p$ 1, and no top-$k$ restriction. PPO uses a critic learning rate of $10^{-5}$, $\gamma=\lambda=1$, and no critic warmup. GRPO uses sequence-mean token-mean loss aggregation. PPO and DAPO use token-mean aggregation, so entropy statistics are comparable only within an algorithm or between PPO and DAPO. Seeds vary data order, actor data loading, and rollout sampling. PPO's critic data loader seed keeps its default in every PPO run, so PPO configurations differ across schedulers only in scheduler settings.

Online validation decodes up to each run's training response limit, so all runs trained at the default 2K limit validate at 2K, whereas the 18 response limit runs validate at 1K or 4K. Thus, the primary sweep quality number comes from offline greedy re-validation at a fixed 2K budget using vLLM on each response limit run's update 50 checkpoint. We report the online value at the run's own limit as a secondary ``quality at the trained limit.'' An equivalence check on the GRPO Sync seed 1 update 50 checkpoint gave 55.0\% offline versus 54.0\% online, a gap equal to the prespecified tolerance of about one point. The check covers one checkpoint, so 2K re-validated values may differ by this amount from online values. We do not adjust for it.

\subsection{DAPO rules of the scheduler ports}\label{app:ports}
For DAPO, each port keeps its source paper's rule without tuning. Tail follows RollPacker's tail batching rule~\citep{gao2026rollpacker}: long rounds run whenever the queue holds at least $P$ prompts, zero variance groups are filtered and never requeued, and short rounds top up the batch. In our port, every round also counts toward the sampling cap. DAPO Tail averages 50.7 long rounds per 100 updates, versus 20 for GRPO and PPO Tail. Sorted follows SortedRL's on-policy mode~\citep{zhang2026sortedrl} with our stopping rule: it halts generation once $P$ complete groups are accepted and thus never trains on surplus accepted groups, whereas DAPO Sync and Tail generate about 167 thousand surplus response tokens per update. Table~\ref{tab:tokens} reports these quantities, regenerated tokens, and prompts pending at each run's end. All formal Tail and Sorted rows use the corrected request result ordering implementation.

\section{Measurement Details}\label{app:measure}
\subsection{Hardware metrics}\label{app:hwdef}
We report the proposal's hardware metrics over each run's steady steps across the whole run, instead of the first-50 window. Steady steps are all updates after the warmup of each attempt, excluding stall steps. GPU utilization idle is $1-\overline{u}/100$, where $\overline{u}$ is the mean \texttt{nvidia-smi} utilization sampled in the step, generation, or training window. A GPU counts as busy whenever any kernel runs, so this metric does not measure SM idle. Hardware FLOP utilization (HFU) divides the executed FLOPs derived from the architecture in Appendix~\ref{app:work} by phase time and the 312 TFLOP/s BF16 peak. In verl, model FLOP utilization (MFU) counts $6N$ FLOPs per token plus an attention term and, as defined by \citet{chowdhery2023palm}, excludes recomputation. Generation throughput is attempted response tokens per generation second. KV allocation is the vLLM cache size at memory utilization 0.7, and reserved memory is the PyTorch allocator's reserved peak. For request idle in Eq.~\ref{eq:idle}, round coverage is 100\% for the exported rows. Port return timestamps may include reward or transfer delay. The request ledger of a port records the submission and return times, response tokens, and outcome of each request. Ledger diagnostics, exported separately, recompute request idle in two ways: with the full duration of each round as the denominator, called exact, and with requests ending at generation end instead of return, called endpoint. They also compare request idle with the agent loop timer on steps that have a single round.

\subsection{Run residual}\label{app:resid}
We define the phase residual $\epsilon_{r,p}=t_{r,p}-\hat\alpha_{a,s,p}W_{r,p}$ and the run residual
\begin{equation}
 e_r=\sum_p\epsilon_{r,p}=t_r-\hat t_r.
\label{eq:resid}
\end{equation}
The unfiltered residual absorbs model misspecification and run specific work omitted from $W$, such as padding and kernel choice. Across the 81 fitted originals, $e_r$ has mean $+1.33$ seconds, mean absolute value 6.84 seconds, and RMS 10.89 seconds. Its mean absolute relative residual $|e_r/\hat t_r|$ is 2.93\%. Section~\ref{sec:retiming} examines work-normalized differences across same-seed re-timing pairs.

\subsection{Work approximation}\label{app:work}
Let $L$ be the layer count, $d_a$ the attention width, and $N_a$ the actor matrix multiplication parameter count per token. Projections are derived from the architecture, including grouped query attention. With attempted response tokens $R_a$, unique prompt tokens $U$, estimated request count $q$, mean prompt length $\ell_p$, mean response length $\ell_r=R_a/q$, and unique prompt count $q_u=U/\ell_p$, generation work is
\begin{equation}
 W_g=2N_a(U+R_a)+2d_aLq_u\ell_p^2+4d_aLq(\ell_p\ell_r+\ell_r^2/2).
\end{equation}
Requests include resampling, speculative responses, and aborted work. For $B=Pn$ accepted sequences with $T$ total tokens and mean length $\ell$, the actor forward estimate is $F_a=2N_aT+2d_aLB\ell^2$. Training uses $W_t=5F_a$ for old policy forward computation and checkpointed forward and backward updates. PPO adds the analogous $5F_c$ critic term. Aggregate length formulas approximate sums of squared individual sequence lengths. They do not count executed FLOPs. The proxy for the other phase is $W_o=2N_{\mathrm{total}}$ bytes. For \model{}, with $L=28$, $d_a=2048$, $N_a=595{,}984{,}384$, and critic $N_c=440{,}402{,}944$, the work model counts $N_{\mathrm{total}}=596{,}042{,}752$ matrix, embedding, and layer norm weights, giving $W_o=1{,}192{,}085{,}504$ bytes $=1.192$\,GB. This count omits the 7,168 query and key norm weights, so the checkpoint holds 596,049,920 parameters. The omission changes $W_o$ by 0.001\% but affects no reported value. All coefficients have zero intercept in this one-size fit. Section~\ref{sec:workmodel} gives the fitted functions and Table~\ref{tab:coef} gives the slopes.

\section{Additional Results at 0.6B}\label{app:results06}
\subsection{Phase composition}\label{app:phases}
\begin{figure}[htbp]
\centering\includegraphics[width=\linewidth]{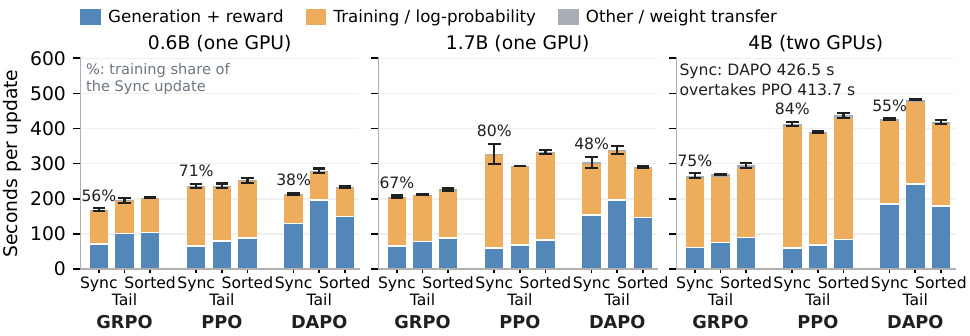}
\caption{Phase costs at the default workload across three model sizes, in wall seconds per update, using two GPUs at 4B. Bars show seed means, and error bars show the SD of the total. Percentages show training's share of the Sync update: from 0.6B to 4B, it rises from 56\% to 75\% for GRPO, 71\% to 84\% for PPO, and 38\% to 55\% for DAPO. Sync generation plus reward stays within 58.7--71.0\,s for GRPO and PPO and grows from 130 to 185\,s for DAPO. GRPO is cheapest under every schedule at every size, and under Sync, DAPO overtakes PPO at 4B at 426.5 versus 413.7\,s per update.}
\label{fig:cross_size_cost}
\end{figure}

Figure~\ref{fig:cross_size_cost} shows the 0.6B phase costs at the default workload from Section~\ref{sec:results06} and Table~\ref{tab:cost}, alongside the 1.7B and 4B costs from Section~\ref{sec:crosssize}, with values in Table~\ref{tab:size_phase}. Training includes log probability and value computation specific to each algorithm.

\subsection{Token and overhead accounting}\label{app:tokens}
Table~\ref{tab:tokens} details the token and overhead accounting behind Section~\ref{sec:results06}'s scheduling ratios. Because training time per accepted token stays within 6\% of Sync for every port, differences in the training phase track accepted token counts instead of efficiency per token. DAPO Sync and Tail draw about 330 fresh prompts per update to fill 128 accepted groups, while Sorted draws 259. Validation and checkpointing cost 1.0--1.5 and 0.4--0.8 GPU-minutes per core run, small relative to steady updates.

\begin{table}[htbp]
\centering\small\setlength{\tabcolsep}{4pt}
\caption{Token and overhead accounting for the core runs. Values are seed means over 100 updates. Length is mean trained response length. Attempted and accepted are response tokens per update. Regen.\ counts response tokens decoded when relaunching a deferred prompt, accepted or not, and Surplus counts accepted groups beyond the training batch. Fresh counts new prompts per update, and Pending counts prompts deferred and never trained by the end of a run. Sync never defers prompts, so its regenerated and pending counts are zero. Training time per million accepted prompt and response tokens uses the first-50 window. Validation and checkpointing are in GPU-minutes per run.}
\label{tab:tokens}
\fitwidth{\begin{tabular}{llrrrrrrrrrr}
\toprule
 & & Length & \multicolumn{4}{c}{Response tokens/update (k)} & \multicolumn{2}{c}{Prompts} & Training & \multicolumn{2}{c}{GPU-min/run} \\
\cmidrule(lr){4-7}\cmidrule(lr){8-9}\cmidrule(lr){11-12}
Algorithm & Schedule & tokens & Attempted & Accepted & Regen. & Surplus & Fresh & Pending & s/M tok & Val. & Ckpt. \\
\midrule
GRPO & Sync & 753 & 772 & 772 & 0 & 0 & 128 & 0 & 108 & 1.2 & 0.5 \\
GRPO & Tail & 778 & 1,181 & 796 & 230 & 0 & 128 & 0 & 109 & 1.5 & 0.4 \\
GRPO & Sorted & 789 & 1,132 & 808 & 825 & 0 & 128 & 0 & 108 & 1.3 & 0.4 \\
PPO & Sync & 702 & 719 & 719 & 0 & 0 & 128 & 0 & 204 & 1.2 & 0.8 \\
PPO & Tail & 640 & 974 & 655 & 193 & 0 & 128 & 0 & 215 & 1.3 & 0.8 \\
PPO & Sorted & 666 & 974 & 682 & 695 & 0 & 128 & 0 & 203 & 1.1 & 0.8 \\
DAPO & Sync & 627 & 1,647 & 642 & 0 & 167 & 328 & 0 & 113 & 1.0 & 0.5 \\
DAPO & Tail & 671 & 2,624 & 687 & 500 & 166 & 332 & 160 & 113 & 1.3 & 0.4 \\
DAPO & Sorted & 625 & 1,757 & 640 & 1,191 & 0 & 259 & 298 & 114 & 1.0 & 0.5 \\
\bottomrule
\end{tabular}
}
\end{table}

\subsection{Hardware utilization and memory}\label{app:memory}
\begin{figure}[htbp]
\centering\includegraphics[width=\linewidth]{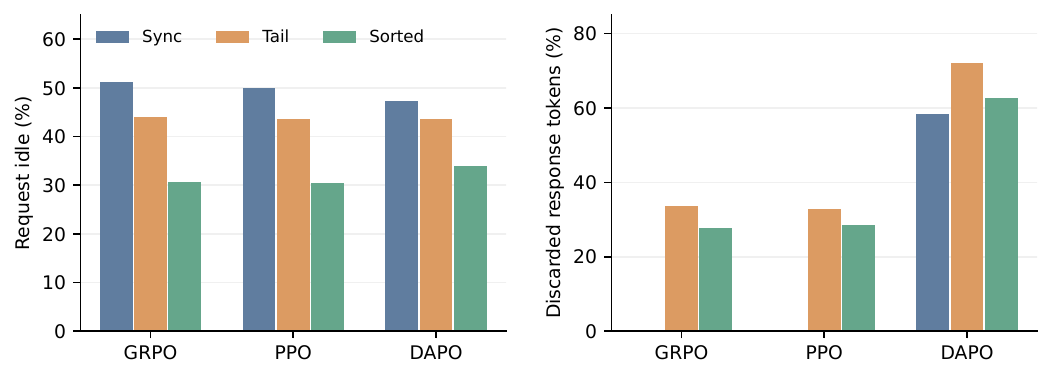}
\caption{Request idle and discarded response work for the 0.6B default workload. Lower request idle can coexist with more generated work and higher cost. Neither metric directly reflects GPU compute utilization.}
\label{fig:idle}
\end{figure}

Figure~\ref{fig:idle} plots request idle against discarded response work for the 0.6B core runs from Section~\ref{sec:results06}, and Table~\ref{tab:systems} reports the proposal's hardware metrics for these runs. GPU utilization idle per update ranges from 8.0\% for DAPO Tail to 17.3\% for PPO Sync. It is 0.6--2.4\% during generation and 23.0--26.2\% during training, when CPU offload is active. Utilization counts the device as busy when any kernel runs, missing the request level tail: generation is almost fully ``busy'' while request idle is 30.5--51.2\%. HFU is 4.5--5.1\% in generation, 17.4--19.3\% in training, and 8.6--14.0\% per update. Generation throughput is 10.7k--12.1k attempted response tokens per second. Memory use is similar across algorithms, as Table~\ref{tab:memory} shows: actor allocator peaks are 11.6\,GiB, reserved peaks are 12.3\,GiB, and device peaks are 34.7--35.6\,GiB, with a fixed vLLM KV allocation of 244,656 tokens, or 26.13\,GiB, at the 2K limit.

\begin{table}[htbp]
\centering\footnotesize\setlength{\tabcolsep}{3.5pt}
\caption{Hardware metrics for the core runs, as mean (sample SD), over steady steps across the whole run, excluding warmup and stall steps, instead of the first-50 window. GPU utilization idle is $1-\overline{u}/100$ from nvidia-smi samples, which count the GPU as busy whenever any kernel runs and do not measure SM idle. HFU uses executed FLOPs derived from the architecture and the 312 TFLOP/s peak, and MFU is verl's estimate of $6N$ FLOPs per token plus an attention term, without recomputation~\citep{chowdhery2023palm}. Throughput is attempted response tokens per generation second. n/a means no critic.}
\label{tab:systems}
\fitwidth{\begin{tabular}{llrrrrrrrrr}
\toprule
 & & \multicolumn{3}{c}{GPU-utilization idle (\%)} & \multicolumn{3}{c}{HFU (\%)} & \multicolumn{2}{c}{verl MFU (\%)} & Throughput \\
\cmidrule(lr){3-5}\cmidrule(lr){6-8}\cmidrule(lr){9-10}\cmidrule(lr){11-11}
Algorithm & Schedule & Step & Gen. & Train & Gen. & Train & Step & Actor & Critic & Gen. (k tok/s) \\
\midrule
GRPO & Sync & 13.9 (1.5) & 0.8 (0.2) & 23.0 (2.0) & 4.6 (0.0) & 19.3 (0.6) & 12.8 (0.3) & 19.9 (0.5) & n/a & 10.98 (0.05) \\
GRPO & Tail & 12.0 (1.0) & 0.6 (0.1) & 24.1 (1.6) & 4.7 (0.1) & 19.1 (0.4) & 11.4 (0.0) & 19.7 (0.3) & n/a & 10.96 (0.19) \\
GRPO & Sorted & 12.9 (0.5) & 2.1 (0.2) & 23.7 (0.9) & 4.5 (0.1) & 19.2 (0.2) & 11.5 (0.1) & 19.7 (0.2) & n/a & 10.66 (0.13) \\
PPO & Sync & 17.3 (0.8) & 0.9 (0.1) & 23.0 (1.0) & 4.8 (0.1) & 17.8 (0.1) & 14.0 (0.1) & 19.0 (0.2) & 22.9 (0.1) & 11.29 (0.14) \\
PPO & Tail & 16.8 (1.0) & 0.9 (0.1) & 25.1 (1.0) & 4.9 (0.1) & 17.4 (0.6) & 12.8 (0.3) & 18.7 (0.3) & 22.5 (0.4) & 11.55 (0.18) \\
PPO & Sorted & 16.2 (1.4) & 2.3 (0.2) & 23.2 (2.0) & 4.7 (0.1) & 17.9 (0.4) & 13.1 (0.3) & 19.1 (0.5) & 23.0 (0.2) & 11.33 (0.24) \\
DAPO & Sync & 11.4 (0.5) & 1.4 (0.3) & 26.2 (0.7) & 5.1 (0.1) & 18.3 (0.1) & 10.0 (0.1) & 19.3 (0.1) & n/a & 12.11 (0.19) \\
DAPO & Tail & 8.0 (0.3) & 0.9 (0.1) & 25.3 (1.1) & 4.9 (0.0) & 18.5 (0.2) & 8.6 (0.1) & 19.2 (0.2) & n/a & 11.62 (0.13) \\
DAPO & Sorted & 11.0 (0.7) & 2.4 (0.5) & 26.2 (0.8) & 4.7 (0.1) & 18.2 (0.3) & 9.3 (0.2) & 19.1 (0.2) & n/a & 11.35 (0.24) \\
\bottomrule
\end{tabular}
}
\end{table}
\begin{table}[htbp]
\centering\small
\caption{Core memory across the whole run in GiB, mean $\pm$ sample SD. Actor and critic columns report allocator peaks instead of simultaneous resident totals. Reserved peak is the PyTorch allocator's reserved peak. PPO's critic shares the actor's allocator, and its reserved peak equals the actor's in every run. Device peak is sampled nvidia-smi usage, including vLLM and other allocations. KV cache is vLLM's allocation at memory utilization 0.7 for the 2K limit, with 244,688 tokens at 1K and 244,576 at 4K. n/a means no critic.}
\label{tab:memory}
\fitwidth{\begin{tabular}{llrrrrr}
\toprule
Algorithm & Schedule & Actor alloc. & Critic alloc. & Reserved peak & Device peak & KV cache (tokens / GiB) \\
\midrule
GRPO & Sync & $11.6 \pm 0.0$ & n/a & $12.3 \pm 0.0$ & $34.7 \pm 0.1$ & 244,656 / 26.13 \\
GRPO & Tail & $11.6 \pm 0.0$ & n/a & $12.3 \pm 0.0$ & $34.8 \pm 0.1$ & 244,656 / 26.13 \\
GRPO & Sorted & $11.6 \pm 0.0$ & n/a & $12.3 \pm 0.0$ & $34.9 \pm 0.1$ & 244,656 / 26.13 \\
PPO & Sync & $11.6 \pm 0.0$ & $11.6 \pm 0.0$ & $12.3 \pm 0.0$ & $35.6 \pm 0.7$ & 244,656 / 26.13 \\
PPO & Tail & $11.6 \pm 0.0$ & $11.6 \pm 0.0$ & $12.3 \pm 0.0$ & $34.8 \pm 0.1$ & 244,656 / 26.13 \\
PPO & Sorted & $11.6 \pm 0.0$ & $11.6 \pm 0.0$ & $12.3 \pm 0.0$ & $34.9 \pm 0.1$ & 244,656 / 26.13 \\
DAPO & Sync & $11.6 \pm 0.0$ & n/a & $12.3 \pm 0.0$ & $35.4 \pm 1.1$ & 244,656 / 26.13 \\
DAPO & Tail & $11.6 \pm 0.0$ & n/a & $12.3 \pm 0.0$ & $34.8 \pm 0.1$ & 244,656 / 26.13 \\
DAPO & Sorted & $11.6 \pm 0.0$ & n/a & $12.3 \pm 0.0$ & $34.7 \pm 0.1$ & 244,656 / 26.13 \\
\bottomrule
\end{tabular}
}
\end{table}
With offload and a fixed vLLM memory budget, algorithms with different compute costs can have similar device usage. Allocator peaks alone do not establish the total memory cost of PPO's critic.

\subsection{Workload sensitivity}\label{app:sweeps}
\begin{figure}[htbp]
\centering\includegraphics[width=0.86\linewidth]{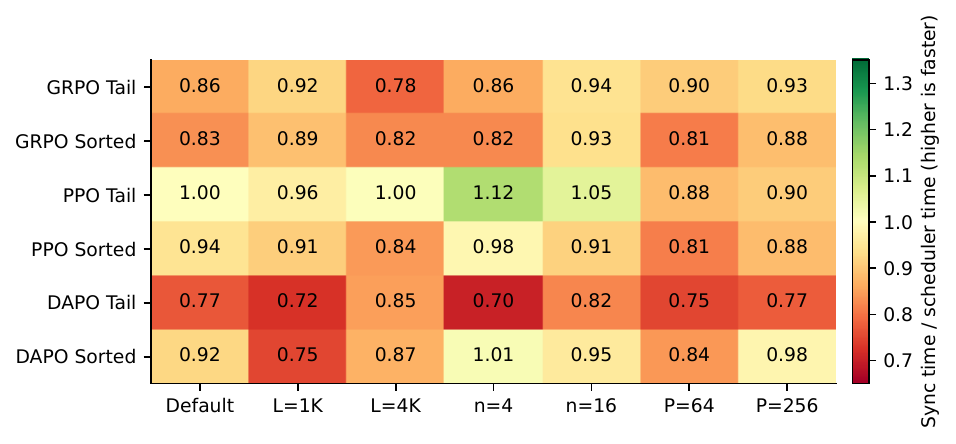}
\caption{Matched 0.6B speedups $t_{\mathrm{Sync}}/t_{\mathrm{schedule}}$ across workloads, where each reference matches the algorithm and workload. Sweep values come from single runs.}
\label{fig:sweeps}
\end{figure}

Figure~\ref{fig:sweeps} shows the 42 matched 0.6B speedups from Section~\ref{sec:results06} by workload and algorithm--schedule pair. Figure~\ref{fig:idle_vs_speedup}b compares them with those measured at 1.7B and 4B.

\subsection{Reasoning quality and recorded cost}\label{app:quality06}
Table~\ref{tab:sweepq} reports update 50 quality for every sweep. Under the fixed 2K budget, response limit runs average 55.0\% for $L_{\max}=$1K, compared with 53.4\% at their own 1K limit, with run shifts of $-0.2$ to $+3.0$ points. For 4K, they average 54.3\%, compared with 54.8\% at 4K, with shifts of $-2.4$ to $+1.4$ points. Sweep differences of one or two points on a single seed fall within the seed range of up to 4.8 points at the default workload.

\begin{table}[htbp]
\centering\small
\caption{Core quality and recorded cost, mean $\pm$ sample SD. Validation and MATH-500 are separate sets. Run GPU-hours include attributed startup, evaluation, serialization, and failed attempts, so they differ from steady update cost. The last two columns sum GPU-hours across seeds for failed attempts and MATH-500 evaluation.}
\label{tab:quality}
\fitwidth{\begin{tabular}{llrrrrrr}
\toprule
 & & & & & \multicolumn{3}{c}{Recorded GPU-hours} \\
\cmidrule(lr){6-8}
Algorithm & Schedule & Val@50 (\%) & Val@100 (\%) & MATH-500 (\%) & Per run & Failed, sum & MATH-500, sum \\
\midrule
GRPO & Sync & $53.3 \pm 0.7$ & $54.3 \pm 0.5$ & $51.9 \pm 1.4$ & $6.37 \pm 2.96$ & 4.95 & 0.08 \\
GRPO & Tail & $54.7 \pm 1.0$ & $53.3 \pm 1.0$ & $50.6 \pm 0.4$ & $6.00 \pm 0.39$ & 0.30 & 0.08 \\
GRPO & Sorted & $54.1 \pm 1.9$ & $55.1 \pm 1.0$ & $52.5 \pm 0.9$ & $7.65 \pm 2.96$ & 0.09 & 5.35 \\
PPO & Sync & $56.1 \pm 2.4$ & $54.0 \pm 0.7$ & $52.9 \pm 1.0$ & $7.09 \pm 0.91$ & 1.47 & 0.07 \\
PPO & Tail & $53.3 \pm 1.1$ & $53.3 \pm 2.6$ & $51.7 \pm 2.4$ & $7.14 \pm 0.12$ & 0.69 & 0.08 \\
PPO & Sorted & $53.5 \pm 1.0$ & $54.1 \pm 1.5$ & $52.4 \pm 1.4$ & $7.49 \pm 0.99$ & 1.54 & 0.07 \\
DAPO & Sync & $55.7 \pm 1.1$ & $57.7 \pm 0.5$ & $53.9 \pm 1.7$ & $7.96 \pm 2.90$ & 4.99 & 0.07 \\
DAPO & Tail & $54.3 \pm 0.7$ & $57.4 \pm 1.6$ & $56.3 \pm 0.6$ & $9.72 \pm 1.25$ & 2.49 & 0.07 \\
DAPO & Sorted & $54.5 \pm 2.4$ & $56.7 \pm 1.7$ & $54.4 \pm 0.5$ & $6.96 \pm 0.37$ & 0.49 & 0.06 \\
\bottomrule
\end{tabular}
}
\end{table}
\begin{table}[htbp]
\centering\small
\caption{Validation accuracy (\%) at update 50 for all workloads. Default: seed-1 value, with the range over seeds 1--3 in parentheses. Response limit columns show primary greedy re-validation at a fixed 2K budget, with online values at each run's own limit in parentheses. Other sweeps were trained and validated at 2K. Sweeps are single runs.}
\label{tab:sweepq}
\fitwidth{\begin{tabular}{lllllllll}
\toprule
Algorithm & Schedule & Default & L=1K & L=4K & n=4 & n=16 & P=64 & P=256 \\
\midrule
GRPO & Sync & 54.0 (52.6--54.0) & 54.8 (52.4) & 55.4 (55.6) & 53.6 & 57.2 & 53.4 & 53.2 \\
GRPO & Tail & 55.4 (53.6--55.4) & 55.6 (53.4) & 53.0 (54.4) & 54.0 & 54.6 & 52.8 & 54.4 \\
GRPO & Sorted & 56.2 (52.8--56.2) & 54.2 (51.2) & 54.6 (55.4) & 55.0 & 54.4 & 53.2 & 54.4 \\
PPO & Sync & 58.6 (53.8--58.6) & 55.0 (53.0) & 53.2 (53.8) & 54.8 & 58.0 & 55.8 & 56.2 \\
PPO & Tail & 54.6 (52.4--54.6) & 53.0 (53.2) & 53.8 (54.6) & 52.6 & 55.8 & 53.4 & 55.2 \\
PPO & Sorted & 54.2 (52.4--54.2) & 53.6 (51.8) & 54.4 (54.8) & 52.0 & 56.4 & 52.8 & 53.8 \\
DAPO & Sync & 54.6 (54.6--56.8) & 56.0 (54.0) & 55.0 (54.2) & 54.4 & 55.2 & 55.0 & 56.2 \\
DAPO & Tail & 55.0 (53.6--55.0) & 56.4 (56.6) & 55.2 (53.8) & 50.2 & 56.8 & 54.6 & 59.0 \\
DAPO & Sorted & 55.6 (51.8--56.2) & 56.0 (54.6) & 54.2 (56.6) & 52.0 & 57.8 & 52.8 & 56.4 \\
\bottomrule
\end{tabular}
}
\end{table}
\begin{figure}[htbp]
\centering\includegraphics[width=\linewidth]{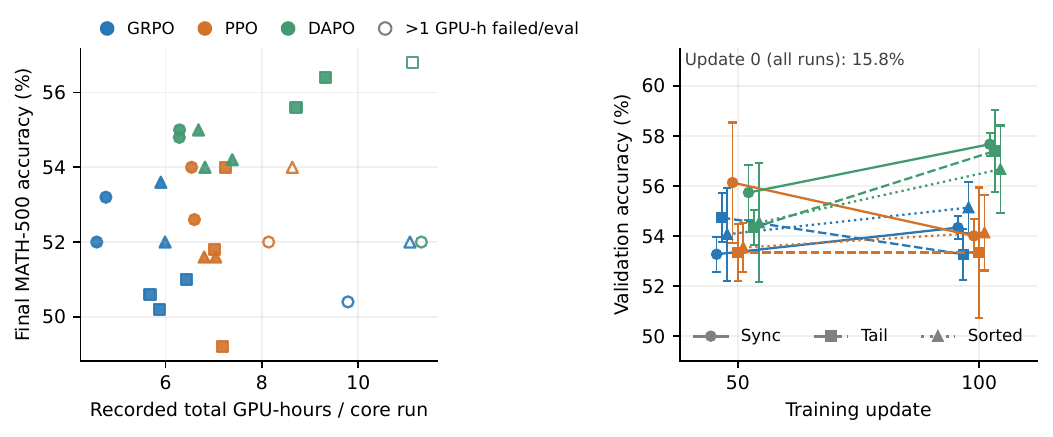}
\caption{Left: final MATH-500 accuracy versus recorded GPU-hours for each core run, with circles for Sync, squares for Tail, and triangles for Sorted. Hollow markers show runs with over one GPU-hour of failed attempts or MATH-500 evaluation. Right: mean validation at updates 50 and 100 with SD error bars, offset horizontally for legibility. Solid, dashed, and dotted lines connect Sync, Tail, and Sorted. All runs share 15.8\% accuracy at update zero, and colors identify algorithms.}
\label{fig:quality}
\end{figure}

The formal run summaries total 418.4 GPU-hours, including 28.3 GPU-hours from 20 failed attempts in runs that ultimately completed. This total excludes pilots, probes, archived jobs, and repeated measurements. Run GPU-hours vary for identifiable reasons, as Table~\ref{tab:quality} and Figure~\ref{fig:quality} show. Failed attempts add 4.95 GPU-hours to GRPO--Sync--s3, 4.99 to DAPO--Sync--s2, 2.49 to DAPO--Tail--s2, and 1.54 and 1.47 to PPO--Sorted--s1 and PPO--Sync--s3, respectively. GRPO--Sorted--s3 instead records a 5.31 GPU-hour MATH-500 evaluation, taking 19,110 seconds versus 56--102 seconds for the other 26 core evaluations. This record spans two launches that wrote to one evaluation log. The first evaluation failed at startup because the training processes of the run were still releasing GPU memory. The run then held no GPU until its relaunch 5.3 hours later, which completed the evaluation in one attempt of 72 seconds, with 36.7 seconds of generation against 35.7 and 37.8 seconds for seeds 1 and 2. Charging only that attempt, GRPO--Sorted--s3 used 5.78 GPU-hours, and GRPO--Sorted averages 5.89 GPU-hours per run. The 418.4 GPU-hour total, Table~\ref{tab:quality}, and Figure~\ref{fig:quality} keep the recorded value.

\FloatBarrier
\subsection{Cost model diagnostics}\label{app:cv}
\begin{figure}[htbp]
\centering\includegraphics[width=\linewidth]{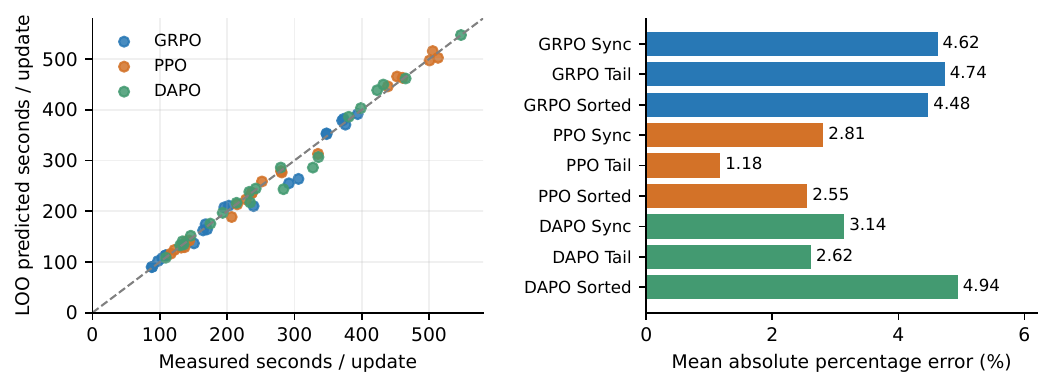}
\caption{Cross-validation at 0.6B, leaving out all runs of one configuration at a time and using that configuration's observed token work. Left: predicted versus measured time. Right: group MAPE.}
\label{fig:fit}
\end{figure}

Table~\ref{tab:coef} shows that the fitted slopes are physically plausible. Reciprocal generation slopes equal 13.4--15.0 effective TFLOP/s, or 4.3--4.8\% of peak, as expected for decode dominated generation. Training slopes equal 53.2--59.1 TFLOP/s, or 17.0--19.0\% of peak, close to measured training HFU in Table~\ref{tab:systems}. No slope reaches the peak lower bound. Unconstrained OLS intercepts range from $-12.9$ to $+9.6$ seconds. We report them only as diagnostics because one model size cannot identify an intercept across sizes. Figure~\ref{fig:fit} and Table~\ref{tab:cv} show the validation errors underlying the 3.45\% MAPE in Section~\ref{sec:results06}.

\begin{table}[htbp]
\centering\small
\caption{Within-size validation errors across the seven workload cells in each algorithm--schedule group.}
\label{tab:cv}\begin{tabular}{llrrr}
\toprule
Algorithm & Schedule & Cells & MAPE (\%) & Max. APE (\%) \\
\midrule
GRPO & Sync & 7 & 4.62 & 12.17 \\
GRPO & Tail & 7 & 4.74 & 13.80 \\
GRPO & Sorted & 7 & 4.48 & 12.60 \\
PPO & Sync & 7 & 2.81 & 8.73 \\
PPO & Tail & 7 & 1.18 & 2.78 \\
PPO & Sorted & 7 & 2.55 & 6.51 \\
DAPO & Sync & 7 & 3.14 & 14.19 \\
DAPO & Tail & 7 & 2.62 & 8.59 \\
DAPO & Sorted & 7 & 4.94 & 12.63 \\
All & -- & 63 & 3.45 & 14.19 \\
\bottomrule
\end{tabular}

\end{table}
\begin{table}[htbp]
\centering\footnotesize\setlength{\tabcolsep}{4pt}
\caption{Fitted zero-intercept slopes. FLOP slopes appear in seconds per TFLOP, effective TFLOP/s ($1/\hat\alpha$), and percent of the 312 TFLOP/s BF16 peak. The other phase slope is in seconds per decimal GB of BF16 model bytes, with s/update giving its contribution at 0.6B. Unconstrained OLS intercepts serve as diagnostics only. Slopes absorb unmodeled overhead and do not measure bandwidth.}
\label{tab:coef}
\fitwidth{\begin{tabular}{llrrrrrrrr}
\toprule
 & & \multicolumn{2}{c}{Generation + reward} & \multicolumn{2}{c}{Training} & \multicolumn{2}{c}{Other} & \multicolumn{2}{c}{OLS intercept (s)} \\
\cmidrule(lr){3-4}\cmidrule(lr){5-6}\cmidrule(lr){7-8}\cmidrule(lr){9-10}
Algorithm & Schedule & s/TFLOP & TFLOP/s (\% peak) & s/TFLOP & TFLOP/s (\% peak) & s/GB & s/update & Gen. & Train \\
\midrule
GRPO & Sync & 0.0721 & 13.9 (4.4) & 0.0169 & 59.1 (19.0) & 2.281 & 2.72 & \textminus{}1.2 & +3.4 \\
GRPO & Tail & 0.0722 & 13.9 (4.4) & 0.0172 & 58.2 (18.7) & 2.074 & 2.47 & \textminus{}12.9 & +1.9 \\
GRPO & Sorted & 0.0748 & 13.4 (4.3) & 0.0170 & 58.9 (18.9) & 2.139 & 2.55 & \textminus{}7.4 & +1.9 \\
PPO & Sync & 0.0693 & 14.4 (4.6) & 0.0179 & 55.7 (17.9) & 2.216 & 2.64 & +1.6 & +9.6 \\
PPO & Tail & 0.0681 & 14.7 (4.7) & 0.0188 & 53.2 (17.0) & 2.058 & 2.45 & \textminus{}7.1 & +8.8 \\
PPO & Sorted & 0.0727 & 13.8 (4.4) & 0.0181 & 55.4 (17.8) & 2.099 & 2.50 & \textminus{}8.7 & +5.5 \\
DAPO & Sync & 0.0667 & 15.0 (4.8) & 0.0175 & 57.1 (18.3) & 2.463 & 2.94 & +3.9 & +3.6 \\
DAPO & Tail & 0.0678 & 14.8 (4.7) & 0.0179 & 55.8 (17.9) & 2.107 & 2.51 & \textminus{}9.5 & +3.1 \\
DAPO & Sorted & 0.0712 & 14.0 (4.5) & 0.0178 & 56.0 (18.0) & 2.089 & 2.49 & \textminus{}1.3 & +5.4 \\
\bottomrule
\end{tabular}
}
\end{table}

\subsection{Same-seed re-timing}\label{app:retiming}
\begin{figure}[htbp]
\centering\includegraphics[width=\linewidth]{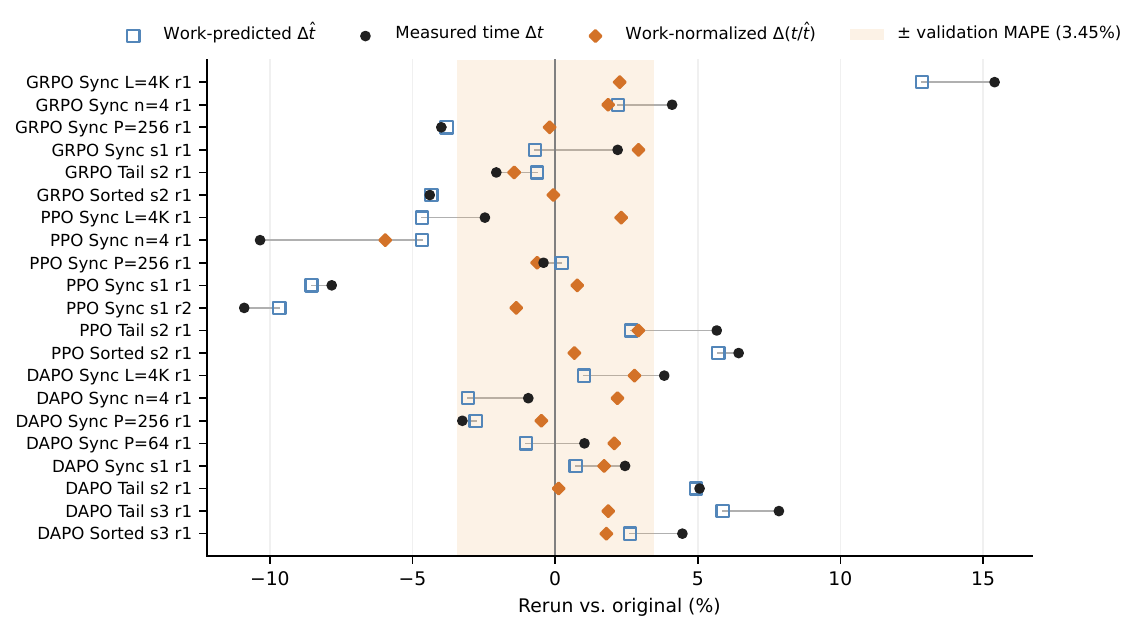}
\caption{Same-seed re-timing pairs, where r1 and r2 mark first and second reruns. Gray segments link measured and predicted changes. Work normalization reduces observed paired spread. The shaded band marks $\pm$ the 3.45\% validation MAPE for reference.}
\label{fig:retiming}
\end{figure}

Table~\ref{tab:retiming_summary} and Figure~\ref{fig:retiming} summarize the 21 same-seed pairs in Section~\ref{sec:retiming}, and Table~\ref{tab:retiming} lists them. PPO--Sync--n4 has the most negative work-normalized change.

\begin{table}[htbp]
\centering\small
\caption{Same-seed re-timing at 0.6B, comparing rerun to original in percent across 21 pairs. Fitted functions map measured work to $\hat t$, so $\Delta(t/\hat t)$ is the remaining paired difference after work normalization. The last two rows show in-sample relative residuals and validation errors for comparison.}
\label{tab:retiming_summary}
\fitwidth{\begin{tabular}{lrrrrr}
\toprule
Quantity (rerun vs.\ original, \%) & Min & Max & Mean & Mean $|\cdot|$ & RMS \\
\midrule
Attempted response tokens, $\Delta R_{\mathrm{att}}$ & \textminus{}9.97 & +12.59 & \textminus{}0.25 & 4.29 & 5.39 \\
Measured time, $\Delta t$ & \textminus{}10.90 & +15.40 & +0.57 & 5.00 & 6.19 \\
Work-predicted time, $\Delta\hat t$ & \textminus{}9.66 & +12.85 & \textminus{}0.24 & 3.94 & 5.07 \\
Work-normalized time, $\Delta(t/\hat t)$ & \textminus{}5.95 & +2.92 & +0.77 & 1.73 & 2.17 \\
\midrule In-sample $t/\hat t-1$, 81 originals & \textminus{}5.47 & +14.93 & +0.49 & 2.93 & 4.48 \\
Validation APE, 63 cells (Table~\ref{tab:cv}) & & 14.19 & & 3.45 &  \\
\bottomrule
\end{tabular}
}
\end{table}
{\footnotesize
\begin{longtable}{llrrrrrrrr}
\caption{All 21 same-seed re-timing pairs (0.6B, updates 1--50, same selection rules). Change columns are rerun/original $-1$ in percent: attempted response tokens, measured time $t$, time $\hat t$ predicted by the fitted functions from each run\textquotesingle s own work, and the work-normalized ratio $t/\hat t$. Concurrency is the mean number of our jobs on the node. *Original carries a foreign-process flag.}\label{tab:retiming}\\
\toprule & & \multicolumn{2}{c}{Seconds/update} & \multicolumn{4}{c}{Change (\%)} & \multicolumn{2}{c}{Concurrency} \\ \cmidrule(lr){3-4}\cmidrule(lr){5-8}\cmidrule(lr){9-10}
Configuration & Rerun & Orig. & Rerun & Tokens & Time & Predicted & Normalized & Orig. & Rerun \\ \midrule\endfirsthead
\toprule Configuration & Rerun & Orig. & Rerun & Tokens & Time & Predicted & Normalized & Orig. & Rerun \\ \midrule\endhead
\bottomrule\endfoot
GRPO Sync L=4K & rerun1 & 239.4 & 276.3 & +12.6 & +15.4 & +12.9 & +2.3 & 6.7 & 7.9 \\
GRPO Sync n=4 & rerun1 & 89.0 & 92.7 & +2.3 & +4.1 & +2.2 & +1.9 & 5.5 & 8.0 \\
GRPO Sync P=256 & rerun1 & 347.9 & 334.0 & \textminus{}3.8 & \textminus{}4.0 & \textminus{}3.8 & \textminus{}0.2 & 6.0 & 4.4 \\
GRPO Sync s1 & rerun1 & 163.1 & 166.7 & \textminus{}0.7 & +2.2 & \textminus{}0.7 & +2.9 & 1.9 & 7.9 \\
GRPO Tail s2 & rerun1 & 188.0 & 184.1 & \textminus{}1.2 & \textminus{}2.1 & \textminus{}0.6 & \textminus{}1.4 & 5.0 & 4.6 \\
GRPO Sorted s2 & rerun1 & 201.6 & 192.8 & \textminus{}5.4 & \textminus{}4.4 & \textminus{}4.3 & \textminus{}0.1 & 2.0 & 4.4 \\
PPO Sync L=4K & rerun1 & 281.2 & 274.3 & \textminus{}4.7 & \textminus{}2.5 & \textminus{}4.7 & +2.3 & 4.2 & 7.9 \\
PPO Sync n=4* & rerun1 & 136.8 & 122.7 & \textminus{}4.8 & \textminus{}10.3 & \textminus{}4.7 & \textminus{}6.0 & 6.9 & 8.0 \\
PPO Sync P=256 & rerun1 & 452.6 & 450.7 & +0.2 & \textminus{}0.4 & +0.2 & \textminus{}0.6 & 6.0 & 3.4 \\
PPO Sync s1 & rerun1 & 243.0 & 224.0 & \textminus{}8.8 & \textminus{}7.8 & \textminus{}8.5 & +0.8 & 3.0 & 7.3 \\
PPO Sync s1 & rerun2 & 243.0 & 216.5 & \textminus{}10.0 & \textminus{}10.9 & \textminus{}9.7 & \textminus{}1.4 & 3.0 & 4.7 \\
PPO Tail s2 & rerun1 & 236.5 & 249.9 & +3.0 & +5.7 & +2.7 & +2.9 & 6.0 & 7.9 \\
PPO Sorted s2 & rerun1 & 244.6 & 260.3 & +3.8 & +6.4 & +5.7 & +0.7 & 5.4 & 7.7 \\
DAPO Sync L=4K & rerun1 & 283.8 & 294.6 & +0.1 & +3.8 & +1.0 & +2.8 & 2.0 & 7.1 \\
DAPO Sync n=4 & rerun1 & 135.4 & 134.1 & \textminus{}2.5 & \textminus{}0.9 & \textminus{}3.1 & +2.2 & 7.0 & 8.0 \\
DAPO Sync P=256 & rerun1 & 423.0 & 409.3 & \textminus{}4.3 & \textminus{}3.3 & \textminus{}2.8 & \textminus{}0.5 & 3.5 & 3.1 \\
DAPO Sync P=64 & rerun1 & 109.0 & 110.1 & \textminus{}1.3 & +1.0 & \textminus{}1.0 & +2.1 & 4.9 & 7.9 \\
DAPO Sync s1 & rerun1 & 213.2 & 218.4 & +1.0 & +2.5 & +0.7 & +1.7 & 8.0 & 7.9 \\
DAPO Tail s2 & rerun1 & 276.1 & 290.0 & +5.7 & +5.1 & +4.9 & +0.1 & 2.0 & 5.7 \\
DAPO Tail s3 & rerun1 & 276.1 & 297.8 & +7.1 & +7.8 & +5.9 & +1.9 & 5.2 & 7.3 \\
DAPO Sorted s3 & rerun1 & 229.5 & 239.7 & +6.7 & +4.5 & +2.6 & +1.8 & 6.0 & 7.9 \\
\end{longtable}}

\FloatBarrier
\subsection{Ablation on a dedicated GPU}\label{app:ablation}
Section~\ref{sec:ablation} summarizes this ablation. The ablation ran on a rented cloud instance with one A100 PCIe 40GB. We ran the 12 configurations one after another, with no other job of ours on the instance, and sampled \texttt{nvidia-smi} every second. The runs use the repository release of the training code and the matrix's pinned software versions, hyperparameters, and step rules: updates 3--50, weight synchronization stalls removed, and checkpoint and rollout dump time subtracted. Every dedicated run keeps all 48 valid steps. On the shared node, PPO--Sync--s1 keeps 31, and the other 11 runs keep 48. On the bundled token counts, our copy of the work model reproduces $W_g$ and $W_t$ of all 81 runs on the shared node to machine precision.

\begin{figure}[htbp]
\centering\includegraphics[width=\linewidth]{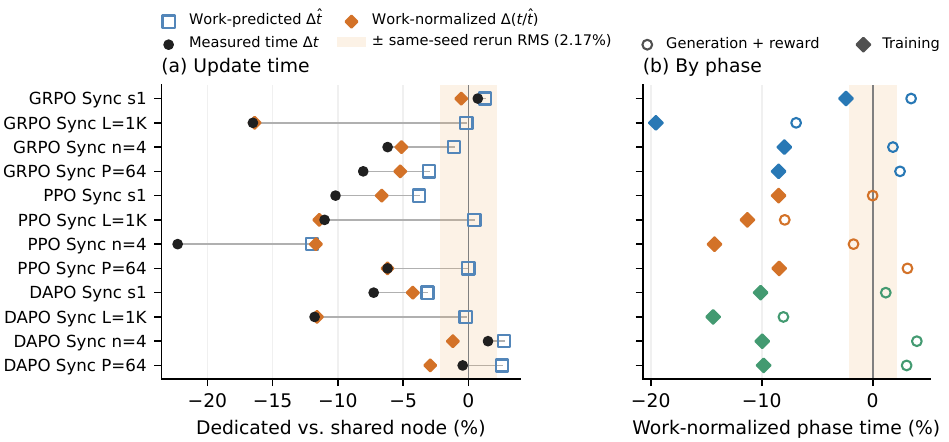}
\caption{Dedicated GPU versus shared node for 12 Sync pairs. (a) Update time, encoded as in Figure~\ref{fig:retiming}. (b) Work-normalized phase time. The band marks the 2.17\% RMS of same-seed reruns.}
\label{fig:ablation}
\end{figure}

Table~\ref{tab:ablation_summary} and Figure~\ref{fig:ablation} use the change measures of Section~\ref{sec:retiming}, with the dedicated run in place of the rerun, and Table~\ref{tab:ablation_pairs} lists the pairs. Seed-matched update time drops by a median of 7.7\%, and by 5.7\% after work normalization, with training at $-9.9\%$ and generation at $+1.5\%$. Attempted response tokens agree within 4\% in 11 of 12 pairs. Work normalization matters most for PPO--Sync--n4, whose dedicated run generated 12.5\% fewer response tokens. Its original run carries the flag for a foreign process described in Appendix~\ref{app:provenance}. The algorithm ordering is unchanged at the default workload, at $L_{\max}=$1K, and at $P=64$. At $n=4$, PPO and DAPO, which are 1\% apart on the shared node, swap places.

\textbf{Factors by phase.} We fit $\kappa_p$ in $t_{r,p}\approx\kappa_p\hat\alpha_{a,s,p}W_{r,p}$ by weighted least squares through the origin, pooled over the three algorithms with the weights of Section~\ref{sec:workmodel}. This gives $\kappa_g=0.96$, $\kappa_t=0.95$, and $\kappa_o=0.32$. Leave-one-out refits keep $\kappa_g$ within 0.94--0.98 and $\kappa_t$ within 0.93--0.97. With the factors, the fitted functions predict the dedicated runs with 2.0\% in-sample and 2.5\% leave-one-out MAPE, against 6.3\% without them. Refitting the slopes on the dedicated runs alone gives 14.6--15.5 effective TFLOP/s in generation and 58.9--62.3 in training, against 13.9--15.0 and 55.7--59.1 on the shared node. The other phase, which includes weight transfer, falls from 2.3 to 0.9 seconds per update.

\textbf{Colocation.} Across the 81 original runs, the mean number of our jobs on the node ranges from 1.9 to 8.0. A linear fit of the work-normalized residual $t/\hat t-1$ on this count has slope $+0.35\%$ per job, with standard error 0.25 points. The same fit gives $+0.24\%$ per job for generation and $+0.44\%$ for training. Thus, going from two to eight jobs adds about 2\%, close to the 2.17\% RMS of same-seed reruns. The count covers only our jobs, and the 95\% interval of the slope allows up to 5\% over the same range. With one machine on each side, the ablation does not split the gap into colocation and machine differences such as CPU, memory, and interconnect.

\begin{table}[htbp]
\centering\small
\caption{Dedicated GPU versus shared node at 0.6B, in percent, across 12 seed-matched Sync pairs.}
\label{tab:ablation_summary}
\fitwidth{\begin{tabular}{lrrrrr}
\toprule
Quantity (dedicated vs.\ shared node, \%) & Min & Max & Mean & Mean $|\cdot|$ & RMS \\
\midrule
Attempted response tokens, $\Delta R_{\mathrm{att}}$ & \textminus{}12.53 & +3.70 & \textminus{}1.31 & 2.73 & 4.24 \\
Measured time, $\Delta t$ & \textminus{}22.28 & +1.50 & \textminus{}8.14 & 8.51 & 10.53 \\
Work-predicted time, $\Delta\hat t$ & \textminus{}11.99 & +2.72 & \textminus{}1.37 & 2.53 & 4.02 \\
Work-normalized time, $\Delta(t/\hat t)$ & \textminus{}16.38 & \textminus{}0.55 & \textminus{}6.93 & 6.93 & 8.34 \\
\quad Generation + reward & \textminus{}8.04 & +3.98 & \textminus{}0.46 & 3.64 & 4.43 \\
\quad Training & \textminus{}19.54 & \textminus{}2.40 & \textminus{}10.42 & 10.42 & 11.18 \\
\bottomrule
\end{tabular}
}
\end{table}
\begin{table}[htbp]
\centering\footnotesize
\caption{All 12 pairs. Jobs on node is the mean number of our jobs on the shared node during the original run.}
\label{tab:ablation_pairs}
\fitwidth{\begin{tabular}{lrrrrrrrr}
\toprule
 & \multicolumn{2}{c}{Seconds/update} & \multicolumn{5}{c}{Dedicated vs.\ shared (\%)} & \\ \cmidrule(lr){2-3}\cmidrule(lr){4-8}
Configuration & Shared & Dedicated & Tokens & Time & Norm. & Gen. & Train & Jobs on node \\
\midrule
GRPO Sync s1 & 163.1 & 164.3 & +1.3 & +0.7 & \textminus{}0.5 & +3.5 & \textminus{}2.4 & 1.9 \\
GRPO Sync L=1K & 150.8 & 125.9 & \textminus{}0.2 & \textminus{}16.5 & \textminus{}16.4 & \textminus{}6.9 & \textminus{}19.5 & 7.7 \\
GRPO Sync n=4 & 89.0 & 83.5 & \textminus{}1.2 & \textminus{}6.2 & \textminus{}5.1 & +1.8 & \textminus{}8.0 & 5.5 \\
GRPO Sync P=64 & 88.0 & 80.9 & \textminus{}3.1 & \textminus{}8.1 & \textminus{}5.2 & +2.5 & \textminus{}8.5 & 7.9 \\
PPO Sync s1 & 243.0 & 218.3 & \textminus{}3.9 & \textminus{}10.2 & \textminus{}6.6 & 0.0 & \textminus{}8.5 & 3.0 \\
PPO Sync L=1K & 206.8 & 184.0 & +0.5 & \textminus{}11.0 & \textminus{}11.4 & \textminus{}7.9 & \textminus{}11.3 & 7.8 \\
PPO Sync n=4 & 136.8 & 106.3 & \textminus{}12.5 & \textminus{}22.3 & \textminus{}11.7 & \textminus{}1.7 & \textminus{}14.3 & 6.9 \\
PPO Sync P=64 & 116.5 & 109.3 & 0.0 & \textminus{}6.2 & \textminus{}6.2 & +3.1 & \textminus{}8.4 & 7.9 \\
DAPO Sync s1 & 213.2 & 197.7 & \textminus{}2.8 & \textminus{}7.3 & \textminus{}4.3 & +1.2 & \textminus{}10.1 & 8.0 \\
DAPO Sync L=1K & 175.2 & 154.6 & \textminus{}0.6 & \textminus{}11.8 & \textminus{}11.6 & \textminus{}8.0 & \textminus{}14.4 & 8.0 \\
DAPO Sync n=4 & 135.4 & 137.4 & +3.7 & +1.5 & \textminus{}1.2 & +4.0 & \textminus{}10.0 & 7.0 \\
DAPO Sync P=64 & 109.0 & 108.5 & +3.1 & \textminus{}0.4 & \textminus{}2.9 & +3.1 & \textminus{}9.8 & 4.9 \\
\bottomrule
\end{tabular}
}
\end{table}

\section{Additional Cross-Scale Details}\label{app:cross}
\subsection{Coverage and repeated measurements}
Table~\ref{tab:coverage} summarizes progressive study coverage by model size. The existing 0.6B repeated measurements ended on October 18 at 22:31 CST. The refreshed collection has 102 usable records. Selecting the original run first with one row per seed keeps the same 81 original runs and the same conditional 3.45\% MAPE. Repeated measurements remain supplementary when an original is usable and do not increase seed counts. Section~\ref{sec:retiming} uses them only to examine the error term.

\begin{table}[htbp]
\centering\small
\caption{Progressive study coverage. A dash means an unavailable experiment or score, never zero cost or zero accuracy, and within-size validation applies only at 0.6B. The 0.6B 3.45\% score is a conditional within-size validation.}
\label{tab:coverage}
\begin{tabular}{lllll}
\toprule Model & Forecasts & Completed formal runs & Core MATH-500 runs & Within-size MAPE \\
\midrule
0.6B & fitted size & 81/81 & 27/27 & 3.45\% \\
1.7B & frozen & 81/81 & 27/27 & -- \\
4B & fitted on 0.6B+1.7B & 81/81 & 27/27 & -- \\
\bottomrule
\end{tabular}

\end{table}

\subsection{Freeze records and the 4B score}\label{app:freeze}
The original artifact for the frozen 1.7B forecast in Section~\ref{sec:prospective}, with SHA-256 beginning \texttt{ece503fe7ede322a}, remains unchanged on the training server and is available from the authors on request. We froze it at 2026-10-18 14:45:19 UTC, or 22:45:19 CST, before the first 1.7B command started at 22:46:51 CST. Under \texttt{data/frozen\_1.7b/}, the supplement includes a version with paths redacted, with SHA-256 beginning \texttt{768671ed3be9e0a7}, in which only server path prefixes inside strings are replaced. It also includes the input snapshots and a manifest recording both hashes and the redaction rule.

The predeclared scoring command computed the 1.7B score on November 1, 2026, after all 81 runs completed. It reads the \emph{ex ante} forecasts, baseline, coefficients, and secondary forecasts from the original artifact without refitting. The scorer refuses to run if a script that defines measurements has changed since the freeze. Three had changed. For the two-GPU 4B runs, the first-50 row builder, the run statistics script, and the collector gained a GPU count for each attempt, which GPU-hours and HFU multiply by. Run statistics also later included archived failed attempts in failed GPU-hours. We used the scorer's recorded override after checking that the frozen and current row builders give identical GPU counts, valid steps, update and phase times, and token counts for all 81 1.7B runs. Revisions to the scoring script itself are recorded without blocking. An independent reimplementation of the conditional forecast from Appendix~\ref{app:work} reproduces its 100.7\% MAPE. \texttt{data/q3\_scores\_1.7b.json} records the hashes, the override reason, summary scores, and values for each configuration.

The 4B forecast, with SHA-256 beginning \texttt{87228a35d8cf0f72}, was fitted on the 162 runs of 0.6B and 1.7B and fixed on October 23, 2026, before any 4B measurement was available. We scored it on November 7, 2026, after all 81 4B runs completed on November 6. The script imports the predeclared scorer's selection, sampling cap, cost, memory, and idle functions unchanged and applies them to the forecast and the first-50 rows of all 81 4B runs from the same first-50 table in \texttt{data/live\_progress.json}, with SHA-256 beginning \texttt{e742bffb}. Pred.\ values are read from the forecast without refitting. The forecast file does not store its coefficients. Refitting them from its bundled input table reproduces all 252 stored phase and total times to two decimal places, and these coefficients give the conditional forecast. The launch queue marks both 4B cap hit attempts, detailed in Appendix~\ref{app:caphit}, but both runs later completed, so the scorer's rules score their completed restarts and exclude no runs. \texttt{data/q3\_scores\_4b.json} records the hashes, summary scores, and values for each configuration. The scoring script is available on request.

\subsection{4B layout and two-GPU efficiency}\label{app:layout4b}
The 4B forecast uses the deployed two-GPU layout: FSDP2 with offloading, two vLLM engines at tensor parallelism 1, AdamW without foreach for the actor and PPO critic, and an assumed parallel efficiency of 0.85. A later timing probe outside the formal matrix measured this efficiency, defined as one-GPU GPU-seconds divided by two-GPU GPU-seconds per update, for 1.7B GRPO Sync using 30 updates each on one and two GPUs, with updates 3--30 in the window. The efficiency is 0.73 overall, with a 95\% bootstrap interval of 0.72--0.74 paired by update. It is 0.92 for generation, 0.67 for training, and 0.47 for weight synchronization. The forecast keeps the assumed 0.85. \texttt{data/frozen\_4b/} contains a copy with paths redacted, with original SHA-256 beginning \texttt{87228a35d8cf0f72}, along with its inputs and a manifest.

\subsection{Target run execution}\label{app:exec}
Target runs use the 0.6B execution policy on one GPU each, and two GPUs at 4B. On October 20, the runtime's out-of-memory monitor terminated seven attempts across six 1.7B PPO runs when host memory usage twice reached its 95\% threshold. One run resumed from its update 50 checkpoint, while the others lacked earlier checkpoints and restarted from update 1. That run, PPO--Sorted--s2, records 17.6 GPU-hours in Table~\ref{tab:live}. Its killed attempt adds 4.7 GPU-hours, mainly for updates 51--98, which were rerun. An earlier attempt, stopped on October 19 before its first checkpoint to free its GPU, adds 3.8. The other 9.1 GPU-hours are close to the 9.3 that seeds 1 and 3 record without failed attempts. The window rules in Section~\ref{sec:window} apply unchanged: each step remains assigned to its owning attempt, and each attempt's first two updates are excluded. A host memory guard has since been in place to pause new launches and stop and requeue the most recently started run before the threshold is reached. At 1.7B, PPO--Sync--s2 takes 360.0 seconds per update, against 305.1 and 317.9 for seeds 1 and 3, and this seed sets the 28.7-second SD of that cell in Table~\ref{tab:sizeconfigs}. Its generation time and response tokens match the other seeds, at 59.2 versus 60.2--61.5 seconds and 598K versus 608K--612K attempted response tokens per update. The excess lies in the training phase of updates 4--12, which ran on October 20 while the job of another user occupied four other GPUs of the node. At 4B, ten failed attempts across eight runs totaling 37.2 GPU-hours, including the two sampling cap hits in Appendix~\ref{app:caphit}, count toward those runs' totals.

\subsection{Secondary forecasts, quality by size, and Q3 scores}\label{app:secondary}
At 1.7B, we froze memory and request idle forecasts alongside time forecasts, with no secondary prediction omitted, as Table~\ref{tab:size_secondary} shows. The 4B forecast covers memory only for GRPO and DAPO Sync at the default workload, with no request idle forecast. The primary idle forecast is a request level simulation calibrated on 108 selected Sync rounds from 18 usable 0.6B GRPO and PPO runs. Two fitted parameters lie on the calibration grid boundary. We froze an anchored variant alongside it that adds the 0.6B measured minus simulated difference and scored it separately. At 1.7B, its MAE is 2.7 percentage points versus 4.2 for the primary simulation. The frozen primary 1.7B memory forecast is 32.0\,GiB for the training allocator peak in all 63 configurations, regardless of the microbatch token budget. By contrast, measured 0.6B peaks rise from 11.1 to 13.0\,GiB with the response limit, as shown in Appendix Table~\ref{tab:sizeconfigs3}. Measured 1.7B peaks are 32.06\,GiB in every configuration, yielding a 1.7B memory APE of 0.05\%. Appendix Table~\ref{tab:size_phase} lists the forecast phase split alongside 0.6B phase measurements. The 1.7B split was frozen, and the 4B split was fitted on 0.6B and 1.7B. We measure quality instead of forecasting it, and Tables~\ref{tab:size_quality} and~\ref{tab:size_sweepq} report it at 0.6B, 1.7B, and 4B.

\begin{table}[htbp]
\centering\small
\caption{Secondary forecasts at the default workload: request idle from Eq.~\ref{eq:idle}, training allocator peak as the primary memory forecast, and device memory peak. The 1.7B forecasts were frozen, and the 4B forecasts were fitted on 0.6B and 1.7B. 0.6B shows measured mean $\pm$ SD, with idle over the first-50 window and memory over the whole run. At 4B, forecasts cover memory only for GRPO and DAPO Sync, and a dash means no forecast.}
\label{tab:size_secondary}
\fitwidth{\begin{tabular}{llrrrrr}
\toprule
 &  & 0.6B & \multicolumn{2}{c}{1.7B} & \multicolumn{2}{c}{4B} \\
\cmidrule(lr){3-3}\cmidrule(lr){4-5}\cmidrule(lr){6-7}
Algorithm & Schedule & Meas. & Pred. & Meas. & Pred. & Meas. \\
\midrule
\multicolumn{7}{l}{\emph{(a) Request idle $I_{\mathrm{req}}$ (\%)}} \\
GRPO & Sync & $51.2 \pm 1.6$ & 51.2 & 53.6 & -- & 55.8 \\
GRPO & Tail & $44.1 \pm 0.2$ & 43.5 & 43.7 & -- & 43.4 \\
GRPO & Sorted & $30.7 \pm 0.8$ & 43.8 & 32.0 & -- & 33.6 \\
PPO & Sync & $50.1 \pm 2.0$ & 51.7 & 53.5 & -- & 55.5 \\
PPO & Tail & $43.6 \pm 1.0$ & 44.2 & 44.4 & -- & 43.0 \\
PPO & Sorted & $30.5 \pm 1.4$ & 44.1 & 32.3 & -- & 33.7 \\
DAPO & Sync & $47.3 \pm 1.0$ & 52.4 & 51.8 & -- & 53.8 \\
DAPO & Tail & $43.5 \pm 0.1$ & 43.9 & 43.8 & -- & 42.2 \\
DAPO & Sorted & $33.9 \pm 0.8$ & 45.3 & 37.7 & -- & 41.4 \\
\midrule
\multicolumn{7}{l}{\emph{(b) Training allocator peak (GiB; primary memory forecast)}} \\
GRPO & Sync & $11.6 \pm 0.0$ & 32.0 & 32.1 & 34.3 & 34.6 \\
GRPO & Tail & $11.6 \pm 0.0$ & 32.0 & 32.1 & -- & 34.6 \\
GRPO & Sorted & $11.6 \pm 0.0$ & 32.0 & 32.1 & -- & 34.6 \\
PPO & Sync & $11.6 \pm 0.0$ & 32.0 & 32.1 & -- & 34.9 \\
PPO & Tail & $11.6 \pm 0.0$ & 32.0 & 32.1 & -- & 34.9 \\
PPO & Sorted & $11.6 \pm 0.0$ & 32.0 & 32.1 & -- & 34.9 \\
DAPO & Sync & $11.6 \pm 0.0$ & 32.0 & 32.1 & 34.3 & 34.6 \\
DAPO & Tail & $11.6 \pm 0.0$ & 32.0 & 32.1 & -- & 34.6 \\
DAPO & Sorted & $11.6 \pm 0.0$ & 32.0 & 32.1 & -- & 34.6 \\
\midrule
\multicolumn{7}{l}{\emph{(c) Device memory peak (GiB)}} \\
GRPO & Sync & $34.7 \pm 0.1$ & 35.9 & 35.3 & 38.3 & 38.2 \\
GRPO & Tail & $34.8 \pm 0.1$ & 35.9 & 35.3 & -- & 38.3 \\
GRPO & Sorted & $34.9 \pm 0.1$ & 35.9 & 35.6 & -- & 38.3 \\
PPO & Sync & $35.6 \pm 0.7$ & 35.9 & 35.4 & -- & 38.8 \\
PPO & Tail & $34.8 \pm 0.1$ & 35.9 & 35.4 & -- & 38.8 \\
PPO & Sorted & $34.9 \pm 0.1$ & 35.9 & 35.4 & -- & 38.8 \\
DAPO & Sync & $35.4 \pm 1.1$ & 35.9 & 35.8 & 38.3 & 38.2 \\
DAPO & Tail & $34.8 \pm 0.1$ & 35.9 & 35.3 & -- & 38.3 \\
DAPO & Sorted & $34.7 \pm 0.1$ & 35.9 & 35.3 & -- & 38.3 \\
\bottomrule
\end{tabular}
}
\end{table}
\begin{table}[htbp]
\centering\footnotesize\setlength{\tabcolsep}{4pt}
\caption{Reasoning quality by model size: update 100 validation and final MATH-500 accuracy (\%), mean (SD). Quality is measured only.}
\label{tab:size_quality}
\fitwidth{\begin{tabular}{llrrrrrr}
\toprule
 &  & \multicolumn{2}{c}{0.6B} & \multicolumn{2}{c}{1.7B} & \multicolumn{2}{c}{4B} \\
\cmidrule(lr){3-4}\cmidrule(lr){5-6}\cmidrule(lr){7-8}
Algorithm & Schedule & Val@100 & MATH-500 & Val@100 & MATH-500 & Val@100 & MATH-500 \\
\midrule
GRPO & Sync & 54.3 (0.5) & 51.9 (1.4) & 70.7 (1.7) & 66.5 (1.9) & 80.4 (0.9) & 78.6 (0.2) \\
GRPO & Tail & 53.3 (1.0) & 50.6 (0.4) & 70.4 (1.1) & 68.1 (1.5) & 80.9 (0.9) & 77.6 (1.4) \\
GRPO & Sorted & 55.1 (1.0) & 52.5 (0.9) & 70.5 (0.5) & 66.1 (1.7) & 81.2 (1.0) & 78.1 (1.3) \\
PPO & Sync & 54.0 (0.7) & 52.9 (1.0) & 71.1 (1.6) & 66.5 (1.7) & 80.7 (0.3) & 78.3 (0.8) \\
PPO & Tail & 53.3 (2.6) & 51.7 (2.4) & 69.4 (0.2) & 67.3 (0.1) & 80.5 (0.9) & 77.7 (1.0) \\
PPO & Sorted & 54.1 (1.5) & 52.4 (1.4) & 70.9 (1.8) & 66.7 (1.1) & 81.3 (1.1) & 78.3 (0.3) \\
DAPO & Sync & 57.7 (0.5) & 53.9 (1.7) & 72.5 (0.8) & 69.7 (0.3) & 82.3 (0.4) & 79.3 (0.8) \\
DAPO & Tail & 57.4 (1.6) & 56.3 (0.6) & 71.6 (0.2) & 68.1 (0.8) & 82.3 (1.8) & 79.5 (0.8) \\
DAPO & Sorted & 56.7 (1.7) & 54.4 (0.5) & 72.8 (0.9) & 67.5 (0.3) & 82.5 (1.2) & 79.1 (1.0) \\
\bottomrule
\end{tabular}
}
\end{table}
\begin{table}[htbp]
\centering\small
\caption{Update 50 validation accuracy (\%) by workload and model size at the fixed 2K budget, using offline re-validation for response limit runs. Values show the mean over the nine algorithm--schedule pairs, with the range in parentheses. Default pairs use seed means.}
\label{tab:size_sweepq}
\begin{tabular}{llll}
\toprule Workload & 0.6B & 1.7B & 4B \\
\midrule
Default & 54.4 (53.3--56.1) & 70.7 (69.6--71.9) & 80.7 (79.6--81.7) \\
L=1K & 55.0 (53.0--56.4) & 70.1 (68.8--71.2) & 80.6 (78.8--83.4) \\
L=4K & 54.3 (53.0--55.4) & 70.6 (69.4--71.4) & 80.4 (79.4--82.0) \\
n=4 & 53.2 (50.2--55.0) & 70.3 (68.4--72.4) & 80.2 (79.0--81.4) \\
n=16 & 56.2 (54.4--58.0) & 71.5 (69.6--72.4) & 80.5 (79.6--82.4) \\
P=64 & 53.8 (52.8--55.8) & 70.3 (68.0--71.2) & 80.2 (78.8--81.2) \\
P=256 & 55.4 (53.2--59.0) & 70.9 (68.6--73.2) & 80.6 (80.0--81.6) \\
\bottomrule
\end{tabular}

\end{table}

\begin{table}[htbp]
\centering\small\setlength{\tabcolsep}{4pt}
\caption{Q3 cross-scale scores from the separate scoring analysis after all target runs for a size finish, recorded in data/q3\_scores\_1.7b.json and data/q3\_scores\_4b.json and detailed in Appendix~\ref{app:freeze}. Cost MAPE and maximum APE use 63 configuration means from the first-50 window. Pred.\ is the \emph{ex ante} forecast. The 1.7B forecast was frozen before the first 1.7B run, and the 4B forecast was fitted on 0.6B and 1.7B before any 4B measurement. Linear is the parameter count baseline, and Cond.\ uses target token work. Speedup MAE uses 42 matched scheduler speedups, and Spearman uses configuration costs. Cost errors and memory APE are percentages, and idle MAE is in percentage points. Idle and memory scores use the primary forecasts. At 4B, Linear covers only two configurations, there is no idle forecast, and memory APE covers GRPO and DAPO Sync. A dash means unavailable.}
\label{tab:q3}
\fitwidth{\begin{tabular}{lrrrrrrrrrr}
\toprule
 & \multicolumn{3}{c}{Cost MAPE} & Max APE & \multicolumn{2}{c}{Speedup MAE} & \multicolumn{2}{c}{Spearman} & Idle MAE & Mem.\ APE \\
\cmidrule(lr){2-4}\cmidrule(lr){5-5}\cmidrule(lr){6-7}\cmidrule(lr){8-9}\cmidrule(lr){10-10}\cmidrule(lr){11-11}
Target & Pred. & Linear & Cond. & Pred. & Pred. & Linear & Pred. & Linear & Pred. & Pred. \\
\midrule
1.7B & 128.6 & 140.1 & 100.7 & 233.2 & 0.094 & 0.089 & 0.981 & 0.976 & 4.2 & 0.05 \\
4B & 12.0 & -- & 15.4 & 42.4 & 0.043 & -- & 0.956 & -- & -- & 0.90 \\
\bottomrule
\end{tabular}
}
\end{table}

\subsection{Phase error of the 1.7B forecast}\label{app:why17}
This subsection expands on ``Why the first fit was wrong'' in Section~\ref{sec:prospective}. Generation accounts for 58\% of the summed overestimate and training for 41\%. The frozen GRPO Sync forecast gives 202.0 versus 64.9 seconds for generation and 262.1 versus 136.7 for training, as Table~\ref{tab:size_phase} shows. Attempted response token counts are 16\% higher at 0.6B than at 1.7B by geometric mean. With measured 1.7B tokens, the conditional forecast still overestimates every configuration by 1.66--2.34$\times$. Across configurations, ratios of generation time per attempted response token between sizes are 0.78--1.21. Median effective throughput rose from 14.6 to 38.0 TFLOP/s in generation and from 56.3 to 91.7 in training. Measured 1.7B update time is 0.71--1.45 times that at 0.6B. Both models have 28 layers and the same KV cache bytes per token, consistent with decoding costs driven more by memory traffic and overhead per token than by FLOPs. Also, larger training matrices may enable better GPU use under offloading. We did not profile kernels, so these are hypotheses. Figure~\ref{fig:forecast_phase_error} in Appendix~\ref{app:score4b} plots generation and training ratios for every configuration at 1.7B and 4B.

\subsection{4B score details}\label{app:score4b}
\begin{figure}[htbp]
\centering\includegraphics[width=\linewidth]{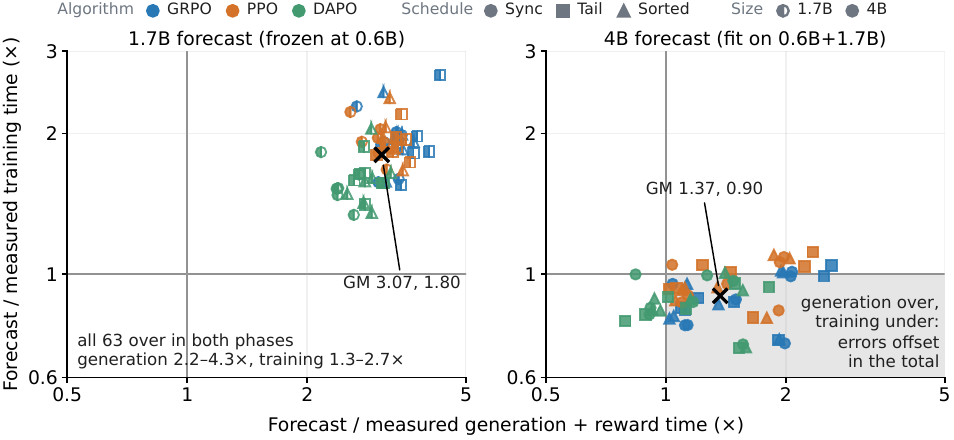}
\caption{Phase forecast error for all 63 configurations at each size. Color marks algorithm, marker marks schedule, half-filled is 1.7B, and filled is 4B. Each point shows forecast over measured ratios for generation plus reward on the horizontal axis and training on the vertical axis in the first-50 window, with a black cross at the geometric mean. The 1.7B forecast, frozen at 0.6B, overestimates both phases in every configuration, with geometric means of 3.07$\times$ for generation and 1.80$\times$ for training, and ranges 2.2--4.3$\times$ and 1.3--2.7$\times$. The 4B forecast, fitted on 0.6B+1.7B and fixed before any 4B measurement, overestimates generation at 1.37$\times$ and underestimates training at 0.90$\times$, with 41 of 63 configurations in the shaded quadrant where errors partly cancel.}
\label{fig:forecast_phase_error}
\end{figure}

Table~\ref{tab:size_cost} and Tables~\ref{tab:sizeconfigs}--\ref{tab:sizeconfigs3} compare 4B forecasts with measurements. The 4B forecast over measured ratios range from 0.79 to 1.42, with a geometric mean of 1.02. MAPE is 13.6\% for GRPO, 10.8\% for PPO, 11.6\% for DAPO, and 2.5\% across the 27 individually scored core runs. Mean signed error is $+1.6\%$ at the default workload, $-4.0\%$ and $-1.9\%$ at response limits 1K and 4K, $+24.3\%$ and $-10.9\%$ at $n=4$ and 16, and $+25.8\%$ and $-11.2\%$ at $P=64$ and 256. A two-GPU parallel efficiency below the assumed 0.85, discussed in Appendix~\ref{app:layout4b}, would shift these errors just as overly large intercepts would, because efficiency scales only the work terms. These scores do not separate the two causes. Across the 63 configurations, the geometric mean forecast over measured ratio is 1.37$\times$ for generation, with summed signed error $+1{,}560$\,s, and 0.90$\times$ for training, with $-2{,}138$\,s. Figure~\ref{fig:forecast_phase_error} plots both ratios for each configuration alongside those at 1.7B. With measured 4B token work, conditional forecast MAPE is 15.4\%, at 11.9\% on the default workload and 15.9\% on sweeps. The two stored Linear forecasts are 141.0 versus 265.6 seconds per update for GRPO Sync and 243.4 versus 426.5 for DAPO Sync, which are 43--47\% low. The two memory forecasts give a training allocator peak of 34.25\,GiB versus measured peaks of 34.56 and 34.57 for GRPO and DAPO Sync, with 0.90\% APE, and a device peak of 38.26\,GiB versus 38.25, with 0.04\% APE. There is no 4B idle forecast.

\FloatBarrier
\section{Detailed Limitations}\label{app:limits}
\textbf{First-50 window versus whole runs.} In an October 28 snapshot of the 72 core runs then complete, with 27 at 0.6B, 27 at 1.7B, and 18 at 4B, updates 51--100 average 1.045$\times$ the first-50 update time, with a median of 1.014. The difference comes almost entirely from token workload: rescaling by measured tokens reduces MAPE for predicting updates 51--100 from 8.23\% to 1.88\%. Thus, first-50 $\times$ 100 undercounts GPU-hours over 100 updates by 3.25\% overall and by 9.08\% for DAPO, whose acceptance rate falls later in training. For DAPO at 4B, the undercount is 10.45\%. Also, first-50 $\times$ 100 overstates Tail speedups over Sync by 0.92--8.34\%.

\FloatBarrier
\section{Provenance, Exclusions, and Proposal Changes}\label{app:provenance}
Runs shared the node with other jobs. Four 0.6B runs carry a flag for a foreign process on the device: GRPO--Sorted--s3, PPO--Sync--n4, DAPO--Sorted--p64, and DAPO--Tail--p64. Five 1.7B runs carry the same flag: GRPO--Sorted--s2, DAPO--Sorted--s2, and DAPO--Sync--s1 to s3. No 4B run does. The CSVs keep provenance flags for each run, failed attempts, and source commits. We exclude warmup for each attempt, known weight synchronization stalls, and clock corrections. Appendix~\ref{app:ablation} reruns 12 Sync configurations at 0.6B on a dedicated GPU. No formal 0.6B run reached the DAPO sampling cap, while two 4B attempts did, as detailed in Appendix~\ref{app:caphit}.

\subsection{Changes from the proposal}\label{app:changes}
Table~\ref{tab:changes} lists every departure from the proposal. One narrows the questions in Section~\ref{sec:intro}: we dropped Qwen3-8B, the proposed fourth size, on November 7, 2026, after all 4B runs finished and were scored, before any 8B run or forecast freeze. Thus, Q1 and Q2 now cover 0.6B, 1.7B, and 4B, and Q3 targets 1.7B and 4B. We report no 8B result, forecast, or score. All other revisions bound the reported evidence without changing the questions.

\begin{table}[htbp]
\centering\small
\caption{Changes from the proposal and where each is handled.}
\label{tab:changes}
\begin{tabular}{>{\raggedright\arraybackslash}p{0.27\linewidth}>{\raggedright\arraybackslash}p{0.31\linewidth}>{\raggedright\arraybackslash}p{0.32\linewidth}}
\toprule Proposal & This draft & Handling \\
\midrule
Exclusive 8$\times$A100 node & One GPU per run, two at 4B, on a shared 8$\times$A100 node & Table~\ref{tab:design}, Section~\ref{sec:prospective}, and the dedicated GPU ablation in Appendix~\ref{app:ablation} \\
GPU idle time & Request idle (Eq.~\ref{eq:idle}) as primary & Utilization idle in Table~\ref{tab:systems} \\
Throughput, reserved memory, KV allocation, MFU/HFU & Reported for core runs & Tables~\ref{tab:systems} and \ref{tab:memory} \\
Stage model $Y=\alpha W+\beta$ & $\beta=0$ fitted on 0.6B for the 1.7B forecast, and $\beta\ge0$ fitted on 0.6B and 1.7B for the 4B forecast & 0.6B intercepts as diagnostics in Table~\ref{tab:coef}, used in the 4B forecast in Section~\ref{sec:prospective} \\
$W$ from FLOPs, transfer/live-memory bytes, and tokens & FLOPs from tokens; BF16 weight bytes & Appendix~\ref{app:work} \\
Sweep quality at update 50 & Fixed-budget 2K re-validation primary & Own limit value secondary in Table~\ref{tab:sweepq} \\
Sweep quality versus GPU-hours & Tabulated per run only & Table~\ref{tab:allruns}; core runs in Figure~\ref{fig:quality} \\
Exclude only two warm-up updates & Also exclude weight sync stalls above $\max(10\,\mathrm{s},5\times$median$)$ and one clock correction interval & Section~\ref{sec:window}; counts in the CSVs \\
Report largest model and workload feasibility probes separately & Two-GPU efficiency probe in Appendix~\ref{app:layout4b}; 1.7B layout in the frozen artifact, 4B two-GPU layout in the 4B forecast & Reported with the target measurements \\
7K training problems & 6,990 after filtering & Section~\ref{sec:training} \\
324 runs over four sizes, up to 8B & 243 runs, 81 each at 0.6B, 1.7B, and 4B; 8B dropped before any 8B run or forecast freeze & Questions narrowed to three sizes, Section~\ref{sec:intro}; no 8B rows or columns \\
\bottomrule
\end{tabular}
\end{table}

\begin{table}[htbp]
\centering\small
\caption{Supplementary archive in data/ and scripts/. Generated summaries derive from checksummed inputs, and no bundled file carries server paths or usernames.}
\label{tab:files}
\begin{tabular}{lp{0.55\linewidth}}
\toprule File & Contents \\
\midrule \texttt{data/runs\_06b.csv} & All 81 quality, memory, hardware, cost, token, and provenance summaries. \\
\texttt{data/fit\_first50\_06b.csv} & Selected time/work rows, valid-step counts and hashes, weights, and occupancy. \\
\texttt{data/idle\_first50\_06b.csv} & Matched request idle, ledger diagnostics, and observation coverage. \\
\texttt{data/cross\_validation.csv} & All 63 validation predictions, measurements, and errors. \\
\texttt{data/coefficients.csv} & Phase coefficients and constrained-fit diagnostics. \\
\texttt{data/val2k\_equivalence.json} & Offline/online 2K validation equivalence check. \\
\texttt{data/retiming\_06b.csv} & The 21 same-seed re-timing pairs, generated. \\
\texttt{data/measured\_06b\_configs.csv} & 0.6B values for each configuration in the cross-size tables, generated. \\
\texttt{data/frozen\_1.7b/} & Version of the write-once 1.7B forecast with paths redacted, original SHA-256 \texttt{ece503fe7ede322a}\ldots\ kept on the training server, its checksummed inputs, and a manifest with both hashes and the redaction rule. \\
\texttt{data/frozen\_4b/} & Version of the 4B forecast with paths redacted, original SHA-256 \texttt{87228a35d8cf0f72}\ldots\ kept on the training server, its checksummed inputs, and a manifest with both hashes and the redaction rule. \\
\texttt{data/frozen\_forecasts\_17b.csv} & 1.7B time, linear baseline, idle, and memory forecasts, generated. \\
\texttt{data/q3\_scores\_1.7b.json} & 1.7B Q3 score: summary scores, values for each configuration, and hashes, described in Appendix~\ref{app:freeze}. \\
\texttt{data/q3\_scores\_4b.json} & 4B Q3 score: summary scores, values for each configuration, and hashes, described in Appendix~\ref{app:freeze}. \\
\texttt{data/manifest.json} & Snapshot, selection rules, path scrub record, and SHA-256 hashes. \\
\texttt{data/live\_progress.json} & Completed runs at larger sizes and coverage counts written by the live update. \\
\texttt{scripts/build\_results.py} & CPU-only table/figure generation and consistency checks. \\
\texttt{scripts/build\_frozen\_forecast.py} & Frozen forecast export that can verify each original against its redacted copy. \\
\texttt{scripts/size\_tables.py} & Cross-size, coverage, and live tables from 0.6B data, frozen forecasts, and completed runs. \\
\texttt{scripts/update\_live\_results.py} & Adds completed runs at larger sizes and never fits or launches jobs. \\
\texttt{data/ablation\_dedicated\_pairs.csv} & The 12 Sync pairs of the ablation on a dedicated GPU, with phase times, token work, predicted time, and paired differences for each pair. \\
\texttt{data/ablation\_dedicated\_concurrency.csv} & Jobs on the shared node and residuals by phase for the 81 shared 0.6B runs used in the concurrency fit. \\
\texttt{data/ablation\_dedicated.json} & Summary statistics of the ablation quoted in Section~\ref{sec:ablation} and Appendix~\ref{app:ablation}. \\
\texttt{scripts/ablation\_dedicated.py} & Ablation analysis with the first-50 window, work model, and fitted functions of the main study. \\
\texttt{scripts/fig\_ablation\_dedicated.py} & Figure~\ref{fig:ablation} and Tables~\ref{tab:ablation_summary} and~\ref{tab:ablation_pairs}. \\
\texttt{data/idle\_bound\_runs.json} & One record for each of the 81 Sync runs with its matched Tail and Sorted runs, giving the bound and its terms in Section~\ref{sec:idlebound}. \\
\texttt{scripts/fig\_idle\_bound.py} & Figure~\ref{fig:idle_bound} and the rows of Table~\ref{tab:idle_bound}. \\
\bottomrule
\end{tabular}
\end{table}
\FloatBarrier

\subsection{Sampling cap hits at 4B}\label{app:caphit}
The first 4B DAPO Tail attempt with seed 1 started at 21:26:28 CST on October 23, hit the DAPO sampling cap during update 67 after 33,554\,s on two GPUs, or 18.6 GPU-hours, and counts as a failed cost outcome. We restarted it from scratch with the same seed on October 31, and it completed all 100 updates with a first-50 time of 480.0 seconds per update. The first 4B DAPO Tail attempt at $n=4$ started at 01:01:54 CST on November 2 and hit the cap during update 31 after 7,686\,s on two GPUs, or 4.3 GPU-hours. We restarted it from scratch with the same settings that day, and it completed all 50 updates at 281.1 seconds per update. As with other failed attempts in Section~\ref{sec:window}, GPU-hours from both failed attempts count toward each run's recorded total GPU-hours in Appendix~\ref{app:live}, and the launch queue log records their starts and ends. Both restarts depart from the original protocol, under which a cap hit ends the run as a failed cost outcome without a rerun. Thus, the scored first-50 times for these runs come from restarts that finished without hitting the cap.

\section{Predictions by Configuration}\label{app:sizeconfigs}
Table~\ref{tab:size_phase} shows the phase split at the default workload. Tables~\ref{tab:sizeconfigs}--\ref{tab:sizeconfigs3} list 1.7B and 4B forecasts for all configurations alongside 0.6B measurements, with the 1.7B forecast frozen before the first 1.7B run and the 4B forecast fitted on 0.6B and 1.7B. Target measurements, complete for 1.7B and 4B, appear only for sizes whose forecast artifacts we verified by hash first. At 1.7B, Pred.\ is 0.1--3.5\% lower than Linear at the default workload and up to 17.6\% lower across the 63 configurations, with the largest gap for GRPO--Tail at $L_{\max}=$4K. DAPO--Sorted at $n=4$ is the only configuration where Pred.\ exceeds Linear, by 1.4\%. Both exceed measured 1.7B times in every configuration, as Section~\ref{sec:prospective} shows.

\begin{table}[htbp]
\centering\small
\caption{Phase times at the default workload in seconds per update over the first-50 window. 0.6B shows measured mean $\pm$ SD. Pred.\ is the \emph{ex ante} forecast by phase. The 1.7B forecast was frozen, and the 4B forecast was fitted on 0.6B and 1.7B. Meas.\ is the measured mean at the target size.}
\label{tab:size_phase}
\begin{tabular}{llrrrrr}
\toprule
 &  & 0.6B & \multicolumn{2}{c}{1.7B} & \multicolumn{2}{c}{4B} \\
\cmidrule(lr){3-3}\cmidrule(lr){4-5}\cmidrule(lr){6-7}
Algorithm & Schedule & Meas. & Pred. & Meas. & Pred. & Meas. \\
\midrule
\multicolumn{7}{l}{\emph{(a) Generation + reward (s/update)}} \\
GRPO & Sync & $71.0 \pm 0.5$ & 202.0 & 64.9 & 91.2 & 60.9 \\
GRPO & Tail & $101.2 \pm 4.6$ & 292.4 & 77.6 & 111.0 & 75.0 \\
GRPO & Sorted & $103.5 \pm 0.5$ & 297.6 & 88.3 & 120.8 & 89.2 \\
PPO & Sync & $65.4 \pm 2.4$ & 181.9 & 60.3 & 83.6 & 58.7 \\
PPO & Tail & $79.5 \pm 3.4$ & 226.7 & 68.0 & 98.4 & 67.7 \\
PPO & Sorted & $87.7 \pm 2.5$ & 256.3 & 82.7 & 113.2 & 84.1 \\
DAPO & Sync & $129.6 \pm 3.3$ & 364.2 & 153.0 & 216.2 & 184.7 \\
DAPO & Tail & $195.9 \pm 4.4$ & 547.8 & 196.7 & 270.7 & 241.2 \\
DAPO & Sorted & $149.5 \pm 2.9$ & 426.9 & 146.7 & 205.6 & 178.4 \\
\midrule
\multicolumn{7}{l}{\emph{(b) Training (s/update)}} \\
GRPO & Sync & $94.4 \pm 3.7$ & 262.1 & 136.7 & 175.2 & 198.6 \\
GRPO & Tail & $92.3 \pm 2.4$ & 257.0 & 130.2 & 163.6 & 187.8 \\
GRPO & Sorted & $96.8 \pm 1.3$ & 269.1 & 134.6 & 171.7 & 199.3 \\
PPO & Sync & $169.1 \pm 3.2$ & 478.6 & 263.5 & 332.3 & 348.8 \\
PPO & Tail & $155.1 \pm 8.9$ & 434.9 & 221.7 & 319.4 & 317.1 \\
PPO & Sorted & $161.7 \pm 5.4$ & 462.6 & 246.9 & 324.8 & 346.7 \\
DAPO & Sync & $81.5 \pm 1.4$ & 223.4 & 146.6 & 205.1 & 235.5 \\
DAPO & Tail & $81.4 \pm 1.9$ & 228.0 & 138.4 & 198.0 & 234.7 \\
DAPO & Sorted & $81.1 \pm 0.7$ & 224.0 & 139.4 & 206.6 & 233.9 \\
\midrule
\multicolumn{7}{l}{\emph{(c) Other (s/update)}} \\
GRPO & Sync & $2.7 \pm 0.4$ & 7.9 & 3.9 & 4.4 & 6.2 \\
GRPO & Tail & $2.3 \pm 0.1$ & 7.1 & 3.9 & 4.4 & 6.2 \\
GRPO & Sorted & $2.3 \pm 0.1$ & 7.4 & 3.9 & 4.4 & 6.3 \\
PPO & Sync & $2.5 \pm 0.1$ & 7.6 & 3.9 & 4.4 & 6.2 \\
PPO & Tail & $2.3 \pm 0.1$ & 7.1 & 3.7 & 4.3 & 5.9 \\
PPO & Sorted & $2.3 \pm 0.1$ & 7.2 & 3.8 & 4.3 & 6.3 \\
DAPO & Sync & $3.0 \pm 0.2$ & 8.5 & 4.1 & 4.5 & 6.3 \\
DAPO & Tail & $2.4 \pm 0.1$ & 7.3 & 3.8 & 4.4 & 6.2 \\
DAPO & Sorted & $2.4 \pm 0.1$ & 7.2 & 3.7 & 4.4 & 6.1 \\
\bottomrule
\end{tabular}

\end{table}
\FloatBarrier
{\footnotesize\setlength{\tabcolsep}{2pt}
\begin{longtable}{lllrrrrrrr}
\caption{Seconds per update for all 63 configurations in the first-50 window. Default cells show mean and SD, and sweeps are single runs. Forecast cells come only from forecast artifacts verified by hash. The 1.7B forecast was frozen before measurement, and the 4B forecast was fitted on 0.6B and 1.7B. A dash means no forecast. At 4B, Linear covers GRPO and DAPO Sync only.}\label{tab:sizeconfigs}\\
\toprule
 &  &  & 0.6B & \multicolumn{3}{c}{1.7B} & \multicolumn{3}{c}{4B} \\
\cmidrule(lr){4-4}\cmidrule(lr){5-7}\cmidrule(lr){8-10}
Alg. & Schedule & Workload & Meas. & Pred. & Linear & Meas. & Pred. & Linear & Meas. \\
\midrule\endfirsthead
\toprule
 &  &  & 0.6B & \multicolumn{3}{c}{1.7B} & \multicolumn{3}{c}{4B} \\
\cmidrule(lr){4-4}\cmidrule(lr){5-7}\cmidrule(lr){8-10}
Alg. & Schedule & Workload & Meas. & Pred. & Linear & Meas. & Pred. & Linear & Meas. \\
\midrule\endhead
\bottomrule\endfoot
GRPO & Sync & Default & 168.1 (4.3) & 471.9 & 485.2 & 205.5 (3.6) & 270.7 & 141.0 & 265.6 (6.6) \\
GRPO & Sync & L=1K & 150.8 & 379.4 & 435.2 & 183.6 & 260.9 & -- & 287.6 \\
GRPO & Sync & L=4K & 239.4 & 577.6 & 691.0 & 238.0 & 274.2 & -- & 281.5 \\
GRPO & Sync & n=4 & 89.0 & 247.8 & 256.9 & 123.8 & 181.2 & -- & 146.1 \\
GRPO & Sync & n=16 & 347.7 & 962.4 & 1003.7 & 397.2 & 433.1 & -- & 505.5 \\
GRPO & Sync & P=64 & 88.0 & 246.4 & 253.9 & 108.7 & 177.0 & -- & 145.3 \\
GRPO & Sync & P=256 & 347.9 & 960.4 & 1004.2 & 396.4 & 440.0 & -- & 515.2 \\
GRPO & Tail & Default & 195.8 (7.0) & 556.5 & 565.2 & 211.7 (2.4) & 279.1 & -- & 269.0 (1.4) \\
GRPO & Tail & L=1K & 164.4 & 448.8 & 474.7 & 207.2 & 284.0 & -- & 295.8 \\
GRPO & Tail & L=4K & 306.1 & 728.0 & 883.5 & 218.5 & 256.2 & -- & 258.8 \\
GRPO & Tail & n=4 & 103.7 & 294.7 & 299.4 & 113.8 & 188.9 & -- & 138.5 \\
GRPO & Tail & n=16 & 370.9 & 1035.4 & 1070.8 & 416.9 & 459.7 & -- & 503.7 \\
GRPO & Tail & P=64 & 97.4 & 279.3 & 281.2 & 112.4 & 196.7 & -- & 138.1 \\
GRPO & Tail & P=256 & 375.9 & 1022.2 & 1085.0 & 419.4 & 465.3 & -- & 508.8 \\
GRPO & Sorted & Default & 202.6 (1.0) & 574.0 & 584.7 & 226.8 (3.5) & 296.9 & -- & 294.8 (6.8) \\
GRPO & Sorted & L=1K & 170.3 & 458.1 & 491.6 & 214.7 & 292.3 & -- & 299.3 \\
GRPO & Sorted & L=4K & 291.9 & 710.3 & 842.6 & 259.0 & 293.3 & -- & 289.0 \\
GRPO & Sorted & n=4 & 108.3 & 311.1 & 312.7 & 118.3 & 207.4 & -- & 159.0 \\
GRPO & Sorted & n=16 & 373.2 & 1052.4 & 1077.3 & 432.3 & 469.2 & -- & 535.4 \\
GRPO & Sorted & P=64 & 109.0 & 313.0 & 314.6 & 124.3 & 209.3 & -- & 159.7 \\
GRPO & Sorted & P=256 & 394.0 & 1084.6 & 1137.3 & 431.8 & 459.0 & -- & 532.9 \\
PPO & Sync & Default & 237.0 (5.5) & 668.0 & 684.1 & 327.6 (28.7) & 420.2 & -- & 413.7 (6.0) \\
PPO & Sync & L=1K & 206.8 & 539.9 & 597.0 & 281.4 & 418.4 & -- & 445.4 \\
PPO & Sync & L=4K & 281.2 & 775.4 & 811.8 & 336.6 & 419.6 & -- & 403.7 \\
PPO & Sync & n=4 & 136.8 & 363.3 & 395.0 & 161.5 & 262.7 & -- & 223.2 \\
PPO & Sync & n=16 & 460.7 & 1305.4 & 1330.0 & 604.5 & 729.1 & -- & 783.2 \\
PPO & Sync & P=64 & 116.5 & 328.9 & 336.2 & 157.1 & 271.1 & -- & 225.3 \\
PPO & Sync & P=256 & 452.6 & 1306.0 & 1306.4 & 612.0 & 722.0 & -- & 801.8 \\
PPO & Tail & Default & 236.9 (6.4) & 668.7 & 683.8 & 293.4 (0.8) & 422.1 & -- & 390.7 (3.3) \\
PPO & Tail & L=1K & 215.0 & 607.4 & 620.7 & 288.4 & 414.5 & -- & 453.9 \\
PPO & Tail & L=4K & 280.2 & 785.1 & 808.8 & 312.9 & 412.3 & -- & 382.5 \\
PPO & Tail & n=4 & 121.7 & 349.6 & 351.3 & 157.3 & 275.0 & -- & 213.1 \\
PPO & Tail & n=16 & 438.8 & 1261.5 & 1266.7 & 610.0 & 747.9 & -- & 793.4 \\
PPO & Tail & P=64 & 132.0 & 362.2 & 381.0 & 156.5 & 265.8 & -- & 219.2 \\
PPO & Tail & P=256 & 500.8 & 1407.0 & 1445.6 & 659.8 & 724.1 & -- & 759.3 \\
PPO & Sorted & Default & 251.8 (7.6) & 726.1 & 726.9 & 333.4 (5.0) & 442.3 & -- & 437.1 (7.1) \\
PPO & Sorted & L=1K & 228.2 & 636.6 & 658.7 & 307.6 & 431.1 & -- & 461.2 \\
PPO & Sorted & L=4K & 335.1 & 887.3 & 967.2 & 338.3 & 411.3 & -- & 427.2 \\
PPO & Sorted & n=4 & 139.3 & 398.5 & 402.2 & 171.9 & 291.1 & -- & 231.7 \\
PPO & Sorted & n=16 & 505.5 & 1453.6 & 1459.2 & 627.2 & 732.1 & -- & 807.0 \\
PPO & Sorted & P=64 & 143.9 & 401.7 & 415.3 & 178.5 & 296.6 & -- & 237.7 \\
PPO & Sorted & P=256 & 513.3 & 1432.2 & 1481.7 & 643.0 & 749.2 & -- & 777.1 \\
DAPO & Sync & Default & 214.1 (2.7) & 596.0 & 618.0 & 303.6 (15.4) & 425.9 & 243.4 & 426.5 (3.0) \\
DAPO & Sync & L=1K & 175.2 & 488.8 & 505.8 & 254.8 & 394.8 & -- & 399.3 \\
DAPO & Sync & L=4K & 283.8 & 678.9 & 819.2 & 336.2 & 416.5 & -- & 458.5 \\
DAPO & Sync & n=4 & 135.4 & 371.7 & 390.9 & 183.5 & 292.4 & -- & 259.7 \\
DAPO & Sync & n=16 & 380.8 & 1064.3 & 1099.2 & 502.6 & 639.9 & -- & 748.8 \\
DAPO & Sync & P=64 & 109.0 & 299.8 & 314.5 & 154.4 & 263.8 & -- & 224.1 \\
DAPO & Sync & P=256 & 423.0 & 1200.4 & 1221.1 & 607.8 & 765.8 & -- & 874.4 \\
DAPO & Tail & Default & 279.7 (6.3) & 783.0 & 807.5 & 338.9 (11.1) & 473.1 & -- & 482.1 (1.8) \\
DAPO & Tail & L=1K & 242.6 & 679.4 & 700.2 & 312.4 & 449.4 & -- & 439.0 \\
DAPO & Tail & L=4K & 335.7 & 850.4 & 969.1 & 350.5 & 460.6 & -- & 482.8 \\
DAPO & Tail & n=4 & 193.5 & 541.8 & 558.5 & 214.3 & 347.5 & -- & 281.1 \\
DAPO & Tail & n=16 & 465.2 & 1279.8 & 1342.9 & 598.0 & 713.7 & -- & 839.4 \\
DAPO & Tail & P=64 & 146.0 & 418.1 & 421.6 & 171.4 & 320.2 & -- & 239.5 \\
DAPO & Tail & P=256 & 547.5 & 1513.5 & 1580.4 & 671.1 & 773.2 & -- & 977.7 \\
DAPO & Sorted & Default & 233.0 (3.6) & 658.1 & 672.5 & 289.8 (3.6) & 416.5 & -- & 418.5 (5.8) \\
DAPO & Sorted & L=1K & 234.3 & 610.3 & 676.4 & 286.0 & 401.8 & -- & 404.8 \\
DAPO & Sorted & L=4K & 327.5 & 802.8 & 945.4 & 318.3 & 392.7 & -- & 432.4 \\
DAPO & Sorted & n=4 & 133.9 & 391.9 & 386.5 & 179.7 & 305.2 & -- & 255.5 \\
DAPO & Sorted & n=16 & 398.7 & 1122.8 & 1151.0 & 523.0 & 650.0 & -- & 735.2 \\
DAPO & Sorted & P=64 & 130.3 & 368.8 & 376.1 & 150.2 & 271.6 & -- & 227.5 \\
DAPO & Sorted & P=256 & 432.1 & 1242.0 & 1247.4 & 617.4 & 717.1 & -- & 820.7 \\
\end{longtable}}

{\footnotesize\setlength{\tabcolsep}{5pt}
\begin{longtable}{lllrrrrr}
\caption{Request idle in percent, defined by Eq.~\ref{eq:idle}, over the first-50 window for all 63 configurations. Pred.\ is the primary idle forecast, frozen at 1.7B, shown beside measurements. Default cells show mean and SD, and sweeps are single runs. There is no idle forecast at 4B, so a dash marks those cells.}\label{tab:sizeconfigs2}\\
\toprule
 &  &  & 0.6B & \multicolumn{2}{c}{1.7B} & \multicolumn{2}{c}{4B} \\
\cmidrule(lr){4-4}\cmidrule(lr){5-6}\cmidrule(lr){7-8}
Alg. & Schedule & Workload & Meas. & Pred. & Meas. & Pred. & Meas. \\
\midrule\endfirsthead
\toprule
 &  &  & 0.6B & \multicolumn{2}{c}{1.7B} & \multicolumn{2}{c}{4B} \\
\cmidrule(lr){4-4}\cmidrule(lr){5-6}\cmidrule(lr){7-8}
Alg. & Schedule & Workload & Meas. & Pred. & Meas. & Pred. & Meas. \\
\midrule\endhead
\bottomrule\endfoot
GRPO & Sync & Default & 51.2 (1.6) & 51.2 & 53.6 (0.4) & -- & 55.8 (0.3) \\
GRPO & Sync & L=1K & 36.2 & 44.9 & 45.9 & -- & 44.5 \\
GRPO & Sync & L=4K & 64.6 & 62.7 & 65.5 & -- & 68.5 \\
GRPO & Sync & n=4 & 50.1 & 52.9 & 56.7 & -- & 59.8 \\
GRPO & Sync & n=16 & 48.6 & 50.9 & 51.3 & -- & 52.7 \\
GRPO & Sync & P=64 & 49.7 & 52.7 & 57.0 & -- & 60.0 \\
GRPO & Sync & P=256 & 50.5 & 51.0 & 52.0 & -- & 53.0 \\
GRPO & Tail & Default & 44.1 (0.2) & 43.5 & 43.7 (0.2) & -- & 43.4 (0.2) \\
GRPO & Tail & L=1K & 39.1 & 40.6 & 40.7 & -- & 37.8 \\
GRPO & Tail & L=4K & 50.0 & 47.9 & 49.3 & -- & 48.7 \\
GRPO & Tail & n=4 & 42.0 & 43.0 & 43.6 & -- & 39.7 \\
GRPO & Tail & n=16 & 43.4 & 43.6 & 43.2 & -- & 44.5 \\
GRPO & Tail & P=64 & 42.2 & 43.0 & 43.0 & -- & 40.7 \\
GRPO & Tail & P=256 & 43.1 & 43.7 & 43.0 & -- & 44.4 \\
GRPO & Sorted & Default & 30.7 (0.8) & 43.8 & 32.0 (0.4) & -- & 33.6 (0.1) \\
GRPO & Sorted & L=1K & 27.1 & 42.2 & 29.1 & -- & 28.0 \\
GRPO & Sorted & L=4K & 36.4 & 47.1 & 38.8 & -- & 40.1 \\
GRPO & Sorted & n=4 & 31.5 & 38.4 & 33.5 & -- & 33.2 \\
GRPO & Sorted & n=16 & 29.8 & 46.5 & 30.4 & -- & 31.1 \\
GRPO & Sorted & P=64 & 32.9 & 42.8 & 34.8 & -- & 35.7 \\
GRPO & Sorted & P=256 & 28.8 & 44.4 & 30.1 & -- & 30.6 \\
PPO & Sync & Default & 50.1 (2.0) & 51.7 & 53.5 (0.3) & -- & 55.5 (0.3) \\
PPO & Sync & L=1K & 36.6 & 45.5 & 46.3 & -- & 44.2 \\
PPO & Sync & L=4K & 65.0 & 62.0 & 65.7 & -- & 67.9 \\
PPO & Sync & n=4 & 50.5 & 53.5 & 57.1 & -- & 60.6 \\
PPO & Sync & n=16 & 46.8 & 51.1 & 51.5 & -- & 52.4 \\
PPO & Sync & P=64 & 48.3 & 53.5 & 58.1 & -- & 60.9 \\
PPO & Sync & P=256 & 47.9 & 50.8 & 51.5 & -- & 52.9 \\
PPO & Tail & Default & 43.6 (1.0) & 44.2 & 44.4 (0.3) & -- & 43.0 (0.3) \\
PPO & Tail & L=1K & 39.9 & 40.7 & 41.3 & -- & 38.0 \\
PPO & Tail & L=4K & 49.6 & 49.2 & 48.9 & -- & 48.3 \\
PPO & Tail & n=4 & 41.1 & 43.2 & 43.2 & -- & 39.9 \\
PPO & Tail & n=16 & 42.7 & 44.0 & 43.0 & -- & 45.0 \\
PPO & Tail & P=64 & 42.1 & 43.9 & 43.9 & -- & 40.1 \\
PPO & Tail & P=256 & 42.9 & 43.8 & 43.5 & -- & 44.7 \\
PPO & Sorted & Default & 30.5 (1.4) & 44.1 & 32.3 (0.3) & -- & 33.7 (0.3) \\
PPO & Sorted & L=1K & 28.6 & 42.3 & 30.0 & -- & 28.4 \\
PPO & Sorted & L=4K & 36.9 & 47.5 & 39.2 & -- & 40.8 \\
PPO & Sorted & n=4 & 30.5 & 38.6 & 33.4 & -- & 32.1 \\
PPO & Sorted & n=16 & 28.1 & 46.4 & 30.3 & -- & 32.0 \\
PPO & Sorted & P=64 & 31.7 & 43.0 & 34.3 & -- & 35.5 \\
PPO & Sorted & P=256 & 27.8 & 44.4 & 30.4 & -- & 31.8 \\
DAPO & Sync & Default & 47.3 (1.0) & 52.4 & 51.8 (0.3) & -- & 53.8 (0.3) \\
DAPO & Sync & L=1K & 36.2 & 45.8 & 42.8 & -- & 44.6 \\
DAPO & Sync & L=4K & 64.4 & 64.1 & 62.5 & -- & 65.8 \\
DAPO & Sync & n=4 & 48.7 & 53.8 & 55.6 & -- & 59.3 \\
DAPO & Sync & n=16 & 45.4 & 51.2 & 51.3 & -- & 51.5 \\
DAPO & Sync & P=64 & 47.2 & 53.4 & 56.3 & -- & 59.8 \\
DAPO & Sync & P=256 & 47.2 & 51.3 & 50.0 & -- & 51.3 \\
DAPO & Tail & Default & 43.5 (0.1) & 43.9 & 43.8 (0.1) & -- & 42.2 (0.1) \\
DAPO & Tail & L=1K & 38.6 & 40.8 & 41.2 & -- & 38.0 \\
DAPO & Tail & L=4K & 49.1 & 49.7 & 47.5 & -- & 47.6 \\
DAPO & Tail & n=4 & 43.1 & 43.7 & 41.7 & -- & 38.2 \\
DAPO & Tail & n=16 & 42.6 & 43.6 & 42.8 & -- & 44.1 \\
DAPO & Tail & P=64 & 41.1 & 43.4 & 41.3 & -- & 38.9 \\
DAPO & Tail & P=256 & 42.6 & 43.8 & 43.1 & -- & 44.0 \\
DAPO & Sorted & Default & 33.9 (0.8) & 45.3 & 37.7 (0.4) & -- & 41.4 (0.3) \\
DAPO & Sorted & L=1K & 31.4 & 44.0 & 37.3 & -- & 37.6 \\
DAPO & Sorted & L=4K & 42.5 & 49.9 & 42.7 & -- & 48.9 \\
DAPO & Sorted & n=4 & 35.9 & 43.3 & 40.6 & -- & 44.6 \\
DAPO & Sorted & n=16 & 31.0 & 45.6 & 34.1 & -- & 39.1 \\
DAPO & Sorted & P=64 & 35.7 & 44.4 & 38.9 & -- & 43.1 \\
DAPO & Sorted & P=256 & 34.1 & 46.0 & 35.0 & -- & 40.3 \\
\end{longtable}}

{\footnotesize\setlength{\tabcolsep}{5pt}
\begin{longtable}{lllrrrrr}
\caption{Training allocator peak in GiB over the whole run for all 63 configurations, with the primary memory forecast. Default cells show mean and SD, and sweeps are single runs. The 4B forecast was fitted on 0.6B and 1.7B and covers GRPO and DAPO Sync only, so a dash marks the other 4B cells.}\label{tab:sizeconfigs3}\\
\toprule
 &  &  & 0.6B & \multicolumn{2}{c}{1.7B} & \multicolumn{2}{c}{4B} \\
\cmidrule(lr){4-4}\cmidrule(lr){5-6}\cmidrule(lr){7-8}
Alg. & Schedule & Workload & Meas. & Pred. & Meas. & Pred. & Meas. \\
\midrule\endfirsthead
\toprule
 &  &  & 0.6B & \multicolumn{2}{c}{1.7B} & \multicolumn{2}{c}{4B} \\
\cmidrule(lr){4-4}\cmidrule(lr){5-6}\cmidrule(lr){7-8}
Alg. & Schedule & Workload & Meas. & Pred. & Meas. & Pred. & Meas. \\
\midrule\endhead
\bottomrule\endfoot
GRPO & Sync & Default & 11.6 (0.0) & 32.0 & 32.1 (0.0) & 34.3 & 34.6 (0.0) \\
GRPO & Sync & L=1K & 11.1 & 32.0 & 32.1 & -- & 33.7 \\
GRPO & Sync & L=4K & 13.0 & 32.0 & 32.1 & -- & 36.5 \\
GRPO & Sync & n=4 & 11.6 & 32.0 & 32.1 & -- & 34.6 \\
GRPO & Sync & n=16 & 11.6 & 32.0 & 32.1 & -- & 34.6 \\
GRPO & Sync & P=64 & 11.6 & 32.0 & 32.1 & -- & 34.6 \\
GRPO & Sync & P=256 & 11.6 & 32.0 & 32.1 & -- & 34.6 \\
GRPO & Tail & Default & 11.6 (0.0) & 32.0 & 32.1 (0.0) & -- & 34.6 (0.0) \\
GRPO & Tail & L=1K & 11.1 & 32.0 & 32.1 & -- & 33.7 \\
GRPO & Tail & L=4K & 13.0 & 32.0 & 32.1 & -- & 36.5 \\
GRPO & Tail & n=4 & 11.6 & 32.0 & 32.1 & -- & 34.6 \\
GRPO & Tail & n=16 & 11.6 & 32.0 & 32.1 & -- & 34.6 \\
GRPO & Tail & P=64 & 11.6 & 32.0 & 32.1 & -- & 34.6 \\
GRPO & Tail & P=256 & 11.6 & 32.0 & 32.1 & -- & 34.6 \\
GRPO & Sorted & Default & 11.6 (0.0) & 32.0 & 32.1 (0.0) & -- & 34.6 (0.0) \\
GRPO & Sorted & L=1K & 11.1 & 32.0 & 32.1 & -- & 33.7 \\
GRPO & Sorted & L=4K & 13.0 & 32.0 & 32.1 & -- & 36.5 \\
GRPO & Sorted & n=4 & 11.6 & 32.0 & 32.1 & -- & 34.6 \\
GRPO & Sorted & n=16 & 11.6 & 32.0 & 32.1 & -- & 34.6 \\
GRPO & Sorted & P=64 & 11.6 & 32.0 & 32.1 & -- & 34.6 \\
GRPO & Sorted & P=256 & 11.6 & 32.0 & 32.1 & -- & 34.6 \\
PPO & Sync & Default & 11.6 (0.0) & 32.0 & 32.1 (0.0) & -- & 34.9 (0.0) \\
PPO & Sync & L=1K & 11.1 & 32.0 & 32.1 & -- & 33.8 \\
PPO & Sync & L=4K & 13.0 & 32.0 & 32.1 & -- & 37.1 \\
PPO & Sync & n=4 & 11.6 & 32.0 & 32.1 & -- & 34.9 \\
PPO & Sync & n=16 & 11.6 & 32.0 & 32.1 & -- & 34.9 \\
PPO & Sync & P=64 & 11.6 & 32.0 & 32.1 & -- & 34.9 \\
PPO & Sync & P=256 & 11.6 & 32.0 & 32.1 & -- & 34.9 \\
PPO & Tail & Default & 11.6 (0.0) & 32.0 & 32.1 (0.0) & -- & 34.9 (0.0) \\
PPO & Tail & L=1K & 11.1 & 32.0 & 32.1 & -- & 33.8 \\
PPO & Tail & L=4K & 13.0 & 32.0 & 32.1 & -- & 37.1 \\
PPO & Tail & n=4 & 11.6 & 32.0 & 32.1 & -- & 34.9 \\
PPO & Tail & n=16 & 11.6 & 32.0 & 32.1 & -- & 34.9 \\
PPO & Tail & P=64 & 11.6 & 32.0 & 32.1 & -- & 34.9 \\
PPO & Tail & P=256 & 11.6 & 32.0 & 32.1 & -- & 34.9 \\
PPO & Sorted & Default & 11.6 (0.0) & 32.0 & 32.1 (0.0) & -- & 34.9 (0.0) \\
PPO & Sorted & L=1K & 11.1 & 32.0 & 32.1 & -- & 33.8 \\
PPO & Sorted & L=4K & 13.0 & 32.0 & 32.1 & -- & 37.1 \\
PPO & Sorted & n=4 & 11.6 & 32.0 & 32.1 & -- & 34.9 \\
PPO & Sorted & n=16 & 11.6 & 32.0 & 32.1 & -- & 34.9 \\
PPO & Sorted & P=64 & 11.6 & 32.0 & 32.1 & -- & 34.9 \\
PPO & Sorted & P=256 & 11.6 & 32.0 & 32.1 & -- & 34.9 \\
DAPO & Sync & Default & 11.6 (0.0) & 32.0 & 32.1 (0.0) & 34.3 & 34.6 (0.0) \\
DAPO & Sync & L=1K & 11.1 & 32.0 & 32.1 & -- & 33.7 \\
DAPO & Sync & L=4K & 13.0 & 32.0 & 32.1 & -- & 36.5 \\
DAPO & Sync & n=4 & 11.6 & 32.0 & 32.1 & -- & 34.6 \\
DAPO & Sync & n=16 & 11.6 & 32.0 & 32.1 & -- & 34.6 \\
DAPO & Sync & P=64 & 11.6 & 32.0 & 32.1 & -- & 34.6 \\
DAPO & Sync & P=256 & 11.6 & 32.0 & 32.1 & -- & 34.6 \\
DAPO & Tail & Default & 11.6 (0.0) & 32.0 & 32.1 (0.0) & -- & 34.6 (0.0) \\
DAPO & Tail & L=1K & 11.1 & 32.0 & 32.1 & -- & 33.7 \\
DAPO & Tail & L=4K & 13.0 & 32.0 & 32.1 & -- & 36.5 \\
DAPO & Tail & n=4 & 11.6 & 32.0 & 32.1 & -- & 34.6 \\
DAPO & Tail & n=16 & 11.6 & 32.0 & 32.1 & -- & 34.6 \\
DAPO & Tail & P=64 & 11.6 & 32.0 & 32.1 & -- & 34.6 \\
DAPO & Tail & P=256 & 11.6 & 32.0 & 32.1 & -- & 34.6 \\
DAPO & Sorted & Default & 11.6 (0.0) & 32.0 & 32.1 (0.0) & -- & 34.6 (0.0) \\
DAPO & Sorted & L=1K & 11.1 & 32.0 & 32.1 & -- & 33.7 \\
DAPO & Sorted & L=4K & 13.0 & 32.0 & 32.1 & -- & 36.5 \\
DAPO & Sorted & n=4 & 11.6 & 32.0 & 32.1 & -- & 34.6 \\
DAPO & Sorted & n=16 & 11.6 & 32.0 & 32.1 & -- & 34.6 \\
DAPO & Sorted & P=64 & 11.6 & 32.0 & 32.1 & -- & 34.6 \\
DAPO & Sorted & P=256 & 11.6 & 32.0 & 32.1 & -- & 34.6 \\
\end{longtable}}

\clearpage
\section{Complete Formal-Run Results}\label{app:allruns}
% Both generated longtables are set at 8 pt here so that they fit the 6.5 in text
% width of arxiv.sty (its \small and \footnotesize are 9 pt); the generated files
% are unchanged. The tables contain no math, so the uncached 8-pt math fonts are
% not needed.
{\fontsize{8}{9.5}\selectfont
{\setlength{\tabcolsep}{4pt}
\begin{longtable}{lllrrrrrrrr}
\caption{All 81 completed formal runs, with accuracies in percent. Steps are valid first-50 steps. Seconds per update and attempted response tokens per update in thousands use the matched first-50 window. Fresh is new prompts drawn per update over the whole run, and GPU-h is recorded total GPU-hours, including evaluation, checkpointing, and failed attempts. Val@50, 2K is greedy validation at update 50 with a 2,048 token budget. It is online for runs trained at the 2K limit and an offline re-validation of the checkpoint at update 50 for the 18 response limit runs, whose online values at their own limit appear separately. MATH-500 is evaluated only for core runs at update 100.}\label{tab:allruns}\\
\toprule Algorithm & Schedule & Variant & Steps & s/update & Att.\ ktok & Fresh & GPU-h & Val@50, 2K & Val@50, own & MATH-500 \\ \midrule\endfirsthead
\toprule Algorithm & Schedule & Variant & Steps & s/update & Att.\ ktok & Fresh & GPU-h & Val@50, 2K & Val@50, own & MATH-500 \\ \midrule\endhead
\bottomrule\endfoot
GRPO & Sync & s1 & 48 & 163.1 & 776 & 128 & 4.57 & 54.0 &  & 52.0 \\
GRPO & Sync & s2 & 47 & 171.0 & 771 & 128 & 4.76 & 52.6 &  & 53.2 \\
GRPO & Sync & s3 & 48 & 170.2 & 784 & 128 & 9.78 & 53.2 &  & 50.4 \\
GRPO & Sync & L=1K & 48 & 150.8 & 613 & 128 & 4.26 & 54.8 & 52.4 & n/a \\
GRPO & Sync & L=4K & 48 & 239.4 & 961 & 128 & 3.46 & 55.4 & 55.6 & n/a \\
GRPO & Sync & n=4 & 48 & 89.0 & 400 & 128 & 1.31 & 53.6 &  & n/a \\
GRPO & Sync & n=16 & 47 & 347.7 & 1,605 & 128 & 4.96 & 57.2 &  & n/a \\
GRPO & Sync & P=64 & 48 & 88.0 & 400 & 64 & 1.30 & 53.4 &  & n/a \\
GRPO & Sync & P=256 & 48 & 347.9 & 1,596 & 256 & 4.95 & 53.2 &  & n/a \\
GRPO & Tail & s1 & 48 & 201.6 & 1,144 & 128 & 5.88 & 55.4 &  & 50.2 \\
GRPO & Tail & s2 & 48 & 188.0 & 1,086 & 128 & 5.68 & 55.2 &  & 50.6 \\
GRPO & Tail & s3 & 48 & 197.8 & 1,149 & 128 & 6.43 & 53.6 &  & 51.0 \\
GRPO & Tail & L=1K & 48 & 164.4 & 889 & 128 & 2.35 & 55.6 & 53.4 & n/a \\
GRPO & Tail & L=4K & 48 & 306.1 & 1,498 & 128 & 4.36 & 53.0 & 54.4 & n/a \\
GRPO & Tail & n=4 & 47 & 103.7 & 593 & 128 & 1.51 & 54.0 &  & n/a \\
GRPO & Tail & n=16 & 48 & 370.9 & 2,040 & 128 & 5.26 & 54.6 &  & n/a \\
GRPO & Tail & P=64 & 47 & 97.4 & 570 & 64 & 1.42 & 52.8 &  & n/a \\
GRPO & Tail & P=256 & 48 & 375.9 & 1,990 & 256 & 5.32 & 54.4 &  & n/a \\
GRPO & Sorted & s1 & 48 & 202.4 & 1,087 & 128 & 5.90 & 56.2 &  & 53.6 \\
GRPO & Sorted & s2 & 48 & 201.6 & 1,111 & 128 & 5.99 & 53.2 &  & 52.0 \\
GRPO & Sorted & s3 & 48 & 203.7 & 1,106 & 128 & 11.07 & 52.8 &  & 52.0 \\
GRPO & Sorted & L=1K & 48 & 170.3 & 872 & 133 & 2.47 & 54.2 & 51.2 & n/a \\
GRPO & Sorted & L=4K & 48 & 291.9 & 1,384 & 133 & 4.33 & 54.6 & 55.4 & n/a \\
GRPO & Sorted & n=4 & 48 & 108.3 & 622 & 133 & 1.60 & 55.0 &  & n/a \\
GRPO & Sorted & n=16 & 48 & 373.2 & 1,970 & 133 & 9.87 & 54.4 &  & n/a \\
GRPO & Sorted & P=64 & 48 & 109.0 & 654 & 67 & 1.61 & 53.2 &  & n/a \\
GRPO & Sorted & P=256 & 48 & 394.0 & 1,978 & 266 & 5.71 & 54.4 &  & n/a \\
PPO & Sync & s1 & 31 & 243.0 & 748 & 128 & 6.54 & 58.6 &  & 54.0 \\
PPO & Sync & s2 & 48 & 235.7 & 717 & 128 & 6.60 & 53.8 &  & 52.6 \\
PPO & Sync & s3 & 48 & 232.3 & 719 & 128 & 8.14 & 56.0 &  & 52.0 \\
PPO & Sync & L=1K & 48 & 206.8 & 576 & 128 & 3.19 & 55.0 & 53.0 & n/a \\
PPO & Sync & L=4K & 48 & 281.2 & 854 & 128 & 4.09 & 53.2 & 53.8 & n/a \\
PPO & Sync & n=4 & 48 & 136.8 & 392 & 128 & 1.98 & 54.8 &  & n/a \\
PPO & Sync & n=16 & 48 & 460.7 & 1,432 & 128 & 6.54 & 58.0 &  & n/a \\
PPO & Sync & P=64 & 48 & 116.5 & 354 & 64 & 1.70 & 55.8 &  & n/a \\
PPO & Sync & P=256 & 47 & 452.6 & 1,430 & 256 & 6.44 & 56.2 &  & n/a \\
PPO & Tail & s1 & 48 & 230.7 & 898 & 128 & 7.01 & 54.6 &  & 51.8 \\
PPO & Tail & s2 & 48 & 236.5 & 958 & 128 & 7.18 & 53.0 &  & 49.2 \\
PPO & Tail & s3 & 48 & 243.5 & 924 & 128 & 7.24 & 52.4 &  & 54.0 \\
PPO & Tail & L=1K & 48 & 215.0 & 837 & 128 & 3.06 & 53.0 & 53.2 & n/a \\
PPO & Tail & L=4K & 48 & 280.2 & 1,123 & 128 & 4.03 & 53.8 & 54.6 & n/a \\
PPO & Tail & n=4 & 48 & 121.7 & 500 & 128 & 1.77 & 52.6 &  & n/a \\
PPO & Tail & n=16 & 48 & 438.8 & 1,713 & 128 & 6.24 & 55.8 &  & n/a \\
PPO & Tail & P=64 & 48 & 132.0 & 526 & 64 & 1.91 & 53.4 &  & n/a \\
PPO & Tail & P=256 & 48 & 500.8 & 1,876 & 256 & 7.05 & 55.2 &  & n/a \\
PPO & Sorted & s1 & 48 & 259.8 & 967 & 128 & 8.63 & 54.2 &  & 54.0 \\
PPO & Sorted & s2 & 48 & 244.6 & 937 & 128 & 6.80 & 52.4 &  & 51.6 \\
PPO & Sorted & s3 & 48 & 251.1 & 1,018 & 128 & 7.04 & 54.0 &  & 51.6 \\
PPO & Sorted & L=1K & 48 & 228.2 & 892 & 133 & 3.28 & 53.6 & 51.8 & n/a \\
PPO & Sorted & L=4K & 48 & 335.1 & 1,232 & 133 & 4.97 & 54.4 & 54.8 & n/a \\
PPO & Sorted & n=4 & 47 & 139.3 & 558 & 133 & 2.03 & 52.0 &  & n/a \\
PPO & Sorted & n=16 & 48 & 505.5 & 1,813 & 133 & 7.31 & 56.4 &  & n/a \\
PPO & Sorted & P=64 & 48 & 143.9 & 599 & 67 & 2.11 & 52.8 &  & n/a \\
PPO & Sorted & P=256 & 48 & 513.3 & 1,785 & 266 & 7.36 & 53.8 &  & n/a \\
DAPO & Sync & s1 & 48 & 213.2 & 1,498 & 329 & 6.29 & 54.6 &  & 55.0 \\
DAPO & Sync & s2 & 48 & 217.2 & 1,534 & 325 & 11.31 & 56.8 &  & 52.0 \\
DAPO & Sync & s3 & 48 & 211.9 & 1,523 & 329 & 6.29 & 55.8 &  & 54.8 \\
DAPO & Sync & L=1K & 48 & 175.2 & 1,236 & 302 & 2.53 & 56.0 & 54.0 & n/a \\
DAPO & Sync & L=4K & 48 & 283.8 & 1,739 & 292 & 4.26 & 55.0 & 54.2 & n/a \\
DAPO & Sync & n=4 & 48 & 135.4 & 1,024 & 387 & 1.99 & 54.4 &  & n/a \\
DAPO & Sync & n=16 & 48 & 380.8 & 2,589 & 256 & 5.46 & 55.2 &  & n/a \\
DAPO & Sync & P=64 & 48 & 109.0 & 751 & 145 & 1.62 & 55.0 &  & n/a \\
DAPO & Sync & P=256 & 48 & 423.0 & 3,140 & 630 & 6.12 & 56.2 &  & n/a \\
DAPO & Tail & s1 & 48 & 287.0 & 2,283 & 331 & 9.32 & 55.0 &  & 56.4 \\
DAPO & Tail & s2 & 48 & 276.1 & 2,253 & 336 & 11.12 & 54.4 &  & 56.8 \\
DAPO & Tail & s3 & 47 & 276.1 & 2,232 & 330 & 8.71 & 53.6 &  & 55.6 \\
DAPO & Tail & L=1K & 48 & 242.6 & 1,978 & 317 & 3.47 & 56.4 & 56.6 & n/a \\
DAPO & Tail & L=4K & 48 & 335.7 & 2,461 & 291 & 4.85 & 55.2 & 53.8 & n/a \\
DAPO & Tail & n=4 & 48 & 193.5 & 1,689 & 400 & 2.77 & 50.2 &  & n/a \\
DAPO & Tail & n=16 & 48 & 465.2 & 3,480 & 259 & 6.61 & 56.8 &  & n/a \\
DAPO & Tail & P=64 & 48 & 146.0 & 1,229 & 152 & 2.12 & 54.6 &  & n/a \\
DAPO & Tail & P=256 & 48 & 547.5 & 4,336 & 627 & 12.14 & 59.0 &  & n/a \\
DAPO & Sorted & s1 & 48 & 232.8 & 1,643 & 261 & 6.82 & 55.6 &  & 54.0 \\
DAPO & Sorted & s2 & 48 & 236.6 & 1,687 & 256 & 7.38 & 51.8 &  & 54.2 \\
DAPO & Sorted & s3 & 48 & 229.5 & 1,657 & 261 & 6.69 & 56.2 &  & 55.0 \\
DAPO & Sorted & L=1K & 48 & 234.3 & 1,611 & 256 & 3.35 & 56.0 & 54.6 & n/a \\
DAPO & Sorted & L=4K & 48 & 327.5 & 2,040 & 246 & 4.86 & 54.2 & 56.6 & n/a \\
DAPO & Sorted & n=4 & 48 & 133.9 & 1,051 & 328 & 1.97 & 52.0 &  & n/a \\
DAPO & Sorted & n=16 & 48 & 398.7 & 2,702 & 205 & 5.80 & 57.8 &  & n/a \\
DAPO & Sorted & P=64 & 48 & 130.3 & 956 & 123 & 1.92 & 52.8 &  & n/a \\
DAPO & Sorted & P=256 & 48 & 432.1 & 3,082 & 512 & 6.27 & 56.4 &  & n/a \\
\end{longtable}}
}

{\small\renewcommand{\footnotesize}{\fontsize{8}{9.5}\selectfont}%
\section{Formal-Run Results at 1.7B and 4B}\label{app:live}
Table~\ref{tab:live} lists the 162 completed 1.7B and 4B original runs that passed data checks; cross-size scores are in Section~\ref{sec:prospective} and Table~\ref{tab:q3}.
{\footnotesize\setlength{\tabcolsep}{3pt}
\begin{longtable}{llrrrrrrrr}
\caption{Completed 1.7B and 4B original runs that passed data checks. Seconds per update, request idle, and discarded response work use the first-50 window, with accuracies and idle in percent. Val@50, 2K is greedy validation at update 50 with a 2,048 token budget, using offline re-validation for response limit runs. Val@50, own limit is the online value at the run\textquotesingle s training limit. GPU-h is recorded total GPU-hours. Sweeps stop at update 50, so a dash marks missing Val@100 and MATH-500 values.}\label{tab:live}\\
\toprule
Model & Configuration & s/update & Idle & Discarded & Val@50, 2K & Val@50, own limit & Val@100 & MATH-500 & GPU-h \\
\midrule\endfirsthead
\toprule
Model & Configuration & s/update & Idle & Discarded & Val@50, 2K & Val@50, own limit & Val@100 & MATH-500 & GPU-h \\
\midrule\endhead
\bottomrule\endfoot
1.7B & GRPO Sync s1 & 205.9 & 53.2 & 0.0 & 72.4 &  & 70.4 & 66.4 & 5.9 \\
1.7B & GRPO Sync s2 & 208.9 & 53.8 & 0.0 & 70.2 &  & 69.2 & 64.6 & 5.9 \\
1.7B & GRPO Sync s3 & 201.6 & 53.9 & 0.0 & 70.4 &  & 72.6 & 68.4 & 5.7 \\
1.7B & GRPO Sync L=1K & 183.6 & 45.9 & 0.0 & 70.2 & 68.4 & -- & -- & 2.6 \\
1.7B & GRPO Sync L=4K & 238.0 & 65.5 & 0.0 & 71.0 & 70.8 & -- & -- & 3.4 \\
1.7B & GRPO Sync n=4 & 123.8 & 56.7 & 0.0 & 70.4 &  & -- & -- & 1.8 \\
1.7B & GRPO Sync n=16 & 397.2 & 51.3 & 0.0 & 70.8 &  & -- & -- & 5.6 \\
1.7B & GRPO Sync P=64 & 108.7 & 57.0 & 0.0 & 68.8 &  & -- & -- & 1.6 \\
1.7B & GRPO Sync P=256 & 396.4 & 52.0 & 0.0 & 72.2 &  & -- & -- & 5.6 \\
1.7B & GRPO Tail s1 & 209.0 & 43.9 & 30.4 & 71.0 &  & 71.2 & 69.8 & 7.5 \\
1.7B & GRPO Tail s2 & 213.3 & 43.7 & 31.5 & 72.8 &  & 69.2 & 66.8 & 6.0 \\
1.7B & GRPO Tail s3 & 212.9 & 43.5 & 30.3 & 71.6 &  & 70.8 & 67.8 & 6.1 \\
1.7B & GRPO Tail L=1K & 207.2 & 40.7 & 30.4 & 71.0 & 68.6 & -- & -- & 3.0 \\
1.7B & GRPO Tail L=4K & 218.5 & 49.3 & 31.4 & 70.4 & 70.2 & -- & -- & 3.1 \\
1.7B & GRPO Tail n=4 & 113.8 & 43.6 & 33.4 & 68.4 &  & -- & -- & 1.6 \\
1.7B & GRPO Tail n=16 & 416.9 & 43.2 & 26.7 & 71.2 &  & -- & -- & 5.9 \\
1.7B & GRPO Tail P=64 & 112.4 & 43.0 & 34.3 & 71.0 &  & -- & -- & 1.6 \\
1.7B & GRPO Tail P=256 & 419.4 & 43.0 & 25.9 & 68.6 &  & -- & -- & 5.9 \\
1.7B & GRPO Sorted s1 & 224.8 & 32.4 & 29.4 & 68.8 &  & 70.0 & 64.2 & 6.3 \\
1.7B & GRPO Sorted s2 & 230.8 & 32.0 & 30.9 & 68.6 &  & 70.4 & 66.4 & 6.5 \\
1.7B & GRPO Sorted s3 & 224.8 & 31.5 & 30.8 & 71.6 &  & 71.0 & 67.6 & 6.4 \\
1.7B & GRPO Sorted L=1K & 214.7 & 29.1 & 33.0 & 69.0 & 68.2 & -- & -- & 3.1 \\
1.7B & GRPO Sorted L=4K & 259.0 & 38.8 & 35.0 & 70.0 & 70.6 & -- & -- & 3.8 \\
1.7B & GRPO Sorted n=4 & 118.3 & 33.5 & 36.8 & 70.2 &  & -- & -- & 1.8 \\
1.7B & GRPO Sorted n=16 & 432.3 & 30.4 & 23.3 & 72.0 &  & -- & -- & 6.2 \\
1.7B & GRPO Sorted P=64 & 124.3 & 34.8 & 42.7 & 69.8 &  & -- & -- & 1.8 \\
1.7B & GRPO Sorted P=256 & 431.8 & 30.1 & 18.8 & 69.4 &  & -- & -- & 6.2 \\
1.7B & PPO Sync s1 & 305.1 & 53.5 & 0.0 & 69.0 &  & 70.8 & 65.6 & 8.4 \\
1.7B & PPO Sync s2 & 360.0 & 53.3 & 0.0 & 70.6 &  & 69.6 & 68.4 & 9.1 \\
1.7B & PPO Sync s3 & 317.9 & 53.8 & 0.0 & 69.2 &  & 72.8 & 65.4 & 8.9 \\
1.7B & PPO Sync L=1K & 281.4 & 46.3 & 0.0 & 71.2 & 67.2 & -- & -- & 4.0 \\
1.7B & PPO Sync L=4K & 336.6 & 65.7 & 0.0 & 70.8 & 70.0 & -- & -- & 4.8 \\
1.7B & PPO Sync n=4 & 161.5 & 57.1 & 0.0 & 69.2 &  & -- & -- & 2.3 \\
1.7B & PPO Sync n=16 & 604.5 & 51.5 & 0.0 & 71.4 &  & -- & -- & 8.6 \\
1.7B & PPO Sync P=64 & 157.1 & 58.1 & 0.0 & 71.0 &  & -- & -- & 2.3 \\
1.7B & PPO Sync P=256 & 612.0 & 51.5 & 0.0 & 71.0 &  & -- & -- & 8.6 \\
1.7B & PPO Tail s1 & 293.9 & 44.0 & 29.8 & 68.0 &  & 69.6 & 67.2 & 8.4 \\
1.7B & PPO Tail s2 & 293.8 & 44.4 & 29.8 & 71.0 &  & 69.2 & 67.2 & 9.5 \\
1.7B & PPO Tail s3 & 292.5 & 44.7 & 29.4 & 70.2 &  & 69.4 & 67.4 & 8.3 \\
1.7B & PPO Tail L=1K & 288.4 & 41.3 & 28.0 & 69.4 & 66.8 & -- & -- & 4.1 \\
1.7B & PPO Tail L=4K & 312.9 & 48.9 & 30.6 & 71.4 & 71.0 & -- & -- & 4.4 \\
1.7B & PPO Tail n=4 & 157.3 & 43.2 & 33.0 & 68.4 &  & -- & -- & 2.3 \\
1.7B & PPO Tail n=16 & 610.0 & 43.0 & 27.7 & 69.6 &  & -- & -- & 8.6 \\
1.7B & PPO Tail P=64 & 156.5 & 43.9 & 34.0 & 68.0 &  & -- & -- & 2.3 \\
1.7B & PPO Tail P=256 & 659.8 & 43.5 & 25.5 & 71.8 &  & -- & -- & 12.4 \\
1.7B & PPO Sorted s1 & 328.6 & 32.2 & 30.1 & 69.4 &  & 69.0 & 67.0 & 9.3 \\
1.7B & PPO Sorted s2 & 338.6 & 32.7 & 33.0 & 71.2 &  & 71.0 & 65.4 & 17.6 \\
1.7B & PPO Sorted s3 & 333.1 & 32.1 & 30.4 & 71.2 &  & 72.6 & 67.6 & 13.3 \\
1.7B & PPO Sorted L=1K & 307.6 & 30.0 & 32.0 & 70.0 & 68.0 & -- & -- & 4.4 \\
1.7B & PPO Sorted L=4K & 338.3 & 39.2 & 35.7 & 70.2 & 69.8 & -- & -- & 4.9 \\
1.7B & PPO Sorted n=4 & 171.9 & 33.4 & 37.1 & 71.0 &  & -- & -- & 2.5 \\
1.7B & PPO Sorted n=16 & 627.2 & 30.3 & 22.3 & 71.6 &  & -- & -- & 8.9 \\
1.7B & PPO Sorted P=64 & 178.5 & 34.3 & 40.7 & 71.0 &  & -- & -- & 2.6 \\
1.7B & PPO Sorted P=256 & 643.0 & 30.4 & 22.3 & 69.8 &  & -- & -- & 12.3 \\
1.7B & DAPO Sync s1 & 321.2 & 52.0 & 59.1 & 71.0 &  & 72.8 & 69.8 & 9.6 \\
1.7B & DAPO Sync s2 & 297.3 & 51.5 & 57.7 & 69.8 &  & 71.6 & 70.0 & 9.0 \\
1.7B & DAPO Sync s3 & 292.4 & 51.7 & 57.7 & 71.0 &  & 73.0 & 69.4 & 8.8 \\
1.7B & DAPO Sync L=1K & 254.8 & 42.8 & 59.9 & 70.2 & 69.4 & -- & -- & 3.6 \\
1.7B & DAPO Sync L=4K & 336.2 & 62.5 & 56.0 & 71.2 & 72.4 & -- & -- & 4.8 \\
1.7B & DAPO Sync n=4 & 183.5 & 55.6 & 65.6 & 70.6 &  & -- & -- & 2.6 \\
1.7B & DAPO Sync n=16 & 502.6 & 51.3 & 48.8 & 72.4 &  & -- & -- & 7.1 \\
1.7B & DAPO Sync P=64 & 154.4 & 56.3 & 54.6 & 71.2 &  & -- & -- & 2.5 \\
1.7B & DAPO Sync P=256 & 607.8 & 50.0 & 59.2 & 71.0 &  & -- & -- & 8.5 \\
1.7B & DAPO Tail s1 & 339.3 & 43.9 & 70.9 & 70.6 &  & 71.8 & 69.0 & 10.7 \\
1.7B & DAPO Tail s2 & 349.8 & 43.9 & 71.2 & 72.6 &  & 71.6 & 67.6 & 10.8 \\
1.7B & DAPO Tail s3 & 327.6 & 43.7 & 70.9 & 71.2 &  & 71.4 & 67.8 & 12.5 \\
1.7B & DAPO Tail L=1K & 312.4 & 41.2 & 73.2 & 68.8 & 65.4 & -- & -- & 4.4 \\
1.7B & DAPO Tail L=4K & 350.5 & 47.5 & 70.9 & 70.6 & 70.0 & -- & -- & 4.9 \\
1.7B & DAPO Tail n=4 & 214.3 & 41.7 & 78.0 & 72.0 &  & -- & -- & 3.0 \\
1.7B & DAPO Tail n=16 & 598.0 & 42.8 & 63.2 & 72.2 &  & -- & -- & 8.4 \\
1.7B & DAPO Tail P=64 & 171.4 & 41.3 & 71.5 & 71.2 &  & -- & -- & 2.4 \\
1.7B & DAPO Tail P=256 & 671.1 & 43.1 & 70.3 & 71.2 &  & -- & -- & 9.3 \\
1.7B & DAPO Sorted s1 & 292.6 & 37.4 & 57.4 & 71.4 &  & 72.0 & 67.8 & 9.0 \\
1.7B & DAPO Sorted s2 & 291.0 & 38.1 & 58.4 & 72.6 &  & 73.8 & 67.6 & 9.0 \\
1.7B & DAPO Sorted s3 & 285.8 & 37.5 & 60.7 & 71.8 &  & 72.6 & 67.2 & 8.6 \\
1.7B & DAPO Sorted L=1K & 286.0 & 37.3 & 66.5 & 71.0 & 69.4 & -- & -- & 4.0 \\
1.7B & DAPO Sorted L=4K & 318.3 & 42.7 & 60.4 & 69.4 & 70.4 & -- & -- & 4.6 \\
1.7B & DAPO Sorted n=4 & 179.7 & 40.6 & 67.8 & 72.4 &  & -- & -- & 2.6 \\
1.7B & DAPO Sorted n=16 & 523.0 & 34.1 & 51.6 & 72.0 &  & -- & -- & 7.4 \\
1.7B & DAPO Sorted P=64 & 150.2 & 38.9 & 60.9 & 70.4 &  & -- & -- & 2.2 \\
1.7B & DAPO Sorted P=256 & 617.4 & 35.0 & 60.0 & 73.2 &  & -- & -- & 8.7 \\
4B & GRPO Sync s1 & 266.9 & 55.7 & 0.0 & 81.0 &  & 80.6 & 78.6 & 14.8 \\
4B & GRPO Sync s2 & 271.5 & 55.4 & 0.0 & 78.2 &  & 79.4 & 78.4 & 15.2 \\
4B & GRPO Sync s3 & 258.4 & 56.1 & 0.0 & 79.6 &  & 81.2 & 78.8 & 14.3 \\
4B & GRPO Sync L=1K & 287.6 & 44.5 & 0.0 & 80.8 & 77.8 & -- & -- & 8.2 \\
4B & GRPO Sync L=4K & 281.5 & 68.5 & 0.0 & 79.6 & 80.8 & -- & -- & 8.1 \\
4B & GRPO Sync n=4 & 146.1 & 59.8 & 0.0 & 80.0 &  & -- & -- & 4.3 \\
4B & GRPO Sync n=16 & 505.5 & 52.7 & 0.0 & 79.6 &  & -- & -- & 14.4 \\
4B & GRPO Sync P=64 & 145.3 & 60.0 & 0.0 & 81.2 &  & -- & -- & 4.2 \\
4B & GRPO Sync P=256 & 515.2 & 53.0 & 0.0 & 80.2 &  & -- & -- & 14.6 \\
4B & GRPO Tail s1 & 267.7 & 43.3 & 34.1 & 79.8 &  & 80.4 & 78.8 & 15.5 \\
4B & GRPO Tail s2 & 268.8 & 43.2 & 33.9 & 79.8 &  & 82.0 & 76.0 & 16.9 \\
4B & GRPO Tail s3 & 270.4 & 43.6 & 34.0 & 80.2 &  & 80.4 & 78.0 & 16.8 \\
4B & GRPO Tail L=1K & 295.8 & 37.8 & 31.6 & 79.8 & 78.4 & -- & -- & 9.4 \\
4B & GRPO Tail L=4K & 258.8 & 48.7 & 33.4 & 79.4 & 80.0 & -- & -- & 7.4 \\
4B & GRPO Tail n=4 & 138.5 & 39.7 & 35.4 & 79.0 &  & -- & -- & 4.0 \\
4B & GRPO Tail n=16 & 503.7 & 44.5 & 30.1 & 80.0 &  & -- & -- & 14.2 \\
4B & GRPO Tail P=64 & 138.1 & 40.7 & 36.2 & 80.2 &  & -- & -- & 4.0 \\
4B & GRPO Tail P=256 & 508.8 & 44.4 & 29.5 & 81.0 &  & -- & -- & 14.3 \\
4B & GRPO Sorted s1 & 287.5 & 33.6 & 37.3 & 80.2 &  & 81.2 & 78.2 & 16.0 \\
4B & GRPO Sorted s2 & 295.9 & 33.6 & 37.6 & 79.0 &  & 80.2 & 76.8 & 16.5 \\
4B & GRPO Sorted s3 & 301.0 & 33.7 & 37.7 & 79.6 &  & 82.2 & 79.4 & 16.9 \\
4B & GRPO Sorted L=1K & 299.3 & 28.0 & 31.7 & 78.8 & 78.2 & -- & -- & 8.5 \\
4B & GRPO Sorted L=4K & 289.0 & 40.1 & 38.5 & 80.4 & 80.2 & -- & -- & 8.5 \\
4B & GRPO Sorted n=4 & 159.0 & 33.2 & 48.0 & 79.8 &  & -- & -- & 4.6 \\
4B & GRPO Sorted n=16 & 535.4 & 31.1 & 25.9 & 80.6 &  & -- & -- & 15.4 \\
4B & GRPO Sorted P=64 & 159.7 & 35.7 & 52.8 & 81.2 &  & -- & -- & 4.7 \\
4B & GRPO Sorted P=256 & 532.9 & 30.6 & 22.9 & 80.2 &  & -- & -- & 15.3 \\
4B & PPO Sync s1 & 407.3 & 55.7 & 0.0 & 81.4 &  & 80.8 & 79.2 & 22.4 \\
4B & PPO Sync s2 & 414.7 & 55.7 & 0.0 & 82.6 &  & 81.0 & 78.2 & 23.0 \\
4B & PPO Sync s3 & 419.2 & 55.2 & 0.0 & 81.0 &  & 80.4 & 77.6 & 22.7 \\
4B & PPO Sync L=1K & 445.4 & 44.2 & 0.0 & 80.2 & 78.6 & -- & -- & 12.6 \\
4B & PPO Sync L=4K & 403.7 & 67.9 & 0.0 & 79.4 & 79.8 & -- & -- & 11.6 \\
4B & PPO Sync n=4 & 223.2 & 60.6 & 0.0 & 79.8 &  & -- & -- & 6.4 \\
4B & PPO Sync n=16 & 783.2 & 52.4 & 0.0 & 80.6 &  & -- & -- & 22.2 \\
4B & PPO Sync P=64 & 225.3 & 60.9 & 0.0 & 78.8 &  & -- & -- & 6.5 \\
4B & PPO Sync P=256 & 801.8 & 52.9 & 0.0 & 80.0 &  & -- & -- & 22.7 \\
4B & PPO Tail s1 & 391.8 & 42.7 & 33.3 & 80.4 &  & 79.8 & 78.8 & 22.4 \\
4B & PPO Tail s2 & 393.3 & 43.1 & 33.7 & 81.8 &  & 80.2 & 76.8 & 22.3 \\
4B & PPO Tail s3 & 387.0 & 43.2 & 33.5 & 81.4 &  & 81.6 & 77.6 & 22.3 \\
4B & PPO Tail L=1K & 453.9 & 38.0 & 31.6 & 79.2 & 76.8 & -- & -- & 12.8 \\
4B & PPO Tail L=4K & 382.5 & 48.3 & 32.9 & 82.0 & 81.0 & -- & -- & 10.9 \\
4B & PPO Tail n=4 & 213.1 & 39.9 & 35.2 & 80.2 &  & -- & -- & 6.3 \\
4B & PPO Tail n=16 & 793.4 & 45.0 & 30.6 & 80.6 &  & -- & -- & 22.3 \\
4B & PPO Tail P=64 & 219.2 & 40.1 & 36.0 & 79.8 &  & -- & -- & 6.3 \\
4B & PPO Tail P=256 & 759.3 & 44.7 & 29.1 & 80.8 &  & -- & -- & 21.3 \\
4B & PPO Sorted s1 & 431.2 & 34.1 & 37.7 & 79.0 &  & 81.4 & 78.0 & 24.5 \\
4B & PPO Sorted s2 & 444.9 & 33.7 & 36.7 & 81.8 &  & 80.2 & 78.6 & 24.6 \\
4B & PPO Sorted s3 & 435.0 & 33.4 & 36.3 & 80.4 &  & 82.4 & 78.4 & 24.1 \\
4B & PPO Sorted L=1K & 461.2 & 28.4 & 30.8 & 80.6 & 78.6 & -- & -- & 13.1 \\
4B & PPO Sorted L=4K & 427.2 & 40.8 & 38.9 & 80.6 & 81.2 & -- & -- & 12.4 \\
4B & PPO Sorted n=4 & 231.7 & 32.1 & 47.3 & 81.4 &  & -- & -- & 6.7 \\
4B & PPO Sorted n=16 & 807.0 & 32.0 & 26.5 & 82.4 &  & -- & -- & 23.1 \\
4B & PPO Sorted P=64 & 237.7 & 35.5 & 51.9 & 79.8 &  & -- & -- & 6.9 \\
4B & PPO Sorted P=256 & 777.1 & 31.8 & 24.3 & 80.4 &  & -- & -- & 22.1 \\
4B & DAPO Sync s1 & 424.5 & 53.6 & 62.2 & 81.2 &  & 82.8 & 78.8 & 26.8 \\
4B & DAPO Sync s2 & 425.0 & 53.6 & 61.4 & 80.8 &  & 82.0 & 80.2 & 26.6 \\
4B & DAPO Sync s3 & 430.0 & 54.2 & 62.5 & 81.6 &  & 82.2 & 79.0 & 26.6 \\
4B & DAPO Sync L=1K & 399.3 & 44.6 & 63.3 & 80.6 & 79.6 & -- & -- & 11.2 \\
4B & DAPO Sync L=4K & 458.5 & 65.8 & 60.5 & 80.4 & 81.6 & -- & -- & 13.0 \\
4B & DAPO Sync n=4 & 259.7 & 59.3 & 69.5 & 79.0 &  & -- & -- & 7.3 \\
4B & DAPO Sync n=16 & 748.8 & 51.5 & 56.7 & 80.4 &  & -- & -- & 20.9 \\
4B & DAPO Sync P=64 & 224.1 & 59.8 & 61.0 & 80.2 &  & -- & -- & 6.4 \\
4B & DAPO Sync P=256 & 874.4 & 51.3 & 64.3 & 81.6 &  & -- & -- & 24.3 \\
4B & DAPO Tail s1 & 480.0 & 42.2 & 74.6 & 81.8 &  & 84.4 & 78.6 & 49.8 \\
4B & DAPO Tail s2 & 483.5 & 42.1 & 74.5 & 80.8 &  & 81.2 & 79.8 & 41.0 \\
4B & DAPO Tail s3 & 482.9 & 42.3 & 75.2 & 81.4 &  & 81.2 & 80.0 & 33.1 \\
4B & DAPO Tail L=1K & 439.0 & 38.0 & 74.5 & 81.8 & 78.2 & -- & -- & 12.2 \\
4B & DAPO Tail L=4K & 482.8 & 47.6 & 73.0 & 80.8 & 80.6 & -- & -- & 13.4 \\
4B & DAPO Tail n=4 & 281.1 & 38.2 & 80.5 & 81.4 &  & -- & -- & 12.1 \\
4B & DAPO Tail n=16 & 839.4 & 44.1 & 69.1 & 79.6 &  & -- & -- & 23.3 \\
4B & DAPO Tail P=64 & 239.5 & 38.9 & 74.8 & 80.2 &  & -- & -- & 6.7 \\
4B & DAPO Tail P=256 & 977.7 & 44.0 & 74.4 & 80.2 &  & -- & -- & 27.0 \\
4B & DAPO Sorted s1 & 411.8 & 41.8 & 63.2 & 80.2 &  & 82.0 & 80.2 & 25.7 \\
4B & DAPO Sorted s2 & 422.4 & 41.3 & 63.9 & 81.8 &  & 83.8 & 78.4 & 26.8 \\
4B & DAPO Sorted s3 & 421.2 & 41.1 & 63.5 & 81.8 &  & 81.6 & 78.6 & 26.6 \\
4B & DAPO Sorted L=1K & 404.8 & 37.6 & 63.9 & 83.4 & 80.4 & -- & -- & 11.4 \\
4B & DAPO Sorted L=4K & 432.4 & 48.9 & 63.1 & 80.6 & 80.6 & -- & -- & 12.3 \\
4B & DAPO Sorted n=4 & 255.5 & 44.6 & 72.5 & 80.8 &  & -- & -- & 7.2 \\
4B & DAPO Sorted n=16 & 735.2 & 39.1 & 54.8 & 81.0 &  & -- & -- & 20.7 \\
4B & DAPO Sorted P=64 & 227.5 & 43.1 & 66.7 & 80.2 &  & -- & -- & 6.5 \\
4B & DAPO Sorted P=256 & 820.7 & 40.3 & 62.1 & 80.8 &  & -- & -- & 23.0 \\
\end{longtable}}
}

\end{document}